\documentclass{article}

\usepackage{microtype}
\usepackage{graphicx}
\usepackage{booktabs}
\usepackage{hyperref}
\usepackage[preprint]{icml2027}
\hypersetup{pdfsubject={Research preprint on Bayesian inference and geometric posterior approximations}}
\renewcommand{\today}{December 5, 2026}
\usepackage{amsmath,amssymb,amsthm,mathtools}
\usepackage[capitalize,noabbrev]{cleveref}
\usepackage{needspace}
\usepackage{placeins}

\newtheorem{theorem}{Theorem}
\newtheorem{proposition}{Proposition}
\newtheorem{corollary}{Corollary}

\newcommand{\R}{\mathbb R}
\newcommand{\N}{\mathcal N}
\newcommand{\E}{\mathbb E}
\newcommand{\KL}{\mathrm{KL}}
\newcommand{\Exp}{\operatorname{Exp}}
\newcommand{\Log}{\operatorname{Log}}
\newcommand{\Law}{\operatorname{Law}}
\newcommand{\Id}{\mathrm I}
\newcommand{\abs}[1]{\lvert#1\rvert}
\newcommand{\norm}[1]{\lVert#1\rVert}
\icmltitlerunning{When Geometry Is Not Enough}
\icmlkeywords{Bayesian inference, Riemannian Laplace approximation, Fisher information, non-identifiability}
\newcommand{\SlopeRows}{%
1 & 0.07754 & 0.02830 & 0.00659 \\%
8 & 0.08612 & 0.03299 & 0.01095 \\%
$\infty$ & 0.08749 & 0.03383 & 0.01204 \\%
}

\newcommand{\PredictiveRows}{%
8 & RLA-F & 0.0117445 & 0.07196 & 0.27100 & 0.00000 \\%
8 & KL-optimal & 0.0017040 & 0.02045 & 0.27100 & 0.00000 \\%
64 & RLA-F & 0.0016157 & 0.08478 & 0.09921 & 0.00000 \\%
64 & KL-optimal & 0.0002379 & 0.03088 & 0.09921 & 0.00000 \\%
512 & RLA-F & 0.0002045 & 0.08713 & 0.03524 & 0.01679 \\%
512 & KL-optimal & 0.0000302 & 0.03343 & 0.03524 & 0.00000 \\%
4096 & RLA-F & 0.0000256 & 0.08744 & 0.01247 & 0.06253 \\%
4096 & KL-optimal & 0.0000038 & 0.03378 & 0.01247 & 0.00890 \\%
}

\newcommand{\BananaRows}{%
RLA-F at Euclidean mode & 0.32740 & 0.18453 \\%
RLA-F at Hausdorff mode & 0.02693 & 0.01852 \\%
KL-optimal Gaussian & 0.02741 & 0.01215 \\%
Exact CDF transport & 0 & 0 \\%
}

\newcommand{\MatchedBNNRows}{%
8 & 1.47 & 0.0251 & 0.119 & 0.0149 \\
 & (0.707) & (0.00443) & (0.0283) & (0.00383) \\
64 & 2.61 & 0.0394 & 0.134 & 0.0223 \\
 & (0.76) & (0.00249) & (0.00722) & (0.00148) \\
512 & 3.94 & 0.0781 & 0.226 & 0.0209 \\
 & (0.809) & (0.00141) & (0.00129) & (0.000522) \\
4096 & 5.53 & 0.206 & 0.313 & 0.0225 \\
 & (0.827) & (0.000982) & (0.000218) & (0.000244) \\
}

\newcommand{\MatchedBNNPrimaryRows}{%
100 & 4.188 & [2.412, 5.687] & 11.726 & [6.946, 11.510] \\
101 & 2.968 & [1.767, 4.889] & 11.847 & [8.095, 13.948] \\
102 & 4.514 & [2.338, 5.055] & 11.182 & [6.811, 13.300] \\
103 & 4.497 & [2.780, 5.251] & 6.402 & [4.029, 7.534] \\
104 & 2.590 & [1.618, 3.277] & 5.420 & [3.912, 5.583] \\
}

\newcommand{\MatchedBNNCovPrimaryRows}{%
100 & 2.863 & [1.735, 5.034] & 16.293 & [9.823, 16.336] \\
101 & 8.955 & [4.159, 8.802] & 20.274 & [13.071, 21.669] \\
102 & 2.858 & [1.641, 3.859] & 15.782 & [10.467, 18.032] \\
103 & 1.659 & [1.024, 2.762] & 10.100 & [7.293, 11.667] \\
104 & 4.245 & [2.597, 5.117] & 8.804 & [6.311, 9.545] \\
}

\newcommand{\MatchedBNNDecisionRows}{%
8 & Heterogeneous & Equivalent & Equivalent & Inconclusive \\
64 & Inconclusive & Heterogeneous & Heterogeneous & Inconclusive \\
512 & Geodesic & Geodesic & Inconclusive & Inconclusive \\
4096 & Geodesic & Geodesic & Heterogeneous & Heterogeneous \\
}

\newcommand{\MatchedBNNFloorRows}{%
8 & 0.0026 & 0.00993 \\
64 & 0.00131 & 0.0111 \\
512 & 0.000371 & 0.0137 \\
4096 & 0.000124 & 0.0174 \\
}

\newcommand{\MatchedBNNFitModeRows}{%
8 & 0.119 & 0.0173 & 0.0149 & 97.68 & 0.239 & 0.0206 & 0.0168 \\
64 & 0.134 & 0.0262 & 0.0223 & 96.47 & 0.227 & 0.0287 (4) & 0.0177 \\
512 & 0.226 & 0.0212 & 0.0209 & 99.88 & 0.262 (4) & 0.0189 (4) & 0.0157 (4) \\
4096 & 0.313 & 0.025 & 0.0225 & 99.12 & 0.274 & 0.0195 & 0.0188 \\
}

\newcommand{\ExtrapolationPrimaryRows}{%
100 & 12.4 [7.9, 13.8] & 1.17 [0.821, 1.38] & 11.3 [7.25, 12.3] & 0.0192 & 0.0198 \\
101 & 9.07 [6.69, 11.7] & 1.43 [0.967, 1.74] & 6.01 [4.42, 7.63] & 0.0151 & 0.0174 \\
102 & 7.03 [4.42, 8.57] & 0.996 [0.799, 1.26] & 15.7 [9.9, 19.1] & 0.0129 & 0.0135 \\
103 & 12.8 [7.1, 14] & 0.757 [0.67, 1.03] & 11.2 [6.35, 12] & 0.0164 & 0.0265 \\
104 & 6.6 [5.21, 7.88] & 1.69 [1.22, 1.85] & 6.64 [5.31, 7.77] & 0.00914 & 0.0118 \\
}

\newcommand{\ExtrapolationRegionalRows}{%
8 & Original OOD & 0.119 & 0.0173 & 0.0149 & 0.0196 & 0.0251 & 0.00993 \\
 & F1 & 0.117 & 0.0311 & 0.0178 & 0.0427 & 0.047 & 0.0106 \\
 & F2 & 0.129 & 0.043 & 0.024 & 0.0621 & 0.0774 & 0.0105 \\
 & $\pm\infty$ & 0.14 & 0.0542 & 0.026 & 0.0752 & 0.115 & 0.0106 \\
64 & Original OOD & 0.134 & 0.0262 & 0.0223 & 0.0518 & 0.0394 & 0.0111 \\
 & F1 & 0.164 & 0.0389 & 0.0312 & 0.108 & 0.0813 & 0.0133 \\
 & F2 & 0.162 & 0.0759 & 0.0411 & 0.165 & 0.136 & 0.0127 \\
 & $\pm\infty$ & 0.168 & 0.112 & 0.0578 & 0.233 & 0.2 & 0.0116 \\
512 & Original OOD & 0.226 & 0.0212 & 0.0209 & 0.22 & 0.0781 & 0.0137 \\
 & F1 & 0.197 & 0.0307 & 0.0275 & 0.274 & 0.196 & 0.0135 \\
 & F2 & 0.187 & 0.0598 & 0.0368 & 0.283 & 0.267 & 0.0144 \\
 & $\pm\infty$ & 0.186 & 0.101 & 0.051 & 0.343 & 0.309 & 0.0112 \\
4096 & Original OOD & 0.313 & 0.025 & 0.0225 & 0.305 & 0.206 & 0.0174 \\
 & F1 & 0.246 & 0.0355 & 0.0224 & 0.368 & 0.232 & 0.0151 \\
 & F2 & 0.215 & 0.0518 & 0.0317 & 0.436 & 0.284 & 0.0152 \\
 & $\pm\infty$ & 0.19 & 0.0655 & 0.0634 & 0.477 & 0.392 & 0.0156 \\
}

\newcommand{\ExtrapolationDecisionRows}{%
8 & F1 & G (5) & I (4) & E (5) & G (5) & E (4) & H \\
 & F2 & G (5) & G (4) & H & G (4) & E (4) & I (5) \\
 & $\pm\infty$ & G (5) & G (4) & H & H & H & D (4) \\
64 & F1 & G (5) & H & E (4) & G (4) & H & H \\
 & F2 & G (5) & G (4) & H & H & H & D (4) \\
 & $\pm\infty$ & H & G (4) & H & H & H & D (4) \\
512 & F1 & G (5) & G (5) & E (5) & G (5) & G (5) & H \\
 & F2 & G (5) & G (5) & I (4) & G (5) & G (5) & H \\
 & $\pm\infty$ & G (4) & G (5) & I (4) & H & G (5) & D (4) \\
4096 & F1 & G (5) & G (5) & E (5) & G (5) & G (5) & E (4) \\
 & F2 & G (5) & G (5) & H & G (5) & G (5) & H \\
 & $\pm\infty$ & G (4) & G (5) & H & H & G (5) & I (4) \\
}

\newcommand{\TubularScalarRows}{%
$8$ & RLA-F & 0.011745 & 0.071957 & 0.033219 & 0.086124 \\
 & RLA-F, KL fit & 0.001704 & 0.020454 & 0.004820 & 0.032990 \\
 & Tubular--Prior & 0.034414 & 0.106970 & 0.097336 & 0.098766 \\
 & Tubular--Coarea & 0.034306 & 0.057764 & 0.097032 & 0.020298 \\
 & Prior anchors only & 0.271000 & 0.075163 & 0.766504 & 0.096421 \\
 & Coarea anchors only & 0.271000 & 0.072131 & 0.766504 & 0.010706 \\
\midrule
$64$ & RLA-F & 0.001616 & 0.084780 & 0.012925 & 0.087318 \\
 & RLA-F, KL fit & 0.000238 & 0.030879 & 0.001903 & 0.033726 \\
 & Tubular--Prior & 0.004315 & 0.104227 & 0.034518 & 0.105719 \\
 & Tubular--Coarea & 0.004306 & 0.010772 & 0.034446 & 0.003025 \\
 & Prior anchors only & 0.099209 & 0.097113 & 0.793673 & 0.105719 \\
 & Coarea anchors only & 0.099209 & 0.010152 & 0.793673 & 0.001408 \\
\midrule
$512$ & RLA-F & 0.000205 & 0.087133 & 0.004628 & 0.087468 \\
 & RLA-F, KL fit & 0.000030 & 0.033428 & 0.000683 & 0.033820 \\
 & Tubular--Prior & 0.000539 & 0.106612 & 0.012204 & 0.106949 \\
 & Tubular--Coarea & 0.000538 & 0.001479 & 0.012180 & 0.000385 \\
 & Prior anchors only & 0.035238 & 0.105836 & 0.797353 & 0.106949 \\
 & Coarea anchors only & 0.035238 & 0.001291 & 0.797353 & 0.000177 \\
\midrule
$4096$ & RLA-F & 0.000026 & 0.087445 & 0.001639 & 0.087487 \\
 & RLA-F, KL fit & 0.000004 & 0.033783 & 0.000242 & 0.033832 \\
 & Tubular--Prior & 0.000067 & 0.107059 & 0.004315 & 0.107104 \\
 & Tubular--Coarea & 0.000067 & 0.000188 & 0.004306 & 0.000048 \\
 & Prior anchors only & 0.012466 & 0.106965 & 0.797818 & 0.107104 \\
 & Coarea anchors only & 0.012466 & 0.000162 & 0.797818 & 0.000022 \\
}

\newcommand{\TubularCurvedRows}{%
$8$ & RLA-F & 0.021168 & 0.065336 & 0.059873 & 0.119554 \\
 & RLA-F, KL fit & 0.002566 & 0.014702 & 0.007258 & 0.040478 \\
 & Tubular--Prior & 0.058403 & 0.079727 & 0.165190 & 0.080744 \\
 & Tubular--Coarea & 0.058144 & 0.060723 & 0.164455 & 0.021750 \\
 & Prior anchors only & 0.276755 & 0.077448 & 0.782781 & 0.077199 \\
 & Coarea anchors only & 0.276755 & 0.092600 & 0.782781 & 0.016721 \\
\midrule
$64$ & RLA-F & 0.002891 & 0.074487 & 0.023126 & 0.120283 \\
 & RLA-F, KL fit & 0.000352 & 0.021415 & 0.002815 & 0.041009 \\
 & Tubular--Prior & 0.007707 & 0.057949 & 0.061659 & 0.091725 \\
 & Tubular--Coarea & 0.007670 & 0.008381 & 0.061356 & 0.002896 \\
 & Prior anchors only & 0.099488 & 0.049102 & 0.795901 & 0.091725 \\
 & Coarea anchors only & 0.099488 & 0.012619 & 0.795901 & 0.002194 \\
\midrule
$512$ & RLA-F & 0.000366 & 0.076353 & 0.008272 & 0.120369 \\
 & RLA-F, KL fit & 0.000045 & 0.023130 & 0.001009 & 0.041076 \\
 & Tubular--Prior & 0.000970 & 0.059420 & 0.021957 & 0.093644 \\
 & Tubular--Coarea & 0.000966 & 0.001063 & 0.021848 & 0.000363 \\
 & Prior anchors only & 0.035251 & 0.058380 & 0.797635 & 0.093644 \\
 & Coarea anchors only & 0.035251 & 0.001595 & 0.797635 & 0.000276 \\
\midrule
$4096$ & RLA-F & 0.000046 & 0.076601 & 0.002929 & 0.120380 \\
 & RLA-F, KL fit & 0.000006 & 0.023369 & 0.000357 & 0.041084 \\
 & Tubular--Prior & 0.000121 & 0.059742 & 0.007770 & 0.093885 \\
 & Tubular--Coarea & 0.000121 & 0.000133 & 0.007731 & 0.000045 \\
 & Prior anchors only & 0.012466 & 0.059614 & 0.797853 & 0.093885 \\
 & Coarea anchors only & 0.012466 & 0.000200 & 0.797853 & 0.000035 \\
}

\makeatletter
\gdef\icmlcorrespondingauthor@text{Rodrigo Pereira David}
\makeatother

\begin{document}
\twocolumn[
  \icmltitle{When Geometry Is Not Enough:\texorpdfstring{\\}{ }%
    Expressivity Limits of Fisher-Metric Gaussian Approximations}
  \begin{icmlauthorlist}
    \icmlauthor{Rodrigo Pereira David}{inmetro}
  \end{icmlauthorlist}
  \icmlaffiliation{inmetro}{National Institute of Metrology, Technology and Quality (Inmetro)}

  \vskip 0.3in
]
\printAffiliationsAndNotice{}

\begin{abstract}
Riemannian Laplace approximations can follow a posterior ridge while assigning incorrect probabilities along it. We ask whether this mismatch persists when the base, tangent mean, and covariance are free. For a prescribed Fisher metric, we prove positive Wasserstein gaps in nontrivial scalar parameterizations and a curved multivariate regression under zero observed response and prior-matched regularization. The curved gap is uniform over precisions bounded away from zero, even for escaping bases. Both gaps yield sharp small-noise predictive bounds. In a four-parameter neural network, fitting against quadrature leaves exterior errors at high precision across four response vectors, even with a free base. Changing only the anchor weights of a tube by coarea reduces exterior error over two hundredfold at the highest precision. In a ten-parameter network, geodesic fitting improves on affine fitting at high precision. A global neural-network expressivity gap remains unproved.
\end{abstract}

\section{Introduction}\label{sec:intro}
Two parameter settings can agree at every training input and disagree elsewhere. The posterior must then determine how much weight to give each function that fits the data. An approximation can reproduce uncertainty at the observed inputs while giving inaccurate predictive distributions away from them \citep{ovadia2019,izmailov2021shift}.

\begin{figure}[t]
 \centering
 \includegraphics[width=\columnwidth]{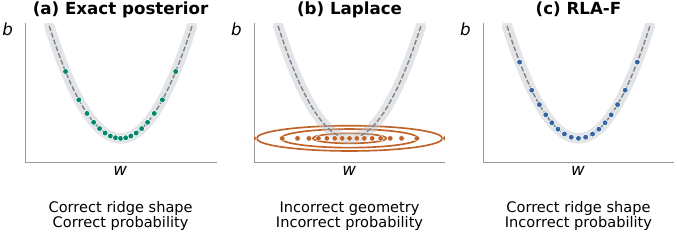}
 \caption{Scalar model ($\alpha=64$). Dots in (a,c) mark slope quantiles on the common conditional mean (gray guide, not a probability contour). Panel (c) uses standard RLA-F.}
 \label{fig:ridge-probability}
\end{figure}

Laplace uses the local curvature at a maximum a posteriori (MAP) estimate to construct a Gaussian \citep{tierney1986,mackay1992,daxberger2021}. This is asymptotically justified under suitable regularity and identifiability conditions \citep{vandervaart1998}. Without identifiability, decreasing noise can concentrate the posterior around a set of parameters with identical training predictions \citep{poirier1998,gustafson2010,watanabe2010,watanabe2013,drton2017}.

Riemannian Laplace addresses the geometric difficulty by transporting Gaussian perturbations along geodesics \citep{bergamin2023,yu2024}. Its Fisher-metric version (RLA-F) uses likelihood Fisher information and prior curvature to guide samples.

Consider a posterior concentrated around a parabola (\cref{fig:ridge-probability}). Approximating it involves two distinct tasks: capturing the shape of the ridge and assigning probability mass along it. Two distributions can follow the same parabola yet give different weights to parameters that predict differently away from the observed inputs.

Recent work develops cheaper transports and ways to explore low-loss regions \citep{hartmann2026,jacobsen2026}. We ask whether freeing the base, mean, and covariance suffices for exact representation by the exponential of a prescribed Fisher metric.

\begin{figure*}[t]
 \centering
 \includegraphics[width=0.86\textwidth]{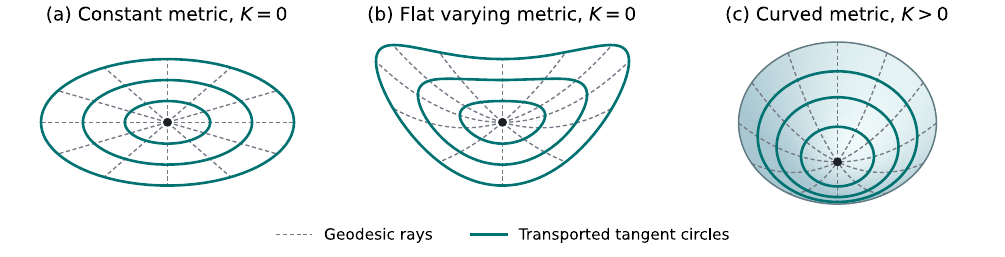}
 \caption{Three exponential transports with sectional curvature $K$: parameter coordinates (a,b) and oblique view of $z=\|w\|^2$ (c). Dots mark bases; solid curves transport tangent circles of identical radii across panels. Posterior contours depend on the target law. Maps and volume factors: \cref{app:metric-examples}.}
 \label{fig:metric-geometry}
\end{figure*}

We prove positive Wasserstein gaps in two regression families, one flat and one intrinsically curved. The curved gap persists even for bases escaping to infinity. Both gaps give sharp predictive bounds as observation noise and error at the observed input vanish. For the scalar parabola, we certify the limiting gap in the interval $[0.02660,0.02664]$.

We investigate neural predictive errors using quadrature and joint fitting with a free base. Holding tube geometry fixed isolates the role of probability weights. A larger network tests geodesic versus affine transport.

\section{Background and Related Work}\label{sec:background}
\subsection{From Local Gaussian to Geodesic Transport}\label{sec:local-uncertainty}
Ordinary Laplace adds a Gaussian perturbation to the MAP. Riemannian Laplace treats the perturbation as an initial velocity at a base point $p$ and follows the geodesic for one unit of time:
\begin{equation}\label{eq:geodesic-sample}
 V\sim\mathcal N(\mu,\Sigma),\qquad \Theta=\operatorname{Exp}^{g}_{p}(V).
\end{equation}
Here $\mu$ and $\Sigma$ describe initial velocities, and $\Exp_p^g$ gives the endpoint under metric $g$. In \cref{fig:metric-geometry}, a constant metric gives $p+V$ (a); a varying flat metric admits coordinates that straighten geodesics (b); intrinsic curvature cannot be removed this way (c). None of these properties specifies the posterior density.

Write $T_\#\nu$ for the law of $T(X)$ when $X\sim\nu$ (the pushforward). For a fixed metric $g$ and base point $p$ in parameter space $\mathcal M$, define
\begin{equation}\label{eq:transport-family}
 \mathcal G_{g,p}=\left\{(\Exp_p^g)_\#\N(\mu,\Sigma):\;\substack{\mu\in T_p\mathcal M\\\Sigma\succeq0}\right\},
\end{equation}
where $T_p\mathcal M$ is the tangent space. We allow any mean and positive-semidefinite covariance, and set $\mathcal G_g=\bigcup_p\mathcal G_{g,p}$. Write $\Law(X)$ for the distribution of $X$. Densities also denote their probability measures.

A posterior mode depends on the volume measure used to define its density. If $U$ is the negative log posterior density relative to Lebesgue measure, then the density relative to the volume of a positive-definite metric matrix $M$ is proportional to $e^{-U(\theta)}/\sqrt{\det M(\theta)}$. Thus the Euclidean and Hausdorff MAPs, when attained, are
\begin{align}
\hat\theta_E&\in\arg\min_\theta U(\theta),\label{eq:euclidean-map}\\
\hat\theta_H&\in\arg\min_\theta\big[U(\theta)+\tfrac12\log\det M(\theta)\big].\label{eq:hausdorff-map}
\end{align}
The modes may differ without changing the posterior measure \citep{jermyn2005,kristiadi2023}. Standard RLA-F uses a mode and local Fisher-plus-prior precision; our family allows any base and tangent Gaussian.

\subsection{Position Relative to Existing Approaches}\label{sec:related}
\citet{yu2024} establish RLA-F exactness in Bernstein--von Mises regimes and certain reparameterized Gaussian models with invariant priors and Hessian--Fisher matching at the Hausdorff MAP. Our non-identifiable models lie outside these regimes. We use known exponential transport singularities \citep{kurtek2012,chevallier2022,mardia2025} to rule out representation at nonvertex bases. \citet{hartmann2026} approximate the log map using Fisher--Rao and prior geometry, then sample by least squares. That alternative transport and loss-graph metrics are outside our scope.

\citet{dacosta2026} construct flat metrics whose exponentials realize exact transports for smooth, strictly positive densities on $\mathbb R^d$. The metric can depend on the target law, as can CDF maps and flows \citep{rosenblatt1952,rezende2015,papamakarios2021}. We instead fix the metric prescribed by the model and prior.

Fisher-based variational inference can retain residual posterior terms after exact metric flattening \citep{knollmuller2019,frank2021}. Riemannian MCMC preserves a specified law \citep{girolami2011}, and constrained sampling and manifold lifting account for volume across level sets \citep{graham2017,au2023}. In physics-constrained inverse problems, \citet{xu2026} distinguish Euclidean-tube conditioning from the residual-noise limit and compare the same sampler with and without coarea weighting.

Predictive expressivity limits are known for mean-field and dropout \citep{foong2020}. Other methods exploit directions that affect observed and unobserved predictions differently \citep{roy2024,miani2025,jacobsen2026}. Tubular Laplace uses a low-loss spine and transverse Gaussians \citep{david2026trl}. We link this distinction to expressivity and limiting posterior weights.

\begin{figure*}[t]
 \centering
 \begin{minipage}[t]{0.485\textwidth}
  \centering\small\textbf{(a) Non-identifiability}\par
  \includegraphics[width=\linewidth]{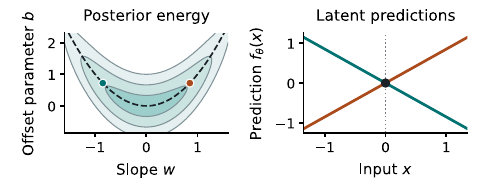}
 \end{minipage}\hfill
 \begin{minipage}[t]{0.485\textwidth}
  \centering\small\textbf{(b) Probability along the ridge}\par
  \includegraphics[width=\linewidth]{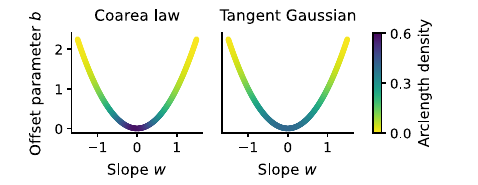}
 \end{minipage}
 \caption{The training likelihood ridge $b=w^2$. (a) The two marked points predict zero at $x=0$ and differ elsewhere. Shading shows posterior energy at $\alpha=8$. (b) The exact limiting posterior and transported unit tangent Gaussian assign different densities per unit arclength on the same parabola (\cref{app:level-set-regression}).}
 \label{fig:training-level-set}
\end{figure*}

\section{A Regression Example with Flat Fisher Geometry}\label{sec:model}
\subsection{What Is Left Uncertain by the Observation?}
Consider the scalar predictor
\begin{equation}\label{eq:model}
 f_\theta(x)=b-h(w)+wx,\qquad \theta=(b,w)\in\mathbb R^2,
\end{equation}
where $h$ is smooth and $h(0)=h'(0)=0$. This is a straight line as a function of $x$: $w$ is the slope and $b-h(w)$ is the intercept. The nonlinearity lies in the parameterization, with $b$ acting as an offset parameter.

Observe $y=0$ at $x=0$ with Gaussian noise of precision $\alpha>0$ (variance $1/\alpha$), and place a standard Gaussian prior on $(b,w)$. The observation constrains the intercept but cannot identify the slope: every point on $b=h(w)$ maximizes the likelihood. For $h(w)=w^2$, the two points $(b,w)=(0.7225,\pm0.85)$ in \cref{fig:training-level-set}(a) both predict zero at the observation, yet give the functions $f_\theta(x)=\pm0.85x$.

The exact posterior $(B,W)\sim\Pi_\alpha$ has Lebesgue density proportional to $e^{-U_\alpha(b,w)}$, where
\begin{equation}\label{eq:energy}
 U_\alpha(b,w)=\tfrac\alpha2[b-h(w)]^2+\tfrac12(b^2+w^2).
\end{equation}
As noise decreases, the posterior concentrates near this graph. Its distribution over slopes determines the remaining uncertainty in predictions at $x\ne0$.

\subsection{Straightening the Fisher Geometry}
The Jacobian $J=(1,-h'(w))$ vanishes on displacements tangent to $b=h(w)$. For Gaussian observations, the likelihood Fisher equals the generalized Gauss--Newton (GGN) matrix $G_\alpha=\alpha J^\top J$ \citep{martens2020,immer2021}. Adding the prior precision gives $A_\alpha=G_\alpha+I_2$; the observed posterior Hessian can also contain a residual term (\cref{app:kl}). We use the positive-definite metric $M_{\alpha,\varepsilon}=G_\alpha+\varepsilon I_2$, $\varepsilon>0$. The prior-matched choice is $M_\alpha=M_{\alpha,1}=A_\alpha$, and $\mathcal G_{M_{\alpha,\varepsilon}}$ denotes its transport family.

We first use this prior-matched metric. The squared length of a small displacement $(db,dw)$ is
\begin{align}
 d\ell^2&=db^2+dw^2+\alpha[db-h'(w)dw]^2\notag\\
 &=a[db-c\,h'(w)dw]^2+[1+c\,h'(w)^2]dw^2,\label{eq:matched-line-element}
\end{align}
where $a=1+\alpha$ and $c=\alpha/a$. The first squared term becomes $dr^2$ under $r=\sqrt a[b-c\,h(w)]$. The second is the squared arclength element of the auxiliary graph $(w,\sqrt c\,h(w))$. We therefore introduce signed arclength from the origin,
\begin{equation}\label{eq:arc}
 g_c(w)=\sqrt{1+c\,h'(w)^2},\qquad s_c(w)=\int_0^w g_c(u)\,du.
\end{equation}
Since $g_c\geq1$, $s_c$ is strictly increasing and covers $\mathbb R$. In $(r,s_c(w))$ coordinates the metric becomes $d\ell^2=dr^2+ds^2$: the geometry is globally Euclidean despite the nonlinear parameterization. At finite precision, the auxiliary graph need not coincide with the likelihood ridge; they coincide as $c\to1$. Both $g_c$ and $s_c$ are defined for $c\in[0,1]$.

For general $\varepsilon>0$, put $\delta=\alpha/(\alpha+\varepsilon)$ and define $g_\delta,s_\delta$ by \eqref{eq:arc} with $c$ replaced by $\delta$.
\begin{proposition}[Global isometry]\label{prop:isometry}
For every $\alpha,\varepsilon>0$, the map
\begin{equation}\label{eq:isometry}
 \begin{split}T_{\alpha,\varepsilon}(b,w)=\big(&\sqrt{\alpha+\varepsilon}[b-\delta\,h(w)],\\ &\sqrt\varepsilon\,s_\delta(w)\big)\end{split}
\end{equation}
is a global Euclidean isometry of $(\mathbb R^2,M_{\alpha,\varepsilon})$. For base $p$ and velocity $v$, its exponential is
\begin{equation}\label{eq:exponential}
 \begin{split}\Exp_p^{M_{\alpha,\varepsilon}}(v)={}&T_{\alpha,\varepsilon}^{-1}\big(T_{\alpha,\varepsilon}(p)\\ &+DT_{\alpha,\varepsilon}(p)v\big).\end{split}
\end{equation}
\end{proposition}
Equation~\eqref{eq:exponential} describes a straight step in the new coordinates followed by a map back to $(b,w)$ (\cref{app:scalar-expressivity}). The endpoint in the new coordinates is an invertible affine function of the initial velocity. Consequently, the transport family is exactly the family of Gaussian laws in those coordinates, even at a fixed base.

\subsection{The Longitudinal Posterior Law}\label{sec:expressivity}
To compare the exact posterior with this family, use the same coordinates with $\varepsilon=1$. Completing the square in the posterior energy gives
\begin{equation}\label{eq:square}
 \begin{aligned}2U_\alpha&=a[b-c\,h(w)]^2+E_c(w),\\E_c(w)&=w^2+c\,h(w)^2.\end{aligned}
\end{equation}
Thus $B\mid W=w$ is $\mathcal N(c\,h(w),1/a)$. Integrating over $b$ contributes the constant $\sqrt{2\pi/a}$, leaving the slope density
\begin{equation}\label{eq:pc}
 p_c(w)=Z_c^{-1}e^{-E_c(w)/2},
\end{equation}
where $Z_c$ is the normalizing integral. The transverse coordinate $R=\sqrt a[B-c\,h(W)]$ standardizes the same conditional Gaussian at every slope. Consequently $R\sim\mathcal N(0,1)$ independently of $W$, and hence independently of $S=s_c(W)$.

The only remaining question is the distribution of $S$. Since $ds_c=g_c(w)dw$, the change of variables gives its density per unit arclength:
\begin{equation}\label{eq:target-s}
 p_{S,c}(s_c(w))=\frac{p_c(w)}{g_c(w)}=\frac{e^{-E_c(w)/2}}{Z_cg_c(w)}.
\end{equation}
Because the transverse coordinate is already Gaussian and independent of $S$, \cref{prop:isometry} reduces exact representation to Gaussianity of this longitudinal law:
\begin{equation}\label{eq:scalar-representability-reduction}
 \Pi_\alpha\in\mathcal G_{M_\alpha}\quad\Longleftrightarrow\quad p_{S,c}\text{ is Gaussian}.
\end{equation}
\begin{theorem}[Fixed-metric expressivity]\label{thm:expressivity}
For every $\alpha>0$, $\Pi_\alpha$ of \eqref{eq:energy} belongs to $\mathcal G_{M_\alpha}$ if and only if $h\equiv0$. More generally $p_{S,c}$ is non-Gaussian for every $c\in(0,1]$ when $h\not\equiv0$.
\end{theorem}
The proof in \cref{app:scalar-expressivity} compares the squared chord length $E_c(w)$ with the squared arclength to $(w,\sqrt c\,h(w))$:
\begin{equation}\label{eq:arc-chord}
 s_c(w)^2\geq E_c(w).
\end{equation}
The density in \eqref{eq:target-s} has a unique mode at zero. A Gaussian equal to it must therefore have mean zero, and matching the height at the mode fixes its standard deviation at $Z_c/\sqrt{2\pi}<1$ when $h\not\equiv0$. The arc--chord inequality then forces the inverse $s_c^{-1}(s)$ to remain bounded as $s\to+\infty$, contradicting its range $\mathbb R$ (\cref{app:scalar-expressivity}). This argument also covers $c=1$, the zero-noise limit; \cref{app:regularization} treats arbitrary $\varepsilon>0$.

Standard RLA-F at the common MAP $(0,0)$ uses independent standard normals $(R,S)$ and recovers $B\mid W$ exactly. For $h(w)=w^2$, its slope density relative to $dw$ has exactly two modes if and only if $\alpha>1/3$; otherwise its unique mode is zero. The true slope density is unimodal (\cref{app:kl}). This concerns the predictive slope, not modality in arclength. Exact sampling instead draws $S$ from $p_{S,c}$ (\cref{app:scalar-expressivity}).

\section{From Posterior Mismatch to Predictive Error}\label{sec:prediction}
Different parameter laws can give the same predictive law, so Theorem~\ref{thm:expressivity} leaves open whether the mismatch affects predictions. In the scalar model, the slope enters the prediction through the decomposition
\begin{equation}\label{eq:scalar-predictor-decomposition}
 f_\theta(x)=f_\theta(0)+xw.
\end{equation}
As the prediction at the observed input concentrates at zero, uncertainty at $x\ne0$ comes from $xW$. Multiplication by a nonzero $x$ is invertible, so recovering this limiting predictive distribution requires recovering the slope law.

Failure of exact representation still leaves a possibility: Gaussian transports might approximate the slope law arbitrarily well. We measure this using the first Wasserstein distance $W_1$, the smallest expected distance over all couplings of two laws \citep{gibbs2002,villani2009}. By \cref{prop:isometry}, every candidate slope law is an inverse arclength image of a Gaussian. Its best attainable error is
\begin{equation}\label{eq:gap}
 D_c=\inf_{\mu\in\mathbb R,\,\tau\geq0} W_1\big((s_c^{-1})_\#\mathcal N(\mu,\tau^2),p_c\big).
\end{equation}
Here $\tau$ is the longitudinal standard deviation. If $D_c=0$, applying $s_c$ to a convergent sequence of candidate slope laws gives Gaussian laws converging weakly to $p_{S,c}$. Gaussian laws are closed under weak limits (including point masses), contradicting Theorem~\ref{thm:expressivity}. \Cref{app:gap} proves positivity, continuity up to $c=1$, and attainment.

Let $Q^x$ and $P_\alpha^x$ be the latent predictive laws under $Q$ and the exact posterior. Write $e_x=W_1(Q^x,P_\alpha^x)$, where $e_0$ is the observed-input (ID) error and $e_x$ for $x\ne0$ is OOD. The exact mean absolute intercept $\eta_\alpha=\E_{\Pi_\alpha}|f_\theta(0)|$ vanishes as noise decreases. The following result separates intercept and slope errors.
\Needspace{8\baselineskip}
\begin{theorem}[Finite-noise tradeoff and persistent OOD error]\label{thm:prediction}
Suppose $h\not\equiv0$. For every $\alpha>0$ and $Q\in\mathcal G_{M_\alpha}$,
\begin{equation}\label{eq:tradeoff}
 e_x+e_0+2\eta_\alpha\geq |x|D_c.
\end{equation}
Here $D_c>0$ for $c\in(0,1]$, $D_c\to D_1$ as $c\to1$, and $\eta_\alpha\to0$ as $\alpha\to\infty$. Consequently, for every fixed $x\ne0$ and any sequence with $e_0\to0$,
\begin{equation}\label{eq:oodlimit}
 \liminf_{\alpha\to\infty}e_x\geq |x|D_1>0.
\end{equation}
\end{theorem}
At finite noise the bound can be vacuous because of the intercept terms. It is sharp as noise vanishes: admissible sequences with $e_0\to0$ can approach $|x|D_1$ arbitrarily closely (\cref{app:prediction}). For $h(w)=w^2$, our computer-assisted enclosure is $0.02660\le D_1\le0.02664$ (\cref{app:d1-certificate}), so the optimal limiting error is approximately $0.0266|x|$, or $0.044$ target standard deviations for $x\ne0$.

\section{Beyond Flat Geometry}\label{sec:radial}
\subsection{Two Mechanisms That Prevent Exact Representation}\label{sec:criteria}
The scalar proof pulls the posterior back through the exponential and shows that the tangent law is not Gaussian. This test applies wherever the exponential has a global inverse. Singularities of the exponential can provide a second obstruction.

Let $(\mathcal M,g)$ be a complete connected Riemannian $n$-manifold, and let the target $\Pi$ have a locally bounded density relative to Riemannian volume $\operatorname{vol}_g$. The family is defined in \eqref{eq:transport-family}.
\begin{proposition}[Log-coordinate criterion]\label{prop:log-criterion}
If $\operatorname{Exp}^{g}_p$ is a global diffeomorphism, then $\Pi\in\mathcal G_{g,p}$ if and only if $(\operatorname{Log}^{g}_p)_\#\Pi$ is Gaussian, with $\operatorname{Log}^{g}_p=(\operatorname{Exp}^{g}_p)^{-1}$.
\end{proposition}
Curvature alone does not decide invertibility: hyperbolic space has negative curvature and globally invertible exponentials \citep{lee2018}. When the exponential loses rank, a small ball of velocities maps to a disproportionately small volume but retains its Gaussian mass. A locally bounded target density cannot assign that much mass to so little volume.
\begin{proposition}[Critical-point obstruction]\label{prop:critical}
If $D\operatorname{Exp}^{g}_p(v_*)$ has rank below $n$ at any $v_*\in T_p\mathcal M$, then $\Pi\notin\mathcal G_{g,p}$.
\end{proposition}
Additional preimages cannot remove the excess mass near a critical value. A degenerate Gaussian cannot match the target either, because its image has zero volume. On a simply connected manifold, these two criteria exhaust the possibilities.
\begin{proposition}[Characterization on simply connected manifolds]\label{prop:global-characterization}
If $\mathcal M$ is also simply connected, then $\Pi\in\mathcal G_g$ if and only if there exists a base $p$ for which $\operatorname{Exp}^{g}_p$ is a global diffeomorphism and $(\operatorname{Log}^{g}_p)_\#\Pi$ is Gaussian.
\end{proposition}
\Cref{app:criteria} proves the criteria and completeness of the regression metrics. The next model exhibits both obstructions, depending on the base.

\subsection{A Coupled Multidimensional Regression Model}
Replace the scalar slope by a vector $w\in\mathbb R^d$, $d\geq2$, and take $x\in\mathbb R^d$ and $b\in\mathbb R$:
\begin{equation}\label{eq:curvedmodel}
 f_\theta(x)=b-\|w\|^2+w^\top x,\quad \theta=(b,w).
\end{equation}
With a standard Gaussian prior and a response $y\in\mathbb R$ observed at $x=0$ with precision $\alpha>0$, the likelihood level set is the paraboloid $b=\|w\|^2+y$. The posterior marginal density of the slope depends only on its radius $\rho=\|w\|$:
\begin{equation}\label{eq:radial-posterior}
 p^{\rm sl}_{c,y}(w)\propto\exp[-\tfrac12\{\rho^2+c(\rho^2+y)^2\}],
\end{equation}
where $c=\alpha/(1+\alpha)$. This rotational symmetry will simplify the analysis at the vertex.

The likelihood Jacobian is $J=(1,-2w^\top)$ and $M_{\alpha,\varepsilon}=\alpha J^\top J+\varepsilon I_{d+1}$ for $\varepsilon>0$. As before, an offset transformation separates one part of the Fisher metric from the rest. With $\delta=\alpha/(\alpha+\varepsilon)$ and $r_\varepsilon=\sqrt{\alpha+\varepsilon}(b-\delta\rho^2)$, we have
\begin{equation}\label{eq:radialmetric}
 d\ell^2=dr_\varepsilon^2+\varepsilon\,dw^\top(I_d+4\delta ww^\top)dw.
\end{equation}
The unscaled slope metric $g^{\rm sl}_\delta=I_d+4\delta ww^\top$ is the induced metric of the graph $(w,\sqrt\delta\|w\|^2)$. Unlike a curve, this surface has multiple tangent directions and positive sectional curvature in its slope planes \citep{tanaka1992,shiohama2003,itoh2011} (\cref{app:radial}). The full metric is a product; mixed offset--slope planes have zero curvature. In a product geometry, the exponential acts separately on its components, so the slope law is determined by the Gaussian slope velocity marginal, even if that velocity is correlated with the offset velocity.

\begin{theorem}[Curved-metric expressivity]\label{thm:curved}
For every $d\geq2$, $\alpha>0$, $\varepsilon>0$, and $y\in\mathbb R$, the exact posterior is outside $\mathcal G_{M_{\alpha,\varepsilon}}$.
\end{theorem}
The proof separates the vertex from all other bases. At $w_0=0$, the slope exponential is globally invertible. Rotational symmetry would require the slope-law pullback to be a centered isotropic Gaussian, but its radial density has incompatible tails. At every $w_0\ne0$, we instead construct a velocity at which the exponential loses rank. The endpoint is conjugate to the base, and \cref{prop:critical} rules out exact representation. Both constructions are given in \cref{app:radial}.

\subsection{A Positive Gap with Unrestricted Base Points}\label{sec:radial-gap}
Failure of exact representation at each base point does not rule out arbitrarily accurate fits as the starting point moves. We now specialize to $y=0$ and $\varepsilon=1$.

Let $P_c$ denote the slope law in \eqref{eq:radial-posterior} at zero response, and let $g_c^{\rm sl}=I_d+4cww^\top$. The candidate slope laws are
\begin{equation}\label{eq:curved-family}
\mathcal A_c=\left\{(\Exp_{w_0}^{g_c^{\rm sl}})_\#\N(\mu,\Sigma)\ \middle|\ \substack{w_0,\mu\in\R^d\\\Sigma\succeq0}\right\}.
\end{equation}
Both the target and the family extend to $c=1$. In several dimensions, an individual prediction observes only one projection of $W$. It is useful to distinguish the best error in the joint slope distribution (Euclidean transport cost) from the best worst-direction error:
\begin{align}
 D_c^{\rm curv}&=\inf_{Q\in\mathcal A_c} W_1(Q,P_c),\label{eq:curved-slope-gap}\\
 \Delta_c&=\inf_{Q\in\mathcal A_c}\sup_{\|u\|=1}W_1((u^\top)_\#Q,(u^\top)_\#P_c).\label{eq:projected-slope-gap}
\end{align}
For $0<c_0\leq1$, write $D,\Delta$ for the infima of these two gaps over $[c_0,1]$.
\begin{theorem}[Uniform separation in the curved model]\label{thm:radial-gap}
For $y=0$, $\varepsilon=1$, $d\geq2$, and $0<c_0\leq1$, $D\geq\Delta>0$. More strongly, if $c_n\to c_*>0$ with $c_n\in(0,1]$, no sequence $Q_n\in\mathcal A_{c_n}$ converges weakly to $P_{c_*}$.
\end{theorem}
For base points in a bounded region, endpoint laws can approach the target only if the velocity laws remain tight. A subsequence then produces a Gaussian limit, contradicting \cref{thm:curved}. A distant starting point requires a different argument: a growing inward velocity can still bring the endpoint back to a bounded region.

To return to a bounded region, a geodesic must start almost radially inward. Its initial speed must compensate for a quadratic correction in the rescaled transverse velocity, whose coefficient grows logarithmically with the starting radius. For Gaussian velocities, every possible limiting radial arclength $S$ therefore has the form $|a+\ell^\top G-G^\top AG|$, where $G\sim\N(0,\Id_d)$ and $A\succeq0$ (\cref{app:radial-gap}). Thus moving the starting point arbitrarily far away still leaves a restricted class of radial distributions.

None of these laws matches the target. If $A\ne0$, its tails force $\E e^{tS^2}=\infty$ for every $t>0$, while the target has a finite moment for small $t$. If $A=0$ and $\ell\ne0$, the law is a folded Gaussian: its mass within arclength $\epsilon$ of the vertex is of order $\epsilon$, rather than the target's $\epsilon^d$. The remaining case is a point mass. These alternatives exclude escaping bases, although the positive gap constants remain uncomputed.

\subsection{Predictive Consequences}
At $ru$, with $r>0$ and $\|u\|=1$, the prediction is $f_\theta(0)+ru^\top w$. One input probes one slope projection; the joint predictions at coordinate-axis inputs $re_i$ form $rW+f_\theta(0)\mathbf 1_d$ and recover the slope as the intercept vanishes. For $Q_\alpha\in\mathcal G_{M_{\alpha,1}}$, let $e_\alpha(x)$ and $e^{\rm joint}_{\alpha,r}$ be the marginal and joint latent predictive $W_1$ errors, the latter using Euclidean cost at those $d$ axis inputs. Define $\eta_\alpha$ as before.
\Needspace{11\baselineskip}
\begin{theorem}[Curved-model predictive bounds]\label{thm:radial-prediction}
For any $r>0$ and $c\in[c_0,1)$ at finite $\alpha$,
\begin{align}
 \sup_{\|u\|=1}e_\alpha(ru)+e_\alpha(0)+2\eta_\alpha&\geq r\Delta_c,\label{eq:radial-ood}\\
 e^{\rm joint}_{\alpha,r}+\sqrt d[e_\alpha(0)+2\eta_\alpha]&\geq rD_c^{\rm curv}.\label{eq:radial-joint}
\end{align}
There is also a finite set of directions, fixed independently of $\alpha$ and $Q_\alpha$, for which the first inequality holds with the maximum over that set and $r\Delta/2$ on the right.
\end{theorem}
As noise vanishes with $e_\alpha(0)\to0$, the limit inferiors of the worst-direction and joint errors are at least $r\Delta_1$ and $rD_1^{\rm curv}$. Both constants are sharp, possibly along different admissible sequences (\cref{app:radial-prediction,app:radial-sharpness}). The direction of large error can depend on the fit. The finite-set result shows that a fixed test set can detect it, but is existential: explicit directions and thresholds require quantitative bounds on the curved gap.

\section{Geometry and Posterior Mass at Small Noise}\label{sec:small-noise}
Let $F:\R^P\to\R^m$ collect the training predictions and $J=DF$. The level set $S_y=F^{-1}(y)$ contains the parameters predicting the observed response vector $y$. For Gaussian noise of variance $1/\alpha$ and a standard Gaussian prior, the metric is $M_\alpha=\Id_P+\alpha J^\top J$.

Tangent velocities satisfy $Jv=0$; normal motion becomes increasingly expensive as $\alpha$ grows. For $C^3$ predictions and fixed initial tangent velocity, geodesics starting on $S_y$ approach its Euclidean-induced geodesics at rate $O(\alpha^{-1})$ in position and velocity. This holds on finite intervals where the limiting path exists and $J$ has full row rank. Training predictions drift by the same order, and sectional curvature on null planes approaches the level-set curvature (\cref{prop:curvature-scaling,cor:level-set-curvature,prop:level-set-dynamics}). To compute posterior mass along $S_y$, however, we must integrate over the normal directions.

Two points on $S_y$ can have equal prior density and likelihood but receive different limiting posterior weight. If the likelihood decays more slowly perpendicular to the set at one point, integrating over its neighborhood contributes more mass (\cref{fig:transverse-volume}). To compute this contribution, let $N_\theta$ be an orthonormal normal frame and $J_\perp=JN_\theta$. At a regular point, the leading Gaussian covariance in the normal directions is
\begin{equation}\label{eq:normal}
 \Sigma_\perp(\theta)=[\alpha J_\perp^\top J_\perp]^{-1}.
\end{equation}
\Needspace{3\baselineskip}
The square root of its determinant measures the volume scale of the transverse likelihood. Suppose $DF$ has full row rank on $F^{-1}(B_{r_0}(y))$ for some open response ball $B_{r_0}(y)$. Assume the prior-weighted fiber integrals are continuous at $y$ for every bounded continuous test function, with a positive finite normalizing integral there. The coarea formula gives the posterior's weak limit $\nu_y$ on $S_y$ \citep{graham2017,au2023,xu2026}.
\begin{equation}\label{eq:level-set-mass-main}
 \begin{aligned}\frac{d\nu_y}{d\operatorname{vol}_{S_y}}(\theta)&\propto\frac{p_{\rm prior}(\theta)}{\sqrt{\det(JJ^\top)}}\\&\propto p_{\rm prior}(\theta)\sqrt{\det\Sigma_\perp(\theta)}.\end{aligned}
\end{equation}
Here $\operatorname{vol}_{S_y}$ is Euclidean-induced volume, $p_{\rm prior}$ is the prior Lebesgue density, and the common factor $\alpha^{-m/2}$ cancels. For $C^2$ predictions and a locally positive continuous prior, \cref{app:level-set-probability} gives the normal expansion and coarea assumptions.

In the parabolic example $b=w^2$, the prior evaluated on the curve is proportional to $e^{-(w^2+w^4)/2}$ and $J=(1,-2w)$. Hence the limiting posterior per unit arclength is proportional to
\begin{equation}\label{eq:parabolic-arclength-density}
 \frac{e^{-(w^2+w^4)/2}}{\sqrt{1+4w^2}}.
\end{equation}
This is precisely the longitudinal law from \eqref{eq:target-s} at $c=1$. Standard RLA-F instead uses a standard Gaussian in signed arclength. Figure~\ref{fig:training-level-set}(b) illustrates the resulting difference on the very same parabola.

Tubular Laplace separates longitudinal and transverse uncertainty using a discrete low-loss spine and low-rank Gaussian perturbations \citep{david2026trl}. Coarea gives the limiting anchor law on the full regular level set. Draw $\theta_S\sim\nu_y$, then $\xi\mid\theta_S\sim\mathcal N(0,\Sigma_\perp(\theta_S))$, and return $\theta_S+N_{\theta_S}\xi$. Under the coarea conditions this tube has the exact posterior's weak limit, since its normal displacement vanishes. At finite noise it is only a leading-order approximation. Manifold lifting instead uses an augmented graph and weighted law projecting to the exact finite-noise posterior \citep{au2023}; see \cref{app:lifted-fisher}.

\section{Numerical Experiments}\label{sec:numerics}
\subsection{Fitting the Tangent Gaussian}
Table~\ref{tab:gap-decomposition} compares tangent covariance choices at the same base point. The Hessian of the negative log posterior density relative to metric volume gives a larger error than standard RLA-F (\cref{app:volume-hessian}). Fitting the variance for slope $W_1$ reduces the error to $0.02664$, close to the certified optimum over all means and scales (\cref{app:d1-certificate}).
\begin{table}[!ht]
 \centering
 \caption{Limiting slope error for $h(w)=w^2$, $y=0$, $\varepsilon=1$. Here $\tau^2$ is the tangent slope variance.}
 \label{tab:gap-decomposition}
 \small
 \setlength{\tabcolsep}{4pt}
 \begin{tabular}{@{}lrr@{}}
  \toprule
  Candidate or infimum & $\tau^2$ & Slope $W_1$ \\
  \midrule
  Standard RLA-F & $1.0000$ & $0.08749$ \\
  Volume-density Hessian & $0.2000$ & $0.18775$ \\
  Best numerical fit & $0.6435$ & $0.02664$ \\
  Certified interval for $D_1$ & --- & $[0.02660,0.02664]$ \\
  \bottomrule
 \end{tabular}
\end{table}

\subsection{Longitudinal Mass with Fixed Tube Geometry}
We compare two tubes around the parabola and paraboloid. Both use the same level set, normals, and normal covariance. Tubular--Prior weights anchors by the prior density per unit surface volume; Tubular--Coarea also accounts for the transverse width in \eqref{eq:level-set-mass-main}. We compute predictive $W_1$ at the observed input and at unit distance by quadrature.

\begin{figure*}[t]
 \centering
 \includegraphics[width=\textwidth]{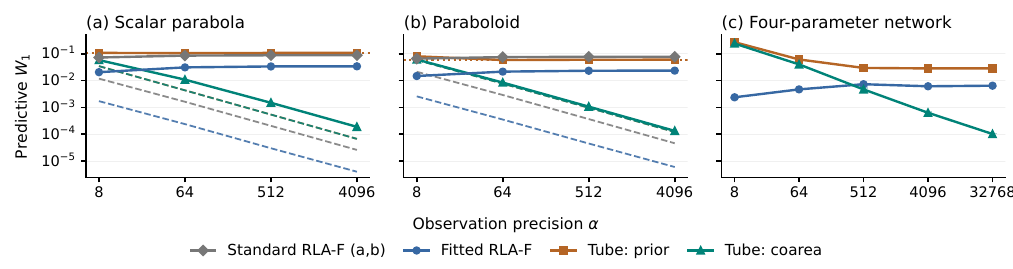}
 \caption{Native predictive $W_1$. (a,b) Solid: unit-distance error; dashed: observed-input error; dotted: prior-only tube limit. RLA-F uses a vertex base and the fit minimizes forward KL. (c) Held-out exterior error, free-base joint fit; lines show the original responses and bands the range over four vectors. The two tubes differ only in anchor weights.}
 \label{fig:prediction}
 \label{fig:bnn4-precision}
\end{figure*}

Figure~\ref{fig:prediction}(a,b) shows that the tubes have similar errors at the observed input, yet differ away from it. At $\alpha=4096$, coarea weighting reduces OOD error from $0.107059$ to $0.000188$ for the parabola and from $0.059742$ to $0.000133$ for the paraboloid. At $\alpha=8$, the forward-KL RLA-F fit is more accurate OOD than either tube.

The prior-only anchor law favors larger radii $\rho$. Its limiting error at unit distance is
\begin{equation}\label{eq:tube-prior-plateau}
 \kappa_d\big[\E_{\mathrm{Prior}}\rho-\E_{\mathrm{Coarea}}\rho\big],
 \qquad \kappa_1=1,\quad \kappa_2=2/\pi .
\end{equation}
These limits are $0.107127$ and $0.059791$, respectively. The coarea tube matches the limiting slope law and its OOD error vanishes. \Cref{app:tubular-ablation} derives the limits and includes anchor-only controls.

\subsection{A Neural Network with a Deterministic Reference}
\label{sec:bnn4-quadrature}
Can a similar mismatch be detected in a neural network? We use $f_\theta(x)=b+a\tanh(wx+u)$ with independent standard normal priors. Three observations leave a one-dimensional set of exact fits wherever the training Jacobian has rank three. Given $(w,u)$, the posterior of $(b,a)$ is Gaussian; integrating it analytically leaves a two-dimensional quadrature. We use four response vectors generated by perturbing predictions of the same network at the same three inputs (\cref{app:bnn4-extended}).

We compare fits at the Hausdorff MAP with geodesic fits that also optimize the base. Matching the individual predictive laws need not recover their dependence. We therefore form a vector of predictions at $(-4,-2,0,2,4)$ and match its one-dimensional projections. The loss combines standardized quantile errors at observed inputs and over these projections:
\begin{equation}\label{eq:bnn4-loss-main}
 \mathcal L_\lambda=\lambda\mathcal L_{\rm ID}+(1-\lambda)\mathcal L_{\rm joint}.
\end{equation}
Unless stated otherwise, $\lambda=0.5$. We evaluate sliced $W_1$ in 96 directions distinct from the 24 fitting directions, and marginal $W_1$ at ten held-out exterior inputs. All reported four-parameter errors are in native units.

\begin{table}[!ht]
 \centering
 \caption{Four-parameter network, original responses, $\alpha=4096$. Joint fitting; only the free-base fit has the additional optimization stage.}
 \label{tab:bnn4-main}
 \small
 \setlength{\tabcolsep}{3pt}
 \begin{tabular}{@{}lrrr@{}}
 \toprule
 Method & ID $W_1$ & Ext. $W_1$ & Sliced $W_1$\\
 \midrule
 Laplace & 0.09738 & 0.14007 & 0.13828\\
 RLA-F & $3.83\times10^{-5}$ & 0.07650 & 0.09146\\
 Fitted affine & 0.000695 & 0.12746 & 0.14201\\
 Fitted RLA-F, fixed & $2.15\times10^{-5}$ & 0.00664 & 0.00800\\
 Fitted RLA-F, free & $1.82\times10^{-5}$ & 0.00610 & 0.00765\\
 \bottomrule
 \end{tabular}
\end{table}

\paragraph{Residual error.}
Table~\ref{tab:bnn4-main} shows a substantial improvement after fitting. With the base free, increasing the optimization budget reduces exterior error from $0.00628$ to $0.00610$. The fixed-base fit reaches $0.00664$ with a smaller budget. At $\alpha=8$, joint rather than marginal fitting reduces sliced $W_1$ from $0.05031$ to $0.00338$; at high precision the objectives give similar errors.

When $\alpha$ increases from 4096 to 32768, ID error decreases for all four response vectors, while exterior error stays between $0.00588$ and $0.00644$ at the highest precision (Figure~\ref{fig:prediction}(c)). The sliced errors also remain near $0.007$--$0.008$. At 32768, exterior errors are at least 27 times the measured sampling discrepancy; the ID errors are near their own sampling discrepancy. Quadrature refinement changes the exterior metric by less than $7\times10^{-7}$, and the two geodesic integrators agree on the checked predictions to within $8\times10^{-11}$.

Could the balance of the fitting loss explain the residual? For the original responses at $\alpha=32768$, varying $\lambda$ from $0.1$ to $0.9$ changes exterior error by less than the sampling discrepancy. Setting $\lambda=0$ reduces exterior error by $8.2\%$, but the ID error rises to 1.36 reference standard deviations. The joint loss still uses the development inputs, not the held-out exterior inputs. The tested weights therefore offer little improvement while preserving ID accuracy.

\paragraph{Changing the anchor weights.}
Figure~\ref{fig:prediction}(c) compares tubes with the same response curve and normal perturbation law. At 32768, coarea weighting reduces exterior error from $0.025$--$0.028$ to about $10^{-4}$ across the four response vectors, a 227--277-fold reduction. The fitted geodesic approximation has lower exterior error at low precision and lower ID error for the original responses at high precision. The ablation isolates the effect of probability weights in the small-noise regime.

\subsection{Geodesic versus Affine Transport in a Larger Network}
\label{sec:empirical}
We also use a ten-parameter, three-unit tanh network with observations at $-1,0,1$. Both transports start at the Euclidean MAP with the same Fisher-plus-prior Gaussian. Their tangent means and covariances are fitted to HMC predictive quantiles within $[-4,4]$, with separate evaluation chains.

At $\alpha=4096$, fitting reduces median exterior error from $0.313$ to $0.0225$ across five datasets; the affine fit reaches $0.206$ with a larger budget. Errors here are standardized by predictive standard deviations. Beyond the fitting window ($4<|x|\leq8$), the fixed candidates give errors of $0.0224$ and $0.232$, respectively. All five paired intervals favor geodesic transport at the prespecified factor-of-two margin in both regions.

Within the fitting window the geodesic residual is close to the HMC split discrepancy. This reference cannot resolve the residual as quadrature does in the smaller model (\cref{app:bnn-matched,app:bnn-extrapolation}).

\section{Discussion and Conclusion}\label{sec:discussion}
Following a posterior ridge does not determine how much mass to assign along it. In the scalar model, standard RLA-F recovers the conditional offset posterior given the slope, yet misrepresents the slope law. Freeing the base and tangent Gaussian cannot remove the gap under the prescribed metric. The curved model extends this result beyond flat geometry, and the predictive bounds show its consequences away from observed inputs.

The four-parameter network displays a similar pattern at finite precision: the exterior error stays near $0.006$ while ID error decreases. This is a persistent residual in the fits obtained, not a lower bound for the family. The global optimum and small-noise limit remain open. In the larger network, fitted geodesic transport still improves upon affine transport beyond the fitting window.

The tubular comparison isolates the effect of anchor weights. Neighborhoods with equal prior density may carry different posterior mass because their transverse likelihood volumes differ. Coarea gives the limiting anchor law, and the experiments show why this correction matters at small noise. Efficient sampling in larger networks remains open.

\clearpage
\section*{Impact Statement}
This work provides criteria for the expressivity of geometric posterior approximations and diagnoses persistent errors in predictive uncertainty under non-identifiability. The analytical models and controlled experiments can inform how approximate Bayesian methods are evaluated. The experiments use synthetic data and compare fidelity to specified Bayesian reference models. Establishing empirical calibration or reliability in a deployment would require validation under its data-generating conditions.

\section*{AI Disclosure Statement}
Generative AI was used to explore mathematical arguments, draft and revise the manuscript, and develop code for the numerical checks and figures. The paper and supplement present the completed proofs and report checks based on exact cases, quadrature refinement, directed rounding, and seeded simulations.

\bibliographystyle{icml2027}
\bibliography{references}

\clearpage
\onecolumn
\appendix
\AddToHook{cmd/section/before}{\Needspace{6\baselineskip}}
\crefalias{section}{appendix}
\section*{Notation}

The table collects symbols used across sections. Local proof variables are defined where they appear.

\begin{center}
\renewcommand{\arraystretch}{1.10}
\begin{tabular}{@{}lp{0.69\linewidth}@{}}
\toprule
Symbol & Meaning \\
\midrule
$\theta$, $P$ & Parameter vector and its dimension. \\
$d$, $m$ & Coupled-model slope dimension and number of training predictions. \\
$f_\theta(x)$, $F(\theta)$ & Prediction at input $x$ and vector of training predictions. \\
$J(\theta)$ & Jacobian $D_\theta F(\theta)\in\R^{m\times P}$. \\
$\Pi_\alpha$, $p_{\rm prior}$ & Exact posterior at precision $\alpha$ and prior density. \\
$U_\alpha$, $H$ & Negative log posterior up to a constant and its parameter Hessian. \\
$\hat\theta_{\rm E}$, $\hat\theta_{\rm H}$ & MAP relative to Lebesgue measure and Riemannian volume, respectively. \\
$\alpha$, $\varepsilon$ & Gaussian observation precision and isotropic metric regularization. \\
$\sigma$, $a$ & Observation-noise standard deviation $\alpha^{-1/2}$ and scalar intercept conditional precision $1+\alpha$. \\
$c$, $\delta$ & Posterior coefficient $\alpha/(1+\alpha)$ and metric coefficient $\alpha/(\alpha+\varepsilon)$. \\
$G_\alpha$ & Likelihood Fisher, equal to the likelihood GGN in the regression models. \\
$A_\alpha$ & GGN-plus-prior approximation to posterior precision. \\
$M_{\alpha,\varepsilon}$, $M_\alpha$ & Regularized Fisher metric and its prior-matched form at $\varepsilon=1$. \\
$g_c(w)$, $g_c^{\rm sl}$ & Scalar arc-length factor and curved slope metric, respectively. \\
$s_\delta$, $\ell_\delta$ & Scalar signed arc-length coordinate and curved radial arc-length coordinate. \\
$K_\theta(u,v)$ & Sectional curvature at $\theta$ in the plane spanned by $u,v$. \\
$\Exp_p^g$, $\Log_p^g$ & Exponential at base $p$ under metric $g$ and its inverse when globally defined. \\
$T_\#\nu$, $\Law(X)$ & Pushforward of $\nu$ by $T$ and probability law of $X$. \\
$\mathcal G_{g,p}$, $\mathcal G_g$ & Gaussian exponential pushforwards at base $p$ and their union over bases. \\
$\mu$, $\Sigma$, $\tau$ & Gaussian mean, covariance, and scalar standard deviation. \\
$W_1$, $\mathcal H$ & First Wasserstein distance and differential entropy. \\
$p_c$, $P_c$ & Scalar slope density at zero response and curved slope law at zero response. \\
$p_{S,c}$, $Q^w$ & Exact longitudinal density in isometric coordinates and slope marginal under $Q$. \\
$Q^x$, $P_\alpha^x$ & Approximate and exact scalar latent predictive laws at input $x$. \\
$e_0$, $e_x$ & Scalar latent predictive $W_1$ errors at the observed input and at $x$. \\
$K_c^*$ & Minimum forward KL divergence in the scalar model. \\
$\eta_\alpha$ & Exact posterior expectation of the absolute latent prediction at the observed input. \\
$e_\alpha(\mathbf x)$ & Marginal latent predictive Wasserstein error at $\mathbf x$ in the curved model. \\
$D_c$, $D(c,\delta)$ & Scalar slope Wasserstein gaps with matched or independent posterior and metric coefficients. \\
$\mathsf{MSW}_1$ & Supremum of $W_1$ over unit-direction projections in the curved slope model. \\
$\mathcal A_c$ & Curved slope family of Gaussian exponential pushforwards in \eqref{eq:curved-family}. \\
$D_c^{\rm curv}$, $\Delta_c$ & Best joint slope gap and best worst-direction projected gap. \\
$\mathcal S_y$, $\nu_y$ & Training-prediction level set and limiting posterior measure on it. \\
$\gamma_\alpha$, $\gamma_\infty$ & Fisher geodesic and limiting intrinsic level-set geodesic. \\
$j_F$ & Coarea Jacobian $\sqrt{\det(JJ^\top)}$. \\
$N_\theta$, $J_\perp$ & Orthonormal normal frame of the level set and restricted Jacobian $JN_\theta$. \\
$H_\perp$, $\Sigma_\perp$ & Leading normal precision and its inverse, the leading normal covariance. \\
\bottomrule
\end{tabular}
\end{center}

\section{Proof of Scalar Non-Gaussianity}
\label{app:scalar-expressivity}

The global isometry in \cref{prop:isometry} reduces expressivity to Gaussianity in Euclidean coordinates. With $\Lambda_{\rm prior}=\Id_2$, the curvature matrices of \cref{sec:model} are
\begin{equation}\label{eq:metric}
\begin{aligned}
G_\alpha&=\alpha J^\top J,\\
A_\alpha&=G_\alpha+\Lambda_{\rm prior},\\
M_{\alpha,\varepsilon}&=G_\alpha+\varepsilon\Id_2.
\end{aligned}
\end{equation}
The general completed-square line element, with $\delta=\alpha/(\alpha+\varepsilon)$, is
\begin{equation}\label{eq:metric-line-element}
\begin{split}
d\ell^2&=\varepsilon(db^2+dw^2)+\alpha[db-h'(w)dw]^2\\
&=(\alpha+\varepsilon)[db-\delta h'(w)dw]^2+\varepsilon[1+\delta h'(w)^2]dw^2.
\end{split}
\end{equation}

For \cref{prop:isometry}, differentiating \eqref{eq:isometry} gives the scaled differentials $\sqrt{\alpha+\varepsilon}[db-\delta h'(w)\,dw]$ and $\sqrt{\varepsilon}\,g_\delta(w)dw$. Their squared lengths sum to \eqref{eq:metric-line-element}, which reduces to \eqref{eq:matched-line-element} when $\varepsilon=1$. Since $s_\delta'=g_\delta\ge1$, integrating between any two slopes gives $\abs{s_\delta(w_2)-s_\delta(w_1)}\ge\abs{w_2-w_1}$. Thus $s_\delta$ is a diffeomorphism onto $\R$ with a $1$-Lipschitz inverse. For any point in the new coordinates, the second coordinate determines $w$ uniquely and the first then determines $b$. The isometry is therefore global, and mapping straight lines back to parameter space gives \eqref{eq:exponential}.

By \cref{prop:isometry}, the coordinate map $T=T_{\alpha,1}$ turns each exponential into an invertible affine map of the initial velocity. Thus $T_\#Q$ is Gaussian for every $Q\in\mathcal G_{M_\alpha}$. Under the exact posterior, the square completion in \eqref{eq:square} makes the two coordinates independent, giving the Gaussianity criterion \eqref{eq:scalar-representability-reduction}. Since the transverse coordinate $R$ is standard Gaussian, the remaining question is whether the longitudinal coordinate $S$ can also be Gaussian. The following argument excludes this for every nontrivial deformation, including at $c=1$.

\begin{proof}
Suppose $h\not\equiv0$. For $c\in(0,1]$, $p_{S,c}$ in \eqref{eq:target-s} is continuous and strictly positive on $\R$, so a degenerate Gaussian is excluded. Since $h(0)=h'(0)=0$, $E_c(0)=0$ and $g_c(0)=1$. For any $w\ne0$, $E_c(w)\ge w^2>0$ and $g_c(w)\ge1$. Thus the unique mode of $p_{S,c}$ is zero. If $p_{S,c}$ is Gaussian, it has mean zero and some standard deviation $\tau>0$. Comparing the densities at zero forces $\tau=Z_c/\sqrt{2\pi}$. Since $h$ is continuous and nonzero somewhere, $h^2>0$ on a nonempty open interval and
\begin{equation}
 Z_c=\int_{\R}e^{-w^2/2}e^{-c\,h(w)^2/2}\,dw<\sqrt{2\pi}.
\end{equation}
With the variance fixed by the density at the mode, equality everywhere would require $\log g_c(w)=s_c(w)^2/(2\tau^2)-E_c(w)/2$. The squared chord length $E_c(w)$ cannot exceed the squared arclength $s_c(w)^2$, as in \eqref{eq:arc-chord}. Since $\tau<1$, this gives
\begin{equation}
 \log g_c(w)
 \ge \tfrac12(\tau^{-2}-1)s_c(w)^2=\kappa s_c(w)^2,
 \quad \kappa>0,
\end{equation}
Passing to the inverse coordinate $w(s)=s_c^{-1}(s)$ converts the lower bound on $s_c'(w)$ to $w'(s)\le e^{-\kappa s^2}$. For $s>0$, integrate from $w(0)=0$ to obtain
\begin{equation}
  w(s)\le\int_0^s e^{-\kappa u^2}\,du\le\frac{\sqrt{\pi}}{2\sqrt{\kappa}}.
\end{equation}
The bound is independent of $s$ and would prevent the inverse coordinate from reaching larger slopes. This contradicts the fact that $s_c$ is an increasing bijection of $\R$ onto $\R$: its inverse must satisfy $w(s)\to+\infty$ as $s\to+\infty$. Hence the longitudinal law cannot be Gaussian. As $T$ maps $\mathcal G_{M_\alpha}$ to Gaussian laws and $S$ is a coordinate marginal, $\Pi_\alpha$ is outside that family for $h\not\equiv0$. If $h\equiv0$, $s_c(w)=w$ and $T_\#\Pi_\alpha=\N(0,\Id_2)$, which belongs to the family.
\end{proof}

For exact sampling under the prior-matched metric, draw $R,Z\sim\N(0,1)$ independently. With $F_{S,c}$ the CDF of \eqref{eq:target-s} and $\Phi$ the standard Gaussian CDF, set
\begin{equation}
 S=F_{S,c}^{-1}(\Phi(Z)),\qquad (B,W)=T_{\alpha,1}^{-1}(R,S).
\end{equation}
The transformation $\Phi(Z)$ is uniform on $(0,1)$, giving the required law for $S$ independently of $R$. \Cref{app:independent-blocks} extends the obstruction and the forward-KL optimum to independent blocks.

\section{Positivity and Continuity of the Wasserstein Gap}
\label{app:gap}

To vary precision and metric regularization independently, distinguish the posterior and arclength coefficients. For $c,\delta\in[0,1]$, set
\begin{equation}
 D(c,\delta)=\inf_{\mu\in\R,\,\tau\ge0}
 W_1\big((s_\delta^{-1})_\#\N(\mu,\tau^2),p_c\big).
\end{equation}
For the slope density $p_c$ in \eqref{eq:pc}, the gap in \eqref{eq:gap} is $D_c=D(c,c)$. The mean is unrestricted and $\tau=0$ allows a point mass. All candidate laws have finite first moment because $\abs{s_\delta^{-1}(z)}\le\abs{z}$, and $p_c$ has a Gaussian density envelope. We prove that $D_c$ is positive for positive $c$ and remains continuous as the precision and metric change. The same compactness argument will also show that an optimizing law exists.

\subsection{Positivity}

Non-Gaussianity rules out an exact match by \cref{thm:expressivity}, but a positive gap requires more: Gaussian pushforwards must also fail to approach the target arbitrarily closely. Applying $s_\delta$ reduces this question to weak limits of Gaussian laws.

A tight sequence $\N(\mu_n,\tau_n^2)$ has bounded $\tau_n$: if a subsequence has $\tau_n\to\infty$, the mass of any fixed interval of length $L$ is bounded by $L/(\tau_n\sqrt{2\pi})$ along that subsequence. With bounded $\tau_n$, tightness also bounds $\mu_n$, since bounded variance and an escaping mean again make the mass of every bounded interval vanish. A subsequence of the parameter pairs then converges to $(\mu,\tau)$, where $\tau\ge0$. Coupling with a common standard normal shows that the corresponding laws converge to $\N(\mu,\tau^2)$. This proves weak closedness. If $D(c,\delta)=0$, choose a sequence of Gaussian images converging in $W_1$ to $p_c$. The continuous map $s_\delta$ then gives weak convergence of their Gaussian preimages to $(s_\delta)_\#p_c$. Gaussian closure forces that limit to be Gaussian. The converse follows by applying $s_\delta^{-1}$. The non-Gaussianity in \cref{thm:expressivity} implies $D_c>0$ for $c\in(0,1]$ and $h\not\equiv0$.

\subsection{Continuity}

The small-noise bound in \cref{thm:prediction} requires continuity at $c=1$. We prove the stronger joint continuity in $(c,\delta)$. A fixed nearly optimal Gaussian gives the upper bound; for the lower bound, we show that varying nearly optimal candidates have an admissible subsequential limit.

First, the targets and inverse maps vary continuously. Dominated convergence gives $Z_{c_n}\to Z_c$ and
$\int (1+\abs{w})\abs{p_{c_n}(w)-p_c(w)}\,dw\to0$, using the common envelope $e^{-w^2/2}/Z_1$. Coupling the common part of the two densities on the diagonal and the residuals with each other bounds $W_1(p_{c_n},p_c)$ by $\int \abs{w}\abs{p_{c_n}-p_c}\,dw$. In particular $p_{c_n}\to p_c$ in $W_1$. The maps $s_{\delta_n}$ converge locally uniformly to $s_\delta$ because their integrands converge uniformly on compact intervals. The inverses converge locally uniformly as well. For fixed compact $K$, $s_\delta^{-1}(K)$ is compact and the $1$-Lipschitz property gives
\begin{equation}
 \sup_{z\in K}\abs{s_{\delta_n}^{-1}(z)-s_\delta^{-1}(z)}
 \le\sup_{z\in K}\abs{z-s_{\delta_n}(s_\delta^{-1}(z))}\longrightarrow0.
\end{equation}
For any fixed Gaussian $Z$, dominated convergence then gives $s_{\delta_n}^{-1}(Z)\to s_\delta^{-1}(Z)$ in $L^1$. For any $\zeta>0$, take a fixed Gaussian $Z$ whose transported law at $\delta$ has cost at most $D(c,\delta)+\zeta$. The convergence above and the triangle inequality show that the cost of the same Gaussian at $(c_n,\delta_n)$ tends to its cost at $(c,\delta)$. Taking the infimum at $(c_n,\delta_n)$ and then sending $\zeta$ to zero gives
\begin{equation}
 \limsup_{n\to\infty}D(c_n,\delta_n)\le D(c,\delta).
\end{equation}

For the lower bound, the nearly optimal Gaussian may change with $n$. We control its parameters through the tightness of the transported laws. Choose $Z_n\sim\N(\mu_n,\tau_n^2)$ within $1/n$ of the infimum for $(c_n,\delta_n)$ and set $W_n=s_{\delta_n}^{-1}(Z_n)$. Along a subsequence realizing the limit inferior, the errors are bounded, which bounds $\E\abs{W_n}$ by the corresponding true slope moments and the errors. The $W_n$ are therefore tight. Uniform boundedness of $s_{\delta_n}$ on each compact interval implies tightness of $Z_n=s_{\delta_n}(W_n)$. Pass to a further subsequence on which the Gaussian parameters converge, and couple by a common standard normal to get $Z_n\to Z_\star$ almost surely. Local uniform convergence of the inverse maps then gives $W_n\Rightarrow s_\delta^{-1}(Z_\star)$. The weak limit of the candidates is admissible at $(c,\delta)$. Lower semicontinuity of $W_1$ under weak convergence of both laws bounds its cost by the limit inferior. In particular,
\begin{equation}
 D(c,\delta)\le W_1\big((s_\delta^{-1})_\#\Law(Z_\star),p_c\big)
 \le\liminf_{n\to\infty}D(c_n,\delta_n).
\end{equation}
The two inequalities give continuity on $[0,1]^2$, so $D(c,c)\to D(1,1)$ as $c\to1$.

\subsection{Attainment}

Fix $(c,\delta)$ and take a minimizing sequence. The same tightness argument with constant $c_n=c$ and $\delta_n=\delta$ gives a subsequence converging to a transported Gaussian. Lower semicontinuity makes its cost at most the infimum, and admissibility makes its cost at least the infimum. The limiting candidate therefore attains the gap, with $\tau=0$ allowed.

\subsection{A Computer-Assisted Enclosure of the Parabolic Limit}\label{app:d1-certificate}
We now specialize to $h(w)=w^2$, zero response, prior-matched regularization, and $c=1$. The sharp constant in \cref{thm:prediction} is the infimum over all real means and nonnegative scales, not just centered Gaussians. We enclose it as
\begin{equation}\label{eq:d1-certified-enclosure}
 0.02660\le D_1\le0.02664.
\end{equation}
The computation encloses elementary functions with directed rounding (MPFR, 128-bit precision) and uses integer arithmetic for quadrature bounds and global subdivision. The source and output are supplied in \texttt{experiments/d1\_certificate/}. The bounds below account for integration error, truncated tails, and the full parameter domain; they do not rely on an unconstrained optimizer finding a global minimum.

\paragraph{Objective and compact domain.}
Write $s=s_1$, $P=p_1$, and $Q_{\mu,\tau}=(s^{-1})_\#\N(\mu,\tau^2)$. For $\tau>0$ the one-dimensional CDF representation of Wasserstein distance gives
\begin{equation}\label{eq:d1-cdf-objective}
 E(\mu,\tau)=\int_{\R}\left|\Phi\!\left(\frac{s(w)-\mu}{\tau}\right)-F_P(w)\right|dw .
\end{equation}
At $\tau=0$ the Gaussian CDF is replaced by the point-mass CDF. The target radius has a standard-normal radius density tilted by the decreasing factor $e^{-w^4/2}$, so $\E_P|W|\le\sqrt{2/\pi}<0.8$. A candidate with $E\le0.027$ then satisfies $\E_Q|W|<0.827$ by Wasserstein duality for $|w|$. Markov's inequality implies $Q([-2,2])>0.5865$. Because $s(2)<5$, a Gaussian with $|\mu|\ge5$ puts at most $1/2$ of its mass in $[-s(2),s(2)]$. If $\tau\ge7$, its mass there is at most $10/(7\sqrt{2\pi})<0.572$. Thus every candidate with $E\le0.027$ lies inside $[-5,5]\times[0,7]$. Reflection symmetry permits the half-domain $[0,5]\times[0,7]$. The upper-bound candidate below has error less than $0.027$, so this restriction cannot change the infimum.

\paragraph{Enclosing the CDFs.}
We tabulate the half-integrals of $e^{-(w^2+w^4)/2}$ on $[0,3]$ and $e^{-z^2/2}$ on $[0,8]$ using composite midpoint quadrature at spacing $10^{-4}$. For a function with second derivative bounded in absolute value by $M_2$, the error on an interval of length $L$ is at most $LM_2 h^2/24$ at step $h$. For the quartic density, $f''=(4w^6+4w^4-5w^2-1)f$ and $|f''|<16$, using $\sup_{w\ge0}w^j e^{-w^4/2}=(j/(2e))^{j/4}$ for $j>0$; for the normal kernel $|f''|<2$. Convexity of the negative log kernels bounds the unnormalized half-tail integrals by $e^{-45}/57<10^{-20}$ and $e^{-32}/8<2\times10^{-15}$, respectively. MPFR evaluates the kernel at each rational midpoint with directed rounding; enclosing the normalizers and dividing the integral bounds gives outward CDF intervals, stored as integer multiples of $10^{-9}$. The arc $s(w)=w\sqrt{1+4w^2}/2+\operatorname{asinh}(2w)/4$ is enclosed on the same grid using directed square roots and logarithms. Monotonicity of the CDF and linear interpolation of its normal table give bounds for arbitrary candidate arguments. Since $|\Phi''|\le1$, the interpolation error is at most $10^{-8}/8$, rounded upward to two units of $10^{-9}$. Reflection gives the negative half of each table.

\paragraph{Integral and cell bounds.}
On $[-3,3]$ use a midpoint grid of step $h=1/5000$. The separation of the CDF intervals at a midpoint is a lower bound on their absolute difference. Since the total variation of $|F_Q-F_P|$ is at most two, the midpoint sum loses at most $h$ even for point masses. For $\tau\ge1/2$ a sharper bound follows from Jensen's inequality on each cell and the midpoint error for the signed difference $D=F_Q-F_P$:
\begin{equation}\label{eq:d1-cell-integral-bound}
 \int_{\rm cell}|D(w)|dw\ge h|D(w_{\rm mid})|-Mh^3/24,\qquad M=100.
\end{equation}
Indeed, with $g=s'$ and $z=(s-\mu)/\tau$, $F_Q''=\phi(z)g'/\tau-z\phi(z)g^2/\tau^2$. On the integration interval $|g'|\le2$, $g^2\le37$, $|\phi|,|z\phi(z)|\le1/2$, hence $|F_Q''|\le76$. The target satisfies $|F_P''|<5$: its normalizer exceeds $0.8$ and $\sup|w+2w^3|e^{-(w^2+w^4)/2}<3$. Omitting the remaining tails is conservative for the lower bound.

To extend a center bound to an entire parameter rectangle, couple two candidates with the same standard normal $G$. The inverse arc is 1-Lipschitz, so
\begin{equation}\label{eq:d1-parameter-lipschitz}
 |E(\mu,\tau)-E(\mu',\tau')|\le|\mu-\mu'|+\sqrt{2/\pi}|\tau-\tau'|\le|\mu-\mu'|+0.8|\tau-\tau'|.
\end{equation}
For a rectangle with center $(m,t)$ and maximal distances $a,b$ to its sides, a lower enclosure $L$ at the center therefore gives $E\ge L-a-0.8b$ throughout the rectangle. Bisect any rectangle whose lower bound is below $0.02660$, choosing the coordinate with larger weighted width. All integer divisions are rounded outwards and the two children cover the parent, including its boundary. The subdivision contains 30,485 rectangles, including 15,243 terminal rectangles on which the lower bound is certified. The integer scales and arithmetic range checks are provided in the code.

\paragraph{Upper bound and interpretation.}
At $(\mu,\tau)=(0,0.80217)$ use the upper endpoint of the absolute CDF difference at each grid point. A trapezoidal envelope plus $6Mh^2/8$ bounds the integral on $[-3,3]$ from above by the linear interpolation remainder for the signed difference. The omitted contribution is at most the sum of the two excess first moments beyond radius 3, less than $10^{-12}$: the target bound follows from the convex quartic exponent, and the candidate bound from $s(3)\ge9$ and the 1-Lipschitz inverse applied to the Gaussian tail. The resulting rational upper bound is $66597137307/2500000000000=0.0266388549228$. The enclosure covers all means and scales. A separate floating-point optimization with seven initializations finds $\mu\approx0$, $\tau\approx0.80217$, and $E\approx0.02663569$; exact optimality of $\mu=0$ is not required or claimed. The target slope standard deviation is approximately $0.605$, so the enclosed gap is about $0.044$ in standardized units. This quantifies the scalar small-noise predictive constant; it does not supply a quantitative lower bound for the curved model or for neural networks.

\section{Predictive Inequality and Sharp Limit}
\label{app:prediction}

The scalar predictor \eqref{eq:model} is affine in the input. Its intercept is $f_\theta(0)=b-h(w)$ and its slope is $w$, the change in prediction per unit change in $x$. Along the training level set $b=h(w)$, the intercept is zero and different slopes give distinct predictions away from $x=0$ (\cref{fig:training-level-set}(a)). Write $Q^w$ and $p_c$ for the marginal laws of $W$ under the approximation $Q$ and the posterior $\Pi_\alpha$. Write $x\,\cdot$ for the map $w\mapsto xw$, so $(x\,\cdot)_\#Q^w$ is the law of the slope contribution $xW$ under $Q$.

All the predictive and slope laws used below have finite first moments. For $Q\in\mathcal G_{M_\alpha}$, the isometric coordinates $(R,S)$ are jointly Gaussian. By \eqref{eq:arc-chord}, $\abs{W}\le\abs{S}$ and $\sqrt c\abs{h(W)}\le\abs{S}$. The decomposition \eqref{eq:scalar-predictor-decomposition} gives $f_\theta(0)=R/\sqrt a-(1-c)h(W)$, so its first moment is also finite. Under $\Pi_\alpha$, the same expression holds with $R$ standard normal and $W\sim p_c$. The Gaussian envelope of $p_c$ gives a finite slope moment. The term $\abs{h(W)}$ is integrable because $\abs{h(w)}e^{-c\,h(w)^2/2}$ is bounded for $c>0$.

\paragraph{Coupling the prediction and slope.}
Draw one parameter vector $\theta=(B,W)\sim Q$ and use it to form both $X=f_\theta(x)$ and $Y=xW$. Then $X$ has law $Q^x$, $Y$ has law $(x\,\cdot)_\#Q^w$, and their joint law is a coupling of these marginals. The shared slope contribution cancels, leaving $\abs{X-Y}=\abs{f_\theta(0)}$. This coupling therefore bounds $W_1$ by the mean absolute intercept:
\begin{equation}
 W_1(Q^x,(x\,\cdot)_\#Q^w)
 \le \E_Q\abs{f_\theta(x)-xW}
 =\E_Q\abs{f_\theta(0)} .
 \label{eq:prediction-slope-coupling}
\end{equation}
The argument also applies to a common draw from the exact posterior, giving
\begin{equation}
 W_1(P_\alpha^x,(x\,\cdot)_\#p_c)
 \le \E_{\Pi_\alpha}\abs{f_\theta(0)}
 =\eta_\alpha .
 \label{eq:posterior-slope-coupling}
\end{equation}
If $Q$ is supported on $b=h(w)$, the two variables in its coupling coincide and the distance in \eqref{eq:prediction-slope-coupling} is zero. More generally, their laws are close when the prediction at zero is small in mean absolute value.

\paragraph{From slope error to predictive error.}
To relate slope error to predictive error, insert $Q^x$ and $P_\alpha^x$ between the two scaled slope laws and apply the triangle inequality:
\begin{align}
 W_1\bigl((x\,\cdot)_\#Q^w,(x\,\cdot)_\#p_c\bigr)
 &\le W_1\bigl((x\,\cdot)_\#Q^w,Q^x\bigr)+W_1(Q^x,P_\alpha^x)
       +W_1\bigl(P_\alpha^x,(x\,\cdot)_\#p_c\bigr) \label{eq:predictive-triangle}\\
 &\le \E_Q\abs{f_\theta(0)}+e_x+\eta_\alpha . \label{eq:scaled-slope-error}
\end{align}
Scaling a coupling by $x$ multiplies its cost by $\abs{x}$. For $x\ne0$ the scaling has an inverse, so the left side is exactly $\abs{x}W_1(Q^w,p_c)$. For $x=0$ both scaled laws are point masses at zero.

Kantorovich--Rubinstein duality bounds the difference in expectations of any $1$-Lipschitz test function by $W_1$ \citep{villani2009}. The map $u\mapsto\abs{u}$ is $1$-Lipschitz by the reverse triangle inequality for absolute values. Applying duality to this test function and the predictive laws at zero gives
\begin{equation}
 \abs{\E_Q\abs{f_\theta(0)}-\eta_\alpha}
 \le W_1(Q^0,P_\alpha^0)=e_0 .
 \label{eq:predictive-absolute-moment}
\end{equation}
Substituting $\E_Q\abs{f_\theta(0)}\le\eta_\alpha+e_0$ in \eqref{eq:scaled-slope-error} yields
\begin{equation}
 \abs{x}W_1(Q^w,p_c)\le e_x+e_0+2\eta_\alpha .
 \label{eq:tradeoff-strong}
\end{equation}

\paragraph{Taking the small-noise limit.}
When $Q\in\mathcal G_{M_\alpha}$, $S=s_c(W)$ is Gaussian, so its inverse image $Q^w$ is one of the candidates in \eqref{eq:gap}. Hence $W_1(Q^w,p_c)\ge D_c$ and \eqref{eq:tradeoff-strong} gives the finite-noise tradeoff
\begin{equation}
 e_x\ge\abs{x}D_c-e_0-2\eta_\alpha .
 \label{eq:predictive-lower-bound-proof}
\end{equation}
The conditional posterior and the mean absolute value of a standard normal give
\begin{equation}
 \eta_\alpha\le \sqrt{\frac{2}{\pi a}}+
                  (1-c)\E_{p_c}\abs{h(W)}.
 \label{eq:eta}
\end{equation}
As $\alpha\to\infty$, $a\to\infty$ and $c\to1$. For $c\ge1/2$, the numerator of $\E_{p_c}\abs{h(W)}$ is bounded by integrating the Gaussian envelope $e^{-w^2/2}$ times $\sup_{u\in\R}\abs u e^{-u^2/4}<\infty$. Its denominator satisfies $Z_c\ge Z_1>0$. Thus $\E_{p_c}\abs{h(W)}$ stays bounded, and \eqref{eq:eta} gives $\eta_\alpha\to0$. By \cref{app:gap}, $D_c\to D_1>0$ for $h\not\equiv0$. For any sequence of approximations with $e_0\to0$, taking the limit inferior in \eqref{eq:predictive-lower-bound-proof} proves
\begin{equation}
 \liminf_{\alpha\to\infty}e_x\ge\abs{x}D_1>0
 \qquad (x\ne0).
 \label{eq:predictive-asymptotic-proof}
\end{equation}

Standard RLA-F with $S\sim\N(0,1)$ satisfies $\E_Q\abs{f_\theta(0)}\le \sqrt{2/(\pi a)}+(1-c)\E\abs{S}/\sqrt c$ by \eqref{eq:arc-chord}. This and $\eta_\alpha\to0$ imply $e_0\to0$. Adding independent observation noise changes each latent predictive law by at most $\sqrt{2/(\pi\alpha)}$ in $W_1$, using a coupling with the same latent value. The predictive discrepancy therefore changes by at most $2\sqrt{2/(\pi\alpha)}$, which vanishes.

\paragraph{Sharpness.}
Sharpness follows by constructing approximations whose observed-input error vanishes and whose limiting OOD error approaches $\abs{x}D_1$. Fix a tolerance $\zeta>0$ and choose $Z\sim\N(\mu,\tau^2)$ with
\begin{equation}
 W_1\bigl((s_1^{-1})_\#\Law(Z),p_1\bigr)\le D_1+\zeta .
 \label{eq:sharpness-near-optimal}
\end{equation}
We can take $\tau>0$. Choose a candidate within $\zeta/2$ of the infimum and, if it is a point mass, perturb it by an independent Gaussian of sufficiently small variance. The $1$-Lipschitz inverse $s_1^{-1}$ bounds the change in slope $W_1$ by the mean absolute perturbation.

Use the same $Z$ and an independent $R\sim\N(0,1)$ at every precision. Define $Q_\alpha$ as the law of $(B_\alpha,W_c)$ from
\begin{align}
 W_c &= s_c^{-1}(Z),\\
 B_\alpha &= R/\sqrt a+c\,h(W_c).
 \label{eq:sharpness-construction}
\end{align}
Its isometric coordinates are $(R,Z)$, so $Q_\alpha$ belongs to $\mathcal G_{M_\alpha}$. The intercept is $R/\sqrt a-(1-c)h(W_c)$. By \eqref{eq:arc-chord}, $\sqrt c\abs{h(W_c)}\le\abs{Z}$. Comparing both observed-input laws with the point mass at zero gives
\begin{equation}
 e_0\le \E_{Q_\alpha}\abs{f_\theta(0)}+\eta_\alpha
 \le \frac{\E\abs{R}}{\sqrt a}
      +\frac{1-c}{\sqrt c}\E\abs{Z}+\eta_\alpha\ \longrightarrow\ 0 .
 \label{eq:sharpness-id}
\end{equation}

Set $W_\star=s_1^{-1}(Z)$. The inverse maps converge locally uniformly by \cref{app:gap}, and $\abs{W_c-W_\star}\le2\abs{Z}$. Dominated convergence gives $\E\abs{W_c-W_\star}\to0$. With the same parameter draw and $Z$ this yields
\begin{equation}
 W_1\bigl(Q_\alpha^x,(x\,\cdot)_\#\Law(W_\star)\bigr)
 \le \E_{Q_\alpha}\abs{f_\theta(0)}+\abs{x}\E\abs{W_c-W_\star}
 \ \longrightarrow\ 0 .
 \label{eq:sharpness-approx-limit}
\end{equation}
For the exact law, \eqref{eq:posterior-slope-coupling} and the $W_1$ convergence of $p_c$ in \cref{app:gap} give
\begin{equation}
 W_1\bigl(P_\alpha^x,(x\,\cdot)_\#p_1\bigr)
 \le \eta_\alpha+\abs{x}W_1(p_c,p_1)\ \longrightarrow\ 0 .
 \label{eq:sharpness-exact-limit}
\end{equation}
The two convergence bounds show that $e_x$ tends to the distance between the limiting laws: the triangle inequality bounds the difference by the vanishing terms in \eqref{eq:sharpness-approx-limit} and \eqref{eq:sharpness-exact-limit}. Hence \eqref{eq:sharpness-near-optimal} gives
\begin{equation}
 \lim_{\alpha\to\infty}e_x
 =\abs{x}W_1\bigl((s_1^{-1})_\#\Law(Z),p_1\bigr)
 \le \abs{x}(D_1+\zeta).
 \label{eq:sharpness-error-limit}
\end{equation}
For every $\zeta>0$ this construction gives a sequence satisfying the observed-input condition. Together with \eqref{eq:predictive-asymptotic-proof}, it proves sharpness of the limit in \eqref{eq:oodlimit}.

\section{Independent Isotropic Regularization}
\label{app:regularization}

Varying the metric floor changes the geometry, not the posterior. The exponential remains affine in isometric coordinates, but the two posterior coordinates need not remain independent. To test joint Gaussianity, write $(R_\varepsilon,S_\varepsilon)$ for the coordinates of $T_{\alpha,\varepsilon}$ in \eqref{eq:isometry}. From the exact conditional law of $B$ given $W$, we obtain
\begin{align}
 R_\varepsilon\mid W=w
 &\sim\N\!\left(\sqrt{\alpha+\varepsilon}(c-\delta)h(w),\,
                       \frac{\alpha+\varepsilon}{a}\right),\\
 S_\varepsilon&=\sqrt{\varepsilon}\,s_\delta(W).
\end{align}
Joint Gaussianity requires an affine conditional mean in $S_\varepsilon$ and constant conditional variance, even for a degenerate joint Gaussian with nonconstant $S_\varepsilon$. Subtracting the linear regression leaves a Gaussian residual uncorrelated with, hence independent of, the conditioning coordinate. Since $S_\varepsilon$ has a strictly positive density, its conditional mean alone can test representability. For $\varepsilon\ne1$ we have $c-\delta\ne0$. Equality almost everywhere and continuity would imply $h(w)=u+v s_\delta(w)$ for real $u,v$. Evaluating this identity at $w=0$ gives $u=0$. Differentiating there gives $v=0$, since $h'(0)=0$ and $s_\delta'(0)=1$. Hence for $h\not\equiv0$ the posterior cannot belong to $\mathcal G_{M_{\alpha,\varepsilon}}$. For $\varepsilon=1$ apply \cref{thm:expressivity}. For $h\equiv0$, all the metrics are constant and the posterior is Gaussian.

Under any $Q\in\mathcal G_{M_{\alpha,\varepsilon}}$, $s_\delta(W)$ is Gaussian, giving \eqref{eq:tradeoff} with $D(c,\delta)$ on the right. Finiteness of the predictive moments follows from $\abs{s_\delta(w)}\ge\sqrt \delta\abs{h(w)}$ by the arc--chord inequality with coefficient $\delta>0$. When $\varepsilon=\varepsilon_\alpha>0$ and $\varepsilon_\alpha/\alpha\to0$, we have $(c,\delta)\to(1,1)$, and the same limiting lower bound follows. This includes each fixed positive $\varepsilon$. Rates with $\delta$ tending to an interior value different from $1$ may require a separate analysis of $D(1,\delta)$. At $\varepsilon=0$ the metric degenerates along likelihood level sets, outside the positive-definite construction of \cref{prop:isometry}.

\section{Quadratic Deformations at Arbitrary Observed Responses}
\label{app:banana}

With the prior-matched metric ($\varepsilon=1$), an arbitrary observed response $t$ changes the longitudinal density and can invalidate the argument based on its height at the origin. For quadratic deformations, tail behavior in the isometric coordinate provides another way to exclude Gaussianity. For $h(w)=w^2$, direct integration gives
\begin{equation}
 s_c(w)=\frac{w}{2}\sqrt{1+4cw^2}
      +\frac{\operatorname{arsinh}(2\sqrt c\,w)}{4\sqrt c}.
 \label{eq:quadratic-arc}
\end{equation}

Let $h(w)=k w^2$ for $k\ne0$ and replace $b-h(w)$ in the observation residual by $b-h(w)-t$ for any $t\in\R$. Completing the square in $b$ gives $B\mid W=w\sim\N(c(k w^2+t),a^{-1})$ and $p_c(w)\propto\exp[-(w^2+c(k w^2+t)^2)/2]$, suppressing the dependence of $p_c$ on $t$ here. The metric is independent of $t$. Put $\lambda=\sqrt c\abs{k}>0$. The second isometric coordinate $s_c(w)$ is odd and is given by \eqref{eq:quadratic-arc} with $c$ replaced by $\lambda^2=c k^2$. In this coordinate the target density is even, so any Gaussian representation must be centered. The leading quartic term fixes the variance of any matching Gaussian. We then compare the lower-order terms, using the expansion for positive $z\to\infty$,
\begin{equation}
 \operatorname{arsinh}z=\log(z+\sqrt{1+z^2})=\log(2z)+O(z^{-2}).
\end{equation}
With $z=2\lambda w$, this gives the logarithmic term in the arc length, while the square-root term of \eqref{eq:quadratic-arc} is $\lambda w^2+O(1)$. Squaring multiplies the logarithmic term by the leading quadratic term. For $w\to+\infty$ this gives
\begin{align}
 s_c(w)&=\lambda w^2+\frac{\log w}{4\lambda}+O(1),\\
 s_c(w)^2&=\lambda^2 w^4+\tfrac12 w^2\log w+O(w^2),\\
 \log p_{S,c}(s_c(w))
 &=-\tfrac12\lambda^2 w^4-\tfrac12(1+2ckt)w^2-\log w+O(1).
\end{align}
The leading term of a centered Gaussian log density in $s_c(w)$ agrees with the last line only for unit variance. That Gaussian has an additional term $-\tfrac14 w^2\log w$, incompatible with the target. Thus there is no single tangent Gaussian reproducing the posterior for any $t$ in the quadratic family.

In the banana model of \citet[Sec.~5.2]{yu2024}, the observation mean is $\theta_1+\theta_2^2$ and both prior coordinates have standard deviation $\sigma_\theta$. Under $b=\theta_1/\sigma_\theta$, $w=\theta_2/\sigma_\theta$, use $k=-\sigma_\theta$, $t=\bar Y/\sigma_\theta$, and $\alpha=N\sigma_\theta^2/\sigma_Y^2$, where $N$ is the sample size, $\bar Y=N^{-1}\sum_{i=1}^N Y_i$ is the sample mean, and $\sigma_Y$ is the observation-noise standard deviation. The likelihood part depending on the parameters reduces to the square of the sample-mean residual. The prior is standard normal in $(b,w)$, and the Fisher-plus-prior metric transforms to \eqref{eq:metric} with $\varepsilon=1$ under the same linear rescaling. \Cref{app:banana-reproduction} evaluates this benchmark numerically.

\section{Forward KL and Local Modal Structure}
\label{app:kl}

We compare standard RLA-F, the forward-KL optimum, and a Gaussian based on the volume-density Hessian under the same metric.

At zero response, the observed posterior Hessian is
\begin{equation}
 \nabla^2 U_\alpha=A_\alpha+\alpha(b-h(w))\nabla^2 f_\theta(0) .
 \label{eq:hessian}
\end{equation}
The Euclidean and Hausdorff MAPs are $(0,0)$ by \cref{eq:energy,eq:target-s}. There the Hessian of the Lebesgue-density potential $U_\alpha$ equals $A_\alpha=M_\alpha$, with diagonal entries $(a,1)$ in parameter coordinates.

The RLA-F choice at $(0,0)$ with inverse Fisher-plus-prior precision corresponds to independent $R,S\sim\N(0,1)$ in these coordinates. The inverse map gives $W=s_c^{-1}(S)$ and $B=R/\sqrt a+c\,h(W)$. This reproduces the true conditional $B\mid W$ and gives the slope density $q_{c,1}$, with $1$ denoting unit tangent slope variance
\begin{equation}
 q_{c,1}(w)=g_c(w)\phi(s_c(w)),
 \qquad \phi(z)=(2\pi)^{-1/2}e^{-z^2/2}.
 \label{eq:q}
\end{equation}
The log-density ratio of this slope law and the true law is
\begin{align}
 \log\frac{q_{c,1}(w)}{p_c(w)}
 ={}&\log\frac{Z_c}{\sqrt{2\pi}}+\log g_c(w)\notag\\
 &-\tfrac12[s_c(w)^2-E_c(w)].
 \label{eq:density-ratio}
\end{align}
The ratio combines volume distortion and the gap between $s_c^2$ and $E_c$. At zero it is below one for nonzero $h$, since $Z_c<\sqrt{2\pi}$.

For the density of $S=s_c(W)$, assume $\E_{p_c}s_c(W)^2<\infty$ and $\E_{p_c}\log g_c(W)<\infty$. These hold for $h(w)=w^2$. Its differential entropy is
\begin{equation}
 \mathcal H(p_{S,c})=\log Z_c+
       \tfrac12\E_{p_c}E_c(W)+\E_{p_c}\log g_c(W).
 \label{eq:entropy}
\end{equation}
The formula follows directly from \eqref{eq:target-s}. The expectation of $E_c(W)$ is finite since $y e^{-y/4}$ is bounded for $y\ge0$ and $E_c(w)\ge w^2$. KL is invariant under a common diffeomorphism because the density Jacobians cancel. In $(r,s)$, a nonsingular joint Gaussian has a Gaussian $S$ marginal and Gaussian $R\mid S$ with affine mean and constant variance. The KL chain rule separates the longitudinal error from the expected conditional transverse error. Because the target coordinates are independent, choosing $R\sim\N(0,1)$ independently of $S$ makes the conditional error zero. The optimization then reduces to the longitudinal marginal. For a target $S$ with mean $\mu_S$ and positive variance $v$,
\begin{equation}
 \KL(p_{S,c}\,\|\,\N(\mu,\tau^2))
 =-\mathcal H(p_{S,c})+
   \tfrac12\log(2\pi\tau^2)+\frac{v+(\mu_S-\mu)^2}{2\tau^2}.
\end{equation}
This attains its unique minimum at $(\mu,\tau^2)=(\mu_S,v)$. Degenerate joint candidates have infinite forward KL since the target has a density. The minimum for the entire class is
\begin{equation}
 K_c^*=\tfrac12\log\!\big(2\pi e\operatorname{Var}(S)\big)
       -\mathcal H(p_{S,c}),
 \label{eq:kl}
\end{equation}
where $\mathcal H(p)=-\int p(z)\log p(z)\,dz$ is differential entropy. The minimum is positive for $h\not\equiv0$ by \cref{thm:expressivity}. At $c=1$, the same calculation applies to the limit of the transformed law $\N(0,1)\otimes p_{S,1}$. Forward KL and $W_1$ minimize different objectives, so the moment-matched Gaussian can have a different slope $W_1$ from a fit optimized for that distance.

\paragraph{Exact modal structure of the parabolic slope.}
For $h(w)=w^2$ and zero response, $p_c(w)\propto\exp[-(w^2+cw^4)/2]$ is strictly decreasing for $w>0$, with a unique mode at zero by symmetry. For the standard RLA-F slope density in \eqref{eq:q}, differentiate its logarithm and divide by $w>0$:
\begin{equation}\label{eq:parabolic-mode-derivative}
 \frac{1}{w}\frac{d}{dw}\log q_{c,1}(w)
 =\frac{4c}{1+4cw^2}-\frac{s_c(w)}{w}g_c(w).
\end{equation}
The first term decreases strictly. Since $s_c(0)=0$, $s_c'=g_c$, and $g_c$ is strictly increasing for $w>0$, the ratio $s_c(w)/w$ is the average of $g_c$ on $[0,w]$ and increases strictly. Its product with $g_c(w)$ also increases. Thus the difference decreases strictly from $4c-1$ as $w\downarrow0$ to a negative value for large $w$ (indeed $g_c(w)\to\infty$). If $4c\le1$, the density decreases on $(0,\infty)$, giving a unique mode at zero. If $4c>1$, the difference has exactly one zero on $(0,\infty)$, so the density increases then decreases there. Evenness gives exactly two modes, with the origin a local minimum. Since $c=\alpha/(1+\alpha)$, the slope density has exactly two modes if and only if $\alpha>1/3$.

The modes here are those of the slope density relative to $dw$; in the arclength coordinate $S$, standard RLA-F remains Gaussian. Their predictive relevance follows from \eqref{eq:scalar-predictor-decomposition}, although the conditional intercept distribution can smooth them at finite noise. We examine this effect numerically in \cref{app:predictive-modes}; an analytic threshold for predictive bimodality is not established.

\subsection{Laplace with the Volume-Density Hessian}
\label{app:volume-hessian}

In the zero-response parabolic model with $\varepsilon=1$, the coordinates $(r,s)$ of the isometry \eqref{eq:isometry} are Euclidean. Riemannian volume is $dr\,ds$, so \eqref{eq:target-s} and the independent standard normal transverse coordinate give the negative log density in that volume:
\begin{equation}\label{eq:volume-density-potential}
 U_H(r,s_c(w))
 = C+\tfrac12 r^2+\tfrac12 w^2+\tfrac c2 w^4
   +\tfrac12\log(1+4cw^2).
\end{equation}
Here $C$ is independent of $(r,w)$. Since $s_c(w)=w+O(w^3)$ and the logarithm contributes $2cw^2+O(w^4)$, the expansion at the common MAP is
\begin{equation}\label{eq:volume-density-hessian}
 U_H(r,s)=C+\tfrac12 r^2+\tfrac12(1+4c)s^2+O(s^4).
\end{equation}
The Riemannian Hessian is $\operatorname{diag}(1,1+4c)$ in the orthonormal frame of the isometry. Using its inverse as the tangent covariance leaves $R\sim\N(0,1)$ independent of the slope coordinate and thus preserves the exact conditional offset law. The tangent slope variance is
\begin{equation}\label{eq:volume-density-variance}
 \tau_H^2=(1+4c)^{-1}.
\end{equation}
At $c=1$, \eqref{eq:d1-cdf-objective} with $\mu=0$ and $\tau_H^2=1/5$ gives slope $W_1=0.18775$ by quadrature. This is about $2.15$ times the standard error and $7.05$ times the error of the best numerical fit in \cref{tab:gap-decomposition}. The calculation measures the error of this local covariance choice. The global enclosure in \cref{app:d1-certificate} supplies the separate lower bound over the entire tangent Gaussian family. The quadrature and its refinement are reproducible with \texttt{check\_volume\_hessian.py} in \texttt{experiments/d1\_certificate/}.

For a general metric $g$, the local density pulled back from Riemannian volume to orthonormal normal coordinates at $p$ is proportional to $e^{-U_H(\Exp_p v)}J_{\Exp_p}(v)$. The volume Jacobian satisfies $J_{\Exp_p}(v)=1-\tfrac16\operatorname{Ric}_p(v,v)+O(\|v\|^3)$ \citep[Eq.~1.1]{agrachev2019volume}. Taking the Hessian of the negative log at $v=0$ gives the local precision
\begin{equation}\label{eq:ricci-local-precision}
 P_{\mathrm{local}}=\operatorname{Hess}_g U_H(p)+\tfrac13\operatorname{Ric}_p,
\end{equation}
represented in that orthonormal frame. For the flat scalar metric, the volume Jacobian is identically one under the global isometry, so \eqref{eq:volume-density-variance} already uses the exact quadratic term of the pulled-back density.

\section{Proofs of the General Criteria}
\label{app:criteria}

\paragraph{Invertible exponentials.}
An invertible exponential uniquely determines the required tangent law. Write $E=\Exp_p^g$, $L=E^{-1}$, and $\nu$ for a candidate tangent law. For a measurable map $T$ and set $A$, $(T_\#\nu)(A)=\nu(T^{-1}(A))$. Composition gives $L_\#\Pi=\nu$ whenever $\Pi=E_\#\nu$, and $E_\#(L_\#\Pi)=\Pi$. This proves both directions of \cref{prop:log-criterion}. When $U$ is the negative log posterior Lebesgue density up to a constant, the required tangent density in linear tangent coordinates satisfies
\begin{equation}
 \frac{d(L_\#\Pi)}{dv}(v)\propto e^{-U(E(v))}\abs{\det DE(v)},
\end{equation}
where $DE$ is the differential in parameter coordinates. For a density specified with respect to $\operatorname{vol}_g$, the tangent density uses the corresponding Riemannian volume Jacobian. A smooth positive change of reference density preserves local boundedness.

\paragraph{Critical points.}
The obstruction comes from volume compression near a critical velocity. A small tangent ball carries Gaussian mass proportional to its volume, but its image has smaller-order volume because the differential loses rank. All of the ball's mass reaches that image, exceeding what a locally bounded target density can assign to it.

For \cref{prop:critical}, choose a target chart $\psi$ at $E(v_*)$ and the closed radius-$t$ ball $B_t$ about $v_*$ with $E(B_t)$ inside a relatively compact subregion of the chart. Fix linear coordinates on the tangent space. Set $A=D(\psi\circ E)(v_*)$ and $j=\operatorname{rank}A<n$. There is a function $\eta(t)\to0$ such that
\begin{equation}
 \sup_{\|u\|\le t}
 \big\|\psi(E(v_*+u))-\psi(E(v_*))-Au\big\|\le t\eta(t).
\end{equation}
After an orthogonal change of target chart axes, the translated image is contained in a product of boxes of side $O(t)$ in $\operatorname{im}A$ and side $O(t\eta(t))$ in its orthogonal complement. Its Lebesgue volume is $O(t^n\eta(t)^{n-j})=o(t^n)$. The Riemannian volume element is bounded on the chosen chart subregion, so $\operatorname{vol}_g(E(B_t))=o(t^n)$ as well. The image is compact and hence Borel.

If $\nu$ is nonsingular Gaussian, its positive continuous density has a positive lower bound on sufficiently small $B_t$. Thus $\nu(B_t)\ge C t^n$ for some $C>0$. The pushforward mass of $E(B_t)$ is $\nu(E^{-1}(E(B_t)))\ge\nu(B_t)$. Local boundedness gives $\Pi(E(B_t))=o(t^n)$, which contradicts equality of the measures. For a degenerate Gaussian, its supporting affine space has dimension below $n$. Smooth images of its compact subsets have zero $n$-dimensional volume by local Lipschitz bounds in charts. Exhausting the affine space by compact sets gives a measurable null support of its pushforward. Absolute continuity again excludes equality.

\paragraph{Global characterization.}
After \cref{prop:critical}, the remaining step is to show that an exponential with no critical points is globally invertible when the target is simply connected. If $E$ has no critical points, $\widehat g=E^*g$ is a smooth metric on $T_p\mathcal M$ and $E$ is a local isometry. Every line $t\mapsto tv$ is a $\widehat g$-geodesic, because its image is a $g$-geodesic and local isometries preserve the geodesic equation. At zero these lines realize all initial velocities, with each defined for all time. Hopf--Rinow in its fixed-point form implies that $(T_p\mathcal M,\widehat g)$ is complete. A local isometry from a complete connected Riemannian manifold to a connected one is a covering map. When the target is simply connected the connected cover has one sheet. These classical facts are given by \citet{lee2018}. Combining them with the critical-point and log-coordinate criteria proves \cref{prop:global-characterization}.

For the Fisher metrics used here, completeness follows directly from the isotropic floor: a $g$-Cauchy sequence is Euclidean Cauchy since $d_g\ge\sqrt{\varepsilon}\,d_{\mathrm{Euc}}$, where $d_g$ is the metric distance and $d_{\mathrm{Euc}}$ the Euclidean distance. Smoothness bounds the metric on a Euclidean ball around its limit, giving convergence in $d_g$ by straight-line paths.

\paragraph{Geometric scope.}
The examples distinguish critical points from nonuniqueness and curvature. The circle exponential is locally regular and wraps an ordinary Gaussian into a smooth law despite having many preimages. In hyperbolic space, the exponential is globally invertible and a Gaussian pushforward gives an exactly representable law on a curved manifold. The vertex of the paraboloid in \cref{sec:radial} likewise has a globally invertible exponential, despite its positive slope curvature.

The critical-point argument requires positive tangent density near the critical velocity, so a law supported away from that velocity can avoid the obstruction. For a full Gaussian, the relevant ball mass depends on both the base and the Gaussian parameters. A uniform distance lower bound therefore requires additional estimates, supplied for the paraboloid in \cref{thm:radial-gap}.

\section{Geodesic Maps in the Conceptual Figure}
\label{app:metric-examples}

\Cref{fig:metric-geometry} compares the geometry of three exponential maps using the same ray directions and three circle radii in orthonormal tangent frames at the origin. These panels illustrate the maps and their volume distortion; a posterior density would also require a choice of probability law. Let $z=(z_1,z_2)$ be the velocity coordinates in that orthonormal frame, with $s=\|z\|$. In panel (a) the metric is $\operatorname{diag}(1,4)$ and $\Exp_0(z)=(z_1,z_2/2)$ in displayed parameter coordinates. Its Riemannian volume Jacobian relative to tangent volume is one.

In panel (b), $T(w_1,w_2)=(w_1,2(w_2-0.28w_1^2))$ is a global diffeomorphism and the metric is $DT^\top DT$. Its rays are $T^{-1}(tz)$ for $t\ge0$. The displayed curves bend, while the Riemannian volume Jacobian is still one in the chosen tangent frame. A change of variables to $T(w)$ can leave the target posterior non-Gaussian, as in \cref{thm:expressivity}.

Panel (c) shows the graph $w\mapsto(w,\|w\|^2)$ in an oblique view. It induces $g_1^{\rm sl}=\Id_2+4ww^\top$ on the slope coordinates. Its image of $z\ne0$ is $\rho(s)z/s$, with $\rho=\ell_1^{-1}$ from \cref{app:radial}. With polar angle $\varphi$, the slope volume is $\rho(s)\,ds\,d\varphi$ and tangent volume is $s\,ds\,d\varphi$. The dashed meridians extend to the rim of the displayed surface. The volume ratio $\rho(s)/s$ decreases below one for $s>0$, showing how the map compresses Riemannian volume relative to tangent volume. To obtain the transported probability density, this volume factor must be combined with the Gaussian density in the tangent space.

\section{Proof for the Curved Coupled Model}
\label{app:radial}

The product geometry in \eqref{eq:radialmetric} lets us study the slope marginal on its own. The slope velocity is Gaussian even when it is correlated with the intercept velocity, so failure to recover the slope law rules out recovery of the full posterior. The proof then splits according to the base. At the vertex, the exponential is globally invertible and the question is whether the posterior becomes Gaussian in log coordinates. Away from the vertex, we construct a conjugate point and use the resulting volume compression to apply \cref{prop:critical}.

\subsection{Posterior and Product Geometry}

Let $a=1+\alpha$, $c=\alpha/a$, $\delta=\alpha/(\alpha+\varepsilon)$, and $\rho=\|\mathbf w\|$. For the predictor \eqref{eq:curvedmodel}, completing the posterior square gives
\begin{equation}
 2U_\alpha(b,\mathbf w)=a[b-c(\rho^2+y)]^2+\rho^2+c(\rho^2+y)^2 .
\end{equation}
In particular the slope density is \eqref{eq:radial-posterior} and $B\mid\mathbf W=\mathbf w$ is $\N(c(\rho^2+y),1/a)$. Its slope marginal is smooth, positive, and locally bounded relative to the slope Riemannian volume, since the volume element has a smooth positive Lebesgue density. The metric line element is $\varepsilon(db^2+\|d\mathbf w\|^2)+\alpha(db-2\mathbf w^\top d\mathbf w)^2$. Completing the geometric square gives \eqref{eq:radialmetric}. In the product coordinates the exponential separates into a translation in $r_\varepsilon$ and a slope exponential. A constant scale $\varepsilon$ leaves the slope connection and the exponential in coordinate velocities unchanged. We use the unscaled slope metric $g_\delta^{\rm sl}=\Id_d+4\delta\,\mathbf w\mathbf w^\top$ below. It is complete by the same argument as in \cref{app:criteria}.

The first fundamental form of the graph immersion is $g_\delta^{\rm sl}$, and its second fundamental form is $2\sqrt{\delta}\,\Id_d/\sqrt{1+4\delta\rho^2}$ for the upward unit normal. The radial principal curvature is $2\sqrt\delta/(1+4\delta\rho^2)^{3/2}$ and each tangential one is $2\sqrt\delta/(1+4\delta\rho^2)^{1/2}$.

The Gauss equation gives radial sectional curvature $4\delta/(1+4\delta\rho^2)^2$ and tangential sectional curvature $4\delta/(1+4\delta\rho^2)$ where a tangential two-plane exists \citep{lee2018}. In the slope metric scaled by $\varepsilon$, these curvatures are divided by $\varepsilon$. Product planes spanned by the intercept direction and a slope direction have zero curvature.

\subsection{Vertex Bases and the Log-Coordinate Law}

In polar slope coordinates, $g_\delta^{\rm sl}$ gives $(1+4\delta\rho^2)d\rho^2+\rho^2d\Omega^2$, where $d\Omega^2$ is the round metric of the unit sphere $\mathbb S^{d-1}$. A line through the origin is totally geodesic by orthogonal reflection, so a geodesic starting at the origin stays on the ray of its initial velocity. Arc length along it is
\begin{equation}
 \ell_\delta(\rho)=\int_0^\rho\sqrt{1+4\delta u^2}\,du
 =\frac{\rho}{2}\sqrt{1+4\delta\rho^2}
  +\frac{\operatorname{arsinh}(2\sqrt\delta\,\rho)}{4\sqrt\delta}.
\end{equation}
For a velocity $\mathbf v\ne0$, the endpoint is $\ell_\delta^{-1}(\|\mathbf v\|)\mathbf v/\|\mathbf v\|$. Its inverse is $\mathbf z=\ell_\delta(\rho)\mathbf w/\rho$. This radial map is a bijection. Its smoothness at the vertex needs care. Near zero, the ratio $\ell_\delta(\rho)/\rho$ is an even analytic function of $\rho$ with value $1$. The resulting radial log map $\mathbf w\mapsto\ell_\delta(\|\mathbf w\|)\mathbf w/\|\mathbf w\|$ has differential $\Id_d$ at the origin. Away from zero, its Jacobian determinant is positive since $\ell_\delta'(\rho)>0$. The inverse is therefore smooth everywhere. In the arc coordinate $s=\ell_\delta(\rho)$, the line element is $ds^2+\rho(s)^2d\Omega^2$.

Because the vertex exponential is invertible, the target slope law determines a unique tangent law. We obtain its density by changing variables through the log map, whose radial and angular scaling factors are $\ell_\delta'(\rho)$ and $\ell_\delta(\rho)/\rho$. Write $\mathbf Z$ for the posterior slope in log coordinates, with value $\mathbf z$ and $\rho=\ell_\delta^{-1}(\|\mathbf z\|)$. Its Lebesgue density $p_Z$ and the log-map Jacobian determinant $J_\delta$ are
\begin{align}
 p_Z(\mathbf z)&=
 \frac{\exp[-\{\rho^2+c(\rho^2+y)^2\}/2]}
 {Z_{c,d,y}\,J_\delta(\rho)}, \label{eq:radial-log-density}\\
 J_\delta(\rho)&=\sqrt{1+4\delta\rho^2}
          \left(\frac{\ell_\delta(\rho)}{\rho}\right)^{d-1},
\end{align}
where $Z_{c,d,y}$ normalizes the slope law. This density is rotation invariant and positive. An equal Gaussian law would have mean zero and positive covariance $\tau^2\Id_d$.

A Gaussian match must agree with the full radial tail, including the term after the leading quartic one. For large $\rho$, the explicit arc length is $\sqrt\delta\,\rho^2+(4\sqrt\delta)^{-1}\log\rho+O(1)$. Squaring gives
\begin{equation}
 \ell_\delta(\rho)^2
 =\delta\rho^4+\tfrac12\rho^2\log\rho+O(\rho^2).
 \label{eq:radial-tail}
\end{equation}
Meanwhile $\log J_\delta(\rho)=O(\log\rho)$, so
\begin{equation}
 \log p_Z(\mathbf z)=-\tfrac c2\rho^4-\tfrac{1+2cy}{2}\rho^2+O(\log\rho).
\end{equation}
An isotropic Gaussian would have log density $C-\ell_\delta(\rho)^2/(2\tau^2)$ for a constant $C$. Matching the quartic coefficient forces $\tau^2=\delta/c$ in these coordinate velocities. Subtracting the two log densities and dividing by $\rho^2\log\rho$ then yields a nonzero limit in magnitude, $c/(4\delta)$, contradicting equality. This argument covers every response $y$ and every $\varepsilon>0$.

At $y=0,\varepsilon=1$, the mismatch can also be seen by comparing the local and tail variances. The local expansion $\ell_c(\rho)=\rho+(2c/3)\rho^3+O(\rho^5)$ gives
\begin{equation}
 \log p_Z(\mathbf z)=C-
 \left(\tfrac12+2c+\tfrac{2c}{3}(d-1)\right)\|\mathbf z\|^2
 +O(\|\mathbf z\|^4).
\end{equation}
An isotropic Gaussian would have variance $[1+4c+(4c/3)(d-1)]^{-1}<1$ from the local coefficient and variance $1$ from the quartic tail coefficient. This confirms the incompatibility at the prior-matched vertex for zero response.

\subsection{Nonvertex Bases and Conjugacy}

To exclude a nonvertex base, we need a velocity at which the exponential differential is singular. A Jacobi field provides this test: it records the first-order change of a geodesic when its initial data vary. When only the initial velocity varies, the field starts at zero and its initial derivative is the velocity perturbation. If a nontrivial field vanishes again at the endpoint, that perturbation lies in the kernel of the exponential differential. We construct such a field along a meridian and then apply \cref{prop:critical}.

Rotate the base to $x_0\mathbf e_1$ with $x_0>0$ and parametrize the meridian by signed arc length $t=\ell_\delta(x)$, using the odd extension of $\ell_\delta$. The plane of the first two standard basis vectors $\mathbf e_1,\mathbf e_2$ is totally geodesic as the fixed set of its orthogonal reflection. A Jacobi field on this plane is therefore also a Jacobi field of the slope manifold. Along the meridian the coordinate vector $\mathbf e_2$ is parallel, of unit length, and normal to the tangent within the plane. 

\begin{figure}[!htbp]
 \centering
 \includegraphics[width=0.80\linewidth]{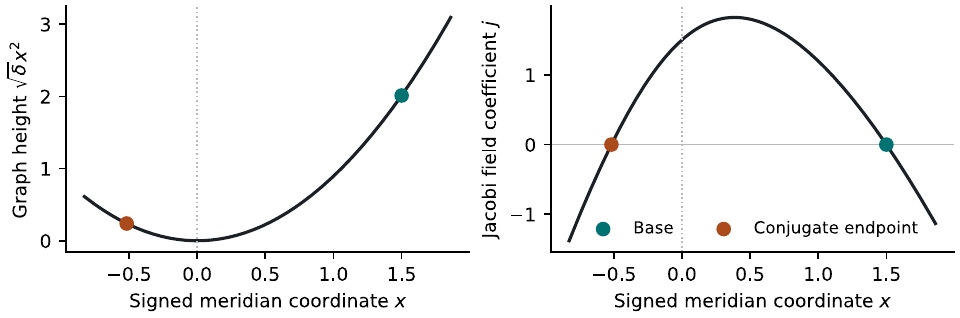}
 \caption{A meridian through the slope vertex and its transverse Jacobi field, shown in the signed coordinate $x$ for $\delta=0.8$. A base at $x_0=1.5$ has conjugate endpoint $x_-\simeq-0.51684$ at unscaled arc distance $3.20964$. The right panel shows both zeros of the field.}
 \label{fig:conjugate-meridian}
\end{figure}

The parallel transverse direction reduces the Jacobi equation to a scalar equation. The signed radial coordinate supplies its first solution. The Christoffel symbols in graph coordinates are $\Gamma^j_{lm}=4\delta w_j\delta_{lm}/(1+4\delta\|\mathbf w\|^2)$, where $\delta_{lm}$ is the Kronecker symbol. With $a_\delta=2\sqrt\delta$, $A(x)=\sqrt{1+a_\delta^2 x^2}$, we have
\begin{align}
 x'(t)&=A(x)^{-1},\\
 x''(t)&=-\frac{a_\delta^2 x}{A(x)^4},\\
 K(t)&=\frac{a_\delta^2}{A(x)^4}.
\end{align}
Here $K(t)$ is sectional curvature in this plane along the meridian, and primes on $x$ and $u_2$ denote derivatives in signed arc length $t$. The transverse scalar Jacobi equation is $u''+K u=0$ \citep{lee2018}. One solution is $x(t)$. A second is
\begin{equation}
 u_2(t)=A(x(t))-a_\delta x(t)\operatorname{arsinh}(a_\delta x(t)).
\end{equation}
It has $u_2(0)=1$ and $u_2'(0)=0$. Differentiating gives $u_2'=-a_\delta\operatorname{arsinh}(a_\delta x)/A(x)$ and
\begin{equation}
 u_2''=-\frac{a_\delta^2}{A(x)^3}
       +\frac{a_\delta^3 x\operatorname{arsinh}(a_\delta x)}{A(x)^4}
       =-K u_2 .
\end{equation}
We now combine these solutions to make the field vanish at the base. The resulting field is $j(t)=x_0u_2(t)-u_2(t_0)x(t)$ for $t_0=\ell_\delta(x_0)$. It solves the equation, vanishes at $t_0$, and has $j(0)=x_0>0$. As $x\to-\infty$, $u_2=-a_\delta|x|\log|x|+O(|x|)$, so $j$ tends to $-\infty$ and has a zero at some $t_-<0$. The zero on the negative side is unique because $d(u_2/x)/dx=-A(x)/x^2<0$ for $x<0$. Thus $j\mathbf e_2$ is a nontrivial Jacobi field vanishing at both ends of the reversed meridian segment. The endpoint at $x_-=x(t_-)$ is conjugate to the base and the slope exponential has a singular differential at the corresponding initial velocity. \Cref{fig:conjugate-meridian} illustrates the two zeros. This construction gives the endpoint by a monotone scalar root and uses the known paraboloid geometry \citep{tanaka1992,shiohama2003,itoh2011}.

Every nonvertex base therefore has a critical velocity and is excluded by \cref{prop:critical}. The vertex was excluded by the non-Gaussian log-coordinate law. This covers all slope bases, and the product exponential then excludes any joint tangent Gaussian, proving \cref{thm:curved}.

\subsection{Vertex KL and Numerical Checks}
\label{app:vertex-kl}

At the vertex, we can also quantify the best forward KL divergence. Invertibility reduces the optimization to fitting a Gaussian in log coordinates, where moment matching gives the optimum as in \cref{app:kl}. With $P_Z$ the law in \eqref{eq:radial-log-density}, its variance per coordinate is $\tau_*^2=d^{-1}\E_{P_Z}\|\mathbf Z\|^2$. Write $\mathcal H(P_Z)$ for the entropy of its density $p_Z$. The optimal divergence is
\begin{equation}
 \inf_{\mu,\Sigma}\KL(P_Z\|\N(\mu,\Sigma))
   =\frac d2\log(2\pi e\tau_*^2)-\mathcal H(P_Z)>0 .
 \label{eq:vertex-forward-kl}
\end{equation}
The moments and entropy are finite by the quartic tail of the slope density and the growth of $\ell_\delta$ and $J_\delta$. Strict positivity follows from non-Gaussianity. KL is invariant under the vertex exponential diffeomorphism, so the same minimum holds for the slope law of a vertex-base approximation. The joint divergence is at least this value by marginalization. When $y=0$ and $\varepsilon=1$, the exact intercept coordinate is independently standard normal and the joint optimum equals the slope minimum. For $c=0.9$, the minima are $0.01994$, $0.03243$, and $0.04676$ nats for $d=2,4,8$.

The reproduction script compares curvature to finite differences of the Christoffel symbols, vertex endpoints to arc-length inversion, and the predicted conjugate velocities to direct geodesic integration. At 18 predicted off-vertex conjugate velocities the finite-difference transverse endpoint derivative is below $5\times10^{-11}$ in magnitude and changes sign around each prediction. It checks the tail and local coefficients at nine combinations of dimension, regularization, and response, and computes the vertex KL by quadrature. The largest absolute error in the extracted log-term coefficient is $3.1\times10^{-7}$. These numbers quantify a gap at the vertex. The critical-point argument gives an exact-representation obstruction at every other base.

\section{Uniform Separation for the Curved Slope Law}
\label{app:radial-gap}

An approximation family can fail to contain a target and still approach it arbitrarily closely. To prove \cref{thm:radial-gap}, we must therefore rule out sequences in which the base and Gaussian parameters change with the approximation. For bounded bases, we bound the geodesic lengths and extract a limiting tangent Gaussian. For bases escaping to infinity, the velocities need not remain bounded. We instead use the travel length to the minimum radius to identify the possible radial limits, then show that none has the posterior's radial law.

Let $k_n=2\sqrt{c_n}$, so $k_n\to k_*>0$. Suppose that $Q_n\in\mathcal A_{c_n}$ converges weakly to $P_{c_*}$. Write $\mathbf W_n$ for its slope endpoint, $\mathbf V_n$ for its tangent Gaussian, $R_n$ for the norm of its base, and $\rho_n=\|\mathbf W_n\|$. We use $O_{\mathbb P}(1)$ for tight scalar or vector sequences and $o_{\mathbb P}(1)$ for convergence to zero in probability.

\subsection{Radial Geodesic Length}

Write the slope line element as $(1+k^2\rho^2)d\rho^2+\rho^2d\Omega^2$, where $k=2\sqrt c$. Geodesics lie in the linear span of the base and velocity because the reflection fixing that span preserves the metric. In that plane, a unit-speed geodesic conserves $\beta=|\rho^2\,d\varphi/dl|$ because the line element is independent of the angle $\varphi$ \citep[Sec.~7.1]{shiohama2003}. Here $l$ is arc length. The angular component of unit speed has magnitude $\rho|d\varphi/dl|=\beta/\rho$, at most one. This gives $\rho\ge\beta$. In particular, a geodesic can end near the vertex only if its angular momentum $\beta$ is small. Using the remaining speed in the radial direction gives
\begin{equation}
 \left(\frac{d\rho}{dl}\right)^2
 =\frac{1-\beta^2/\rho^2}{1+k^2\rho^2}.
 \label{eq:radial-speed}
\end{equation}
For $s_k(\rho)=\int_0^\rho\sqrt{1+k^2u^2}\,du$, the radial geodesic equation gives $d^2s_k/dl^2=\beta^2\rho^{-3}\,d\rho/ds_k>0$ for $\beta>0$. Thus the radius has at most one turning point, at $\beta$. The inward branch reaches it in finite time since its length integral has an integrable inverse-square-root singularity. At $\beta=0$ a meridian can cross the vertex once. The constant geodesic can be treated separately, with length and $\beta$ both zero.

The length from the minimum radius to radius $R\ge\beta$ is
\begin{align}
 I_{k,\beta}(R)
 &=\int_\beta^R \frac{\sqrt{1+k^2u^2}}{\sqrt{1-\beta^2/u^2}}\,du
   =\int_0^{\sqrt{R^2-\beta^2}}\sqrt{1+k^2\beta^2+k^2 z^2}\,dz .
 \label{eq:clairaut-length}
\end{align}
In particular $I_{k,0}=s_k$. A segment from radius $R$ to radius $\rho$ has length at most $I_{k,\beta}(R)+I_{k,\beta}(\rho)$, since it stays on one branch or crosses the minimum once. The integrand in the second formula is bounded by $\sqrt{1+k^2R^2}$, so $I_{k,\beta}(R)\le R\sqrt{1+k^2R^2}$.

\subsection{Bounded Bases}

On a subsequence with bounded $R_n$, tightness of the endpoint radii $\rho_n$ places both ends in a fixed radial ball with arbitrarily high probability. The length estimate from \eqref{eq:clairaut-length} bounds every geodesic segment between these radial balls, including nonminimizing segments and those that pass through the turning point. Since the time interval is one, that length is $L_n=\|\mathbf V_n\|_{g_{c_n}^{\rm sl}}$ with the metric norm at the base. It follows that $L_n$ is tight. The floor $g_{c_n}^{\rm sl}\succeq\Id_d$ gives $\|\mathbf V_n\|\le L_n$, so the Euclidean velocities are tight as well.

It remains to pass a subsequential Gaussian limit through the exponential map. As in \cref{app:gap}, the one-dimensional Gaussian marginals have bounded means and variances by tightness. Cauchy--Schwarz bounds the remaining covariance entries, and a subsequence has convergent bases, means, and covariance matrices. Use a common standard Gaussian and the continuous positive-semidefinite matrix square root to couple the velocities to their Gaussian limit. The geodesic flow depends continuously on the metric parameter and initial data for finite time. The slope exponential thus maps the limiting base and Gaussian to the weak limit, a member of $\mathcal A_{c_*}$.

The proof of \cref{thm:curved} applies directly to $P_{c_*}$ and $g_{c_*}^{\rm sl}$, including $c_*=1$, since its marginal argument only uses positive $c$ and $\delta$ with $\delta=c$ here. It also excludes a degenerate Gaussian limit. The hypothesized weak limit is therefore impossible for bounded bases.

\subsection{Escaping Bases}

Suppose next that $R_n\to\infty$. We will show that for $\mathbf W\sim P_{c_*}$, the radial arc length $S=s_{k_*}(\|\mathbf W\|)$ would have to satisfy
\begin{equation}
 S\ \overset{d}{=}\ |a+\ell^\top G-G^\top A G|,
 \qquad G\sim\N(0,\Id_d),\quad A\succeq0 .
 \label{eq:escaping-radial-limit}
\end{equation}
The proof below explains both features of this candidate law. The absolute value accounts for stopping before or after the turning point. The quadratic term records the extra travel length caused by angular momentum. These restrictions will be enough to exclude the posterior without determining the angular distribution of the endpoints.

\paragraph{An inward velocity with controlled angular momentum.}
Rotate each base to $R_n\mathbf e_1$. This preserves the endpoint radius. In the orthonormal frame at that base write the initial velocity as $(U_n,T_n)$, with jointly Gaussian radial component $U_n\in\R$ and transverse component $T_n\in\R^{d-1}$. Then $L_n=(U_n^2+\|T_n\|^2)^{1/2}$ and $\beta_n=R_n\|T_n\|/L_n$ on $L_n>0$. Set $\beta_n=0$ otherwise. Since $\beta_n\le\rho_n$, tightness of the endpoint radius also makes the angular momentum tight. The endpoint radius is below $R_n$ with probability tending to one. By \eqref{eq:radial-speed} and radial convexity, this requires $U_n<0$. The ratio $\|T_n\|/L_n=\beta_n/R_n$ on $L_n>0$ tends to zero in probability. Thus velocities that reach a bounded radius become increasingly aligned with the inward radial direction.

To locate the endpoint along such a path, subtract the length needed to reach the turning point. The remaining length, counted negatively when the path stops before that point, is $\lambda_n=L_n-I_{k_n,\beta_n}(R_n)$. On the inward event, $|\lambda_n|=I_{k_n,\beta_n}(\rho_n)$ on either branch, so $\lambda_n$ is tight. This signed excess, rather than total length, determines the limiting radial law.

\paragraph{The angular correction to the travel length.}
A radial geodesic travels a distance $s_k(R)$ to the vertex. With nonzero angular momentum $\beta$, it turns at a positive radius, and its length to that turning point differs from $s_k(R)$. We need the asymptotic size of this difference to determine which Gaussian velocities can end at a bounded radius.

Let $a_{k,\beta}=1+k^2\beta^2$. Evaluating \eqref{eq:clairaut-length} gives
\begin{equation}
 I_{k,\beta}(R)
 =\frac{\sqrt{R^2-\beta^2}\sqrt{1+k^2R^2}}2
  +\frac{a_{k,\beta}}{2k}\operatorname{arsinh}\!\left(\frac{k\sqrt{R^2-\beta^2}}{\sqrt{a_{k,\beta}}}\right).
 \label{eq:clairaut-closed-form}
\end{equation}
Expanding \eqref{eq:clairaut-closed-form} uniformly on compact positive $k$-intervals and bounded $\beta$ gives
\begin{align}
 I_{k,\beta}(R)
 &=s_k(R)+\tfrac{k}{2}\beta^2\log R+C_k(\beta)+o(1), \label{eq:clairaut-expansion}\\
 C_k(\beta)
 &=-\tfrac{k}{4}\beta^2+\tfrac{k}{2}\beta^2\log(2k)-\tfrac{a_{k,\beta}}{4k}\log a_{k,\beta} . \label{eq:clairaut-offset}
\end{align}
Indeed the first term of the evaluated integral differs from its $\beta=0$ value by $-k\beta^2/4+O(R^{-2})$, and the inverse hyperbolic sine is $\log R+\log(2k)-(\log a_{k,\beta})/2+O(R^{-2})$. The constant in \eqref{eq:clairaut-offset} satisfies $C_k(0)=0$. Even when $\beta$ stays bounded, the correction proportional to $\beta^2\log R$ can grow. Since $\lambda_n$ stays tight, the initial speed must track this correction to reach a tight endpoint.

\paragraph{Rescaling the Gaussian velocity.}
Equation~\eqref{eq:clairaut-expansion} shows what the initial velocity must compensate for: a radial travel length plus a logarithmically growing angular correction. Subtracting the first and rescaling the transverse velocity lets us compare these terms while preserving joint Gaussianity. Set $s_n=s_{k_n}(R_n)$ and $t_n=(k_n/2)\log R_n$. The centered inward velocity $Y_n=-U_n-s_n$ measures the excess over the radial reference length. The scaled transverse velocity $Z_n=(R_n/s_n)T_n$ approximates the angular momentum through its norm. These are affine transformations of the original Gaussian velocity, so $(Y_n,Z_n)$ is jointly Gaussian, $t_n\to\infty$, $s_n\sim k_nR_n^2/2$, and $L_n-s_n=O_{\mathbb P}(\log R_n)$ by \eqref{eq:clairaut-expansion}. The identity $\|Z_n\|=\beta_n L_n/s_n$ gives $\|Z_n\|^2-\beta_n^2=O_{\mathbb P}(\log R_n/R_n^2)$. On the inward event,
\begin{equation}
 L_n+U_n=L_n\left(1-\sqrt{1-\beta_n^2/R_n^2}\right)
   =\tfrac{k_n}{4}\beta_n^2+o_{\mathbb P}(1).
 \label{eq:inward-speed-correction}
\end{equation}
Using \eqref{eq:inward-speed-correction} in $L_n-s_n=Y_n+(L_n+U_n)$, then replacing $t_n\beta_n^2$ by $t_n\|Z_n\|^2$ at a cost $o_{\mathbb P}(1)$, gives
\begin{equation}
 \lambda_n
 =Y_n-t_n\|Z_n\|^2+\tfrac{k_n}{4}\beta_n^2-C_{k_n}(\beta_n)+o_{\mathbb P}(1).
 \label{eq:escaping-offset}
\end{equation}
All other terms in \eqref{eq:escaping-offset} are tight, so $Y_n-t_n\|Z_n\|^2$ is tight. Although the Gaussian parameters themselves may diverge, the coefficients of this quadratic polynomial cannot. That distinction supplies the compactness needed for the limit argument.

\paragraph{Compactness of the polynomial coefficients.}

Represent the joint Gaussian via a common $G\sim\N(0,\Id_d)$, with $Y_n=b_n+\ell_n^\top G$ and $Z_n=m_n+B_nG$, where $b_n\in\R$, $\ell_n\in\R^d$, $m_n\in\R^{d-1}$ and $B_n\in\R^{(d-1)\times d}$. This representation permits arbitrary correlation and singular covariance. For each $n$ the original velocity, and hence its endpoint radius and angular momentum, are functions of $(Y_n,Z_n)$, so the estimates still hold in this coupling. The relevant fact is that a tight sequence of polynomials $a_n+q_n^\top G-G^\top A_nG$, with $a_n\in\R$, $q_n\in\R^d$ and symmetric $A_n\in\R^{d\times d}$, must have bounded coefficients. Otherwise, divide by their combined norm along a diverging subsequence and extract a unit-norm coefficient limit. The normalized polynomials converge almost surely to its polynomial and converge in probability to zero by tightness. Since the Gaussian has full support and the polynomial is continuous, all limiting coefficients are zero, contradicting the unit norm.

Here the quadratic coefficient is $A_n=t_nB_n^\top B_n$. Since $t_n$ diverges, boundedness of this coefficient forces the transverse fluctuations to shrink:
\begin{equation}
 \|B_n\|_{\mathrm{op}}=O(t_n^{-1/2}).
 \label{eq:transverse-velocity-shrinkage}
\end{equation}
The operator norm is Euclidean. Since $Z_n$ is tight and \eqref{eq:transverse-velocity-shrinkage} gives $B_nG\to0$, $\{m_n\}$ is bounded. Pass to a subsequence with $m_n\to m_*$, so $Z_n\to m_*$ in probability and hence $\beta_n\to\|m_*\|$.

\paragraph{Identifying the radial law.} The transverse fluctuations now vanish. A nonzero deterministic transverse limit is also impossible, because it would keep the endpoints away from a neighborhood of the vertex where the target has positive mass. If $\|m_*\|>0$, then $\Pr(\rho_n<\|m_*\|/2)\le\Pr(\beta_n<\|m_*\|/2)\to0$. By Portmanteau on the open ball of radius $\|m_*\|/2$, the weak limit would assign that ball zero mass. The positive density of $P_{c_*}$ gives it positive mass, so $m_*=0$. Now $C_{k_n}(\beta_n)$ and $\tfrac{k_n}{4}\beta_n^2$ vanish in probability. Passing to a further subsequence, the bounded polynomial coefficients converge and \eqref{eq:escaping-offset} gives $\lambda_n\Rightarrow a+\ell^\top G-G^\top A G$ with $A\succeq0$. For bounded $\rho\ge\beta$, the upper limit of the second integral in \eqref{eq:clairaut-length} differs from $\rho$ by at most $\beta$. Its integrand converges uniformly on bounded sets with $k$ in a compact positive interval. This gives uniform convergence to $s_k(\rho)$ as $\beta\to0$. Thus $|\lambda_n|-s_{k_n}(\rho_n)\to0$ in probability by tightness of $\rho_n$ and $\beta_n\to0$. Continuity of the radial arc map and tightness of $\rho_n$ give $s_{k_n}(\rho_n)\Rightarrow S$. Since $|\lambda_n|$ has the same weak limit, we obtain \eqref{eq:escaping-radial-limit}.

\paragraph{Numerical check of the length formulas.}
Across nine choices of $(c,\beta)$, the absolute expansion residual in \eqref{eq:clairaut-expansion} is below $1.1\times10^{-7}$ at $R=2048$. The maximum endpoint radius error against independent geodesic integration across both branches at $R=64$ is below $2.1\times10^{-9}$.

\subsection{Incompatible Radial Limits}

We can now test the radial limits in \eqref{eq:escaping-radial-limit} against the posterior. A nonzero quadratic term produces tails that are too heavy. If that term vanishes, the law is either a folded Gaussian, with too much mass near zero, or a point mass. We examine these cases in turn.

\paragraph{Nonzero quadratic coefficient.}
The posterior slope density has quartic decay $\exp(-c_*\rho^4/2)$ in its radial tail, up to the quadratic factor and the radial volume element. The bound $s_{k_*}(\rho)\le\rho+k_*\rho^2/2$ gives $S^2\le 2\rho^2+2c_*\rho^4$, so $\E e^{tS^2}<\infty$ for $0<t<1/4$. If $A\ne0$, diagonalize it and restrict the other independent coordinates to a bounded box of positive Gaussian mass. In the diagonal basis, let $G_1$ be the first component, choosing its eigenvalue $\lambda>0$. In that coordinate, the absolute polynomial is at least $\lambda |G_1|^2/2$ for large $|G_1|$. Its squared exponential moment diverges for every $t>0$. This excludes the quadratic case.

\paragraph{Linear and constant cases.}
If $A=0$ and $\ell\ne0$, the folded Gaussian has probability of order $\epsilon$ in $[0,\epsilon]$, since its underlying scalar Gaussian has positive density at zero. In the posterior, $s_{k_*}'(0)=1$ and the slope density is positive and continuous at the origin. Hence $\Pr(S\le\epsilon)=C\epsilon^d+o(\epsilon^d)$ for $C>0$, incompatible when $d\ge2$. If $A=0=\ell$, the folded law is deterministic and $S$ is not. These three cases exhaust \eqref{eq:escaping-radial-limit}. Both bounded and escaping bases are thus excluded.

\paragraph{From weak exclusion to uniform separation.}
If projected Wasserstein errors could all tend to zero along a sequence, they would determine the weak limit of the joint slope law. To see this, suppose the infimum of \eqref{eq:projected-slope-gap} on $[c_0,1]$ were zero. Extract a sequence with $c_n\to c_*\ge c_0$. Dominated convergence with a Gaussian envelope gives $P_{c_n}\to P_{c_*}$ in $W_1$. Thus all one-dimensional projections of the candidates converge weakly to the projections of $P_{c_*}$. Cramér--Wold implies weak convergence of the candidates, already ruled out. Finally, each unit projection is $1$-Lipschitz, so the joint gap in \eqref{eq:curved-slope-gap} dominates the projected gap, giving $D\ge\Delta>0$. At $c=0$, the slope metric is Euclidean and $P_0$ is standard Gaussian, so uniform separation requires a positive lower endpoint.

\section{Predictive Bounds for the Curved Model}
\label{app:radial-prediction}

We work with zero response and the prior-matched metric in \cref{thm:radial-prediction}. The multivariate slope is $\mathbf W\in\R^d$. At input $ru$, where $r>0$ and $\|u\|=1$, the latent prediction is
\begin{equation}
 f_\theta(ru)=f_\theta(0)+r u^\top\mathbf W .
 \label{eq:curved-direction-predictor}
\end{equation}
Each prediction differs from a slope projection by the same intercept. We first bound the effect of that intercept, then apply the slope gaps proved above. A single input yields a marginal bound; joint predictions on the coordinate axes yield a bound for the full slope vector.

Under the exact posterior, $f_\theta(0)=R/\sqrt{1+\alpha}-(1-c)\|\mathbf W\|^2$, with $R\sim\N(0,1)$ independent of $\mathbf W\sim P_c$. Hence
\begin{equation}
 \eta_\alpha\le\sqrt{\frac{2}{\pi(1+\alpha)}}+
       \frac{\E_{P_c}\|\mathbf W\|^2}{1+\alpha}\longrightarrow0 .
\end{equation}
The moments are uniformly bounded on $[c_0,1]$ by Gaussian domination. Candidate predictive moments are finite as well. The slope endpoint norm is at most the base norm plus the slope geodesic length, which is the metric norm of a Gaussian velocity. The product intercept coordinate is affine in its tangent velocity.

\paragraph{Worst-direction marginal error.}
Write $Q_w$ for the slope law under $Q_\alpha$ and $Q_\alpha^{ru},P_\alpha^{ru}$ for the candidate and exact laws of $f_\theta(ru)$. Evaluating $f_\theta(ru)$ and $ru^\top\mathbf W$ on the same parameter draw gives a coupling, as in \cref{app:prediction}. With $r u^\top$ denoting $\mathbf w\mapsto r u^\top\mathbf w$, we have
\begin{align}
 W_1(Q_\alpha^{ru},(ru^\top)_\#Q_w) &\le \E_{Q_\alpha}|f_\theta(0)|,\\
 W_1(P_\alpha^{ru},(ru^\top)_\#P_c) &\le \eta_\alpha .
\end{align}
The triangle inequality bounds the difference between the predictive distance and the distance between the projected slope laws by the sum of these two costs. Kantorovich--Rubinstein duality for $t\mapsto|t|$ at the observed input bounds the candidate cost by $e_\alpha(0)+\eta_\alpha$. Scaling by $r$ thus gives
\begin{equation}
 \big|e_\alpha(ru)-r W_1((u^\top)_\#Q_w,(u^\top)_\#P_c)\big|
 \le \E_{Q_\alpha}|f_\theta(0)|+\eta_\alpha
 \le e_\alpha(0)+2\eta_\alpha .
 \label{eq:curved-projected-comparison}
\end{equation}
Define $\mathsf{MSW}_1$ to be the supremum of the projected $W_1$ distances over unit directions. The product exponential gives $Q_w\in\mathcal A_c$, so $\mathsf{MSW}_1(Q_w,P_c)\ge\Delta_c$. Taking the supremum in \eqref{eq:curved-projected-comparison}, whose right side is common to all directions, yields
\begin{equation}
 \sup_{\|u\|=1}e_\alpha(ru)+e_\alpha(0)+2\eta_\alpha
 \ge r\mathsf{MSW}_1(Q_w,P_c)\ge r\Delta_c .
\end{equation}
This is \eqref{eq:radial-ood}. The direction at which the error is large can depend on the candidate.

\paragraph{Joint predictive error.}
For joint predictions, the same intercept appears in every component. Let $\mathbf e_i$ be the coordinate unit vectors and $\mathbf 1_d=(1,\ldots,1)^\top$. The prediction vector at inputs $r\mathbf e_i$ satisfies
\begin{equation}
 \big(f_\theta(r\mathbf e_i)\big)_{i=1}^d
 =r\mathbf W+f_\theta(0)\mathbf 1_d .
\end{equation}
Subtracting the common intercept and dividing by $r$ recovers every coordinate of $\mathbf W$. Coupling the vector with $r\mathbf W$ costs $\sqrt d\,|f_\theta(0)|$ in the Euclidean ground norm. Using this coupling under each law and the same triangle inequality as above gives
\begin{equation}
 \big|e^{\rm joint}_{\alpha,r}-rW_1(Q_w,P_c)\big|
 \le \sqrt d\,[\E_{Q_\alpha}|f_\theta(0)|+\eta_\alpha]
 \le \sqrt d\,[e_\alpha(0)+2\eta_\alpha].
 \label{eq:curved-joint-comparison}
\end{equation}
Since $W_1(Q_w,P_c)\ge D_c^{\rm curv}$, we obtain \eqref{eq:radial-joint}.

\paragraph{A finite set of test directions.}
The worst direction may change with the candidate. To show that a fixed finite set can still detect an error, we first use its coordinate-axis discrepancies to control the candidate's first moment. This bounds how quickly the discrepancy can change as the direction varies. Set $M_{\rm mom}=\sup_{c\in[c_0,1]}\E_{P_c}\|\mathbf W\|$. Choose an $\epsilon$-net of the unit sphere containing the coordinate axes, with $\epsilon[(d+1)M_{\rm mom}+d\Delta/2]<\Delta/2$. If every projected discrepancy on the net were below $\Delta/2$, the coordinate projections and the $1$-Lipschitz function $|\cdot|$ would give
\begin{equation}
 \E_{Q_w}\|\mathbf W\|\le\sum_{i=1}^d \E_{Q_w}|\mathbf e_i^\top\mathbf W|
 \le d(M_{\rm mom}+\Delta/2).
\end{equation}
For each slope law, coupling $u^\top\mathbf W$ and $v^\top\mathbf W$ on one draw bounds their distance by $\|u-v\|\E\|\mathbf W\|$. Thus the projection discrepancy varies by at most $\|u-v\|(\E_{Q_w}\|\mathbf W\|+\E_{P_c}\|\mathbf W\|)$. Replacing any direction with a nearby net point would force the supremum to be below $\Delta$, contrary to \cref{thm:radial-gap}. Some net projection discrepancy is therefore at least $\Delta/2$. Applying \eqref{eq:curved-projected-comparison} on this net proves the finite-set claim. The result is existential: a numerically specified set of directions and detection threshold would require a quantitative lower bound on the curved gap.

For observed predictions, coupling the latent value to that value plus Gaussian noise changes each scalar law by at most $\sqrt{2/(\pi\alpha)}$ in $W_1$. The joint vector changes by at most $\sqrt{d/\alpha}$ for independent observation noises. These terms vanish, so all stated asymptotic bounds extend to observed predictions.

\subsection{Sharp Asymptotic Constants by Homothety}
\label{app:radial-sharpness}

To identify the limiting constants, we must account for the fact that both the target and the approximation family vary with $c$. A dilation maps every family to the one at $c=1$, leaving only the target to vary. The spatial dilation $S_c(\mathbf w)=\sqrt c\,\mathbf w$ has derivative $\sqrt c\,\Id_d$. Since $g_1^{\rm sl}(S_c(\mathbf w))=\Id_d+4c\mathbf w\mathbf w^\top$, pulling back gives $S_c^*g_1^{\rm sl}=cg_c^{\rm sl}$. The constant factor $c$ preserves the geodesic equation and its time parametrization. Thus, for base $\mathbf w_0$ and initial velocity $v$,
\begin{equation}
 S_c\!\left(\Exp^{g_c^{\rm sl}}_{\mathbf w_0}(v)\right)
 =\Exp^{g_1^{\rm sl}}_{S_c(\mathbf w_0)}(\sqrt c\,v).
\end{equation}
The dilation and its inverse take Gaussian velocities to Gaussian velocities and map the bases bijectively. Therefore $(S_c)_\#\mathcal A_c=\mathcal A_1$.

\paragraph{Convergence of both gaps.}
For $L=W_1$ or $L=\mathsf{MSW}_1$, let $m_c=\inf_{Q\in\mathcal A_c} L(Q,P_c)$. Both distances scale by $\sqrt c$ under the dilation, since projecting commutes with scalar multiplication. Thus
\begin{equation}
 m_c=c^{-1/2}\inf_{Q\in\mathcal A_1} L(Q,(S_c)_\#P_c).
\end{equation}
The approximation family on the right is now fixed. Changing its target changes the distance to the family by at most the distance between targets, by the triangle inequality applied before taking the infimum in both directions. Dominated convergence gives $W_1(P_c,P_1)\to0$. Coupling $\sqrt c\,\mathbf W$ and $\mathbf W$ under $P_c$ then gives
\begin{equation}
 W_1((S_c)_\# P_c,P_1)\le
 (1-\sqrt c)\E_{P_c}\|\mathbf W\|+W_1(P_c,P_1)\longrightarrow0 .
\end{equation}
Since $\mathsf{MSW}_1\le W_1$, both gaps converge to their $c=1$ values. For sequences with $e_\alpha(0)\to0$, \eqref{eq:radial-ood} and \eqref{eq:radial-joint} give limiting lower bounds $r\Delta_1$ for the worst-direction error and $rD_1^{\rm curv}$ for the joint error.

\paragraph{Sequences approaching the bounds.}
To approach either lower bound, start from a nearly optimal slope fit and carry it back by the inverse dilation. We then choose an independent transverse coordinate so that the observed-input error vanishes. Fix $L$ and choose $Q_*\in\mathcal A_1$ with $L(Q_*,P_1)$ within $\zeta>0$ of its infimum. At each $c=\alpha/(1+\alpha)$, take $\mathbf W_*\sim Q_*$ and set $\mathbf W_c=c^{-1/2}\mathbf W_*$. By the inverse dilation, the slope law is in $\mathcal A_c$. Take independent $R\sim\N(0,1)$ in the product intercept coordinate \eqref{eq:radialmetric} at $\varepsilon=1$. The product exponential puts the joint law $Q_\alpha$ in $\mathcal G_{M_{\alpha,1}}$.

The fixed $Q_*$ has a finite second moment by the bound on the slope endpoint norm. The resulting observed-input error obeys
\begin{equation}
 e_\alpha(0)\le \E_{Q_\alpha}|f_\theta(0)|+\eta_\alpha
 \le \sqrt{\tfrac{2}{\pi(1+\alpha)}}+
 (1-c)c^{-1}\E_{Q_*}\|\mathbf W_*\|^2+\eta_\alpha
 \longrightarrow0 .
\end{equation}
The slope laws tend to $Q_*$ and $P_1$ in $W_1$. For the approximation, the common draw $\mathbf W_*$ couples the rescaled and limiting laws at cost $|c^{-1/2}-1|\E_{Q_*}\|\mathbf W_*\|$. Every unit projection is $1$-Lipschitz, so the convergence of projected discrepancies is uniform over the sphere. The two-sided bounds \eqref{eq:curved-projected-comparison} and \eqref{eq:curved-joint-comparison} now give
\begin{align}
 \lim_{\alpha\to\infty}\sup_{\|u\|=1}e_\alpha(ru)&=r\mathsf{MSW}_1(Q_*,P_1),\\
 \lim_{\alpha\to\infty} e^{\rm joint}_{\alpha,r}&=rW_1(Q_*,P_1).
\end{align}
For each objective, send $\zeta$ to zero in the corresponding construction to identify its sharp constant as an infimum over sequences. The candidate laws can differ for the two objectives. The finite-net result gives a positive lower bound with its own constant.

\section{Fisher Geometry and Small-Noise Posterior Structure}
\label{app:bnn-curvature}

\subsection{Curvature of Fisher Metrics}

We study the dependence of curvature on observation precision by realizing the Fisher metric as the induced metric of a graph in Euclidean space. The Gauss equation then expresses curvature in terms of the normal components of the graph's second derivatives.

Let $F\colon\R^P\to\R^m$ map $P$ parameters to $m$ training predictions, with Jacobian $J=DF\in\R^{m\times P}$. With a unit Gaussian prior and Gaussian noise precision $\alpha$, the graph $\theta\mapsto(\theta,\sqrt{\alpha}F(\theta))$ induces $M_\alpha=\Id_P+\alpha J^\top J$.

Write $M=M_\alpha$ and let $u,v\in\R^P$ be linearly independent tangent vectors. Define $H_{uv}=D^2F(\theta)[u,v]\in\R^m$ and $A=(\Id_m+\alpha JJ^\top)^{-1}\in\R^{m\times m}$.

To apply the Gauss equation, we project the graph's second derivatives onto its normal space. The columns of $N_{\rm graph}=\binom{-\sqrt\alpha J^\top}{\Id_m}\in\R^{(P+m)\times m}$ span the graph normal space and have Gram matrix $A^{-1}$. The second fundamental form projects $(0,\sqrt\alpha\,H_{uv})$ onto this space. For a second tangent pair $u',v'$, the inner product of the projections is $\alpha H_{uv}^\top A H_{u'v'}$. The Gauss equation \citep{lee2018} gives the sectional curvature of this plane at $\theta$,
\begin{equation}
 K_\theta(u,v)=
 \frac{\alpha[H_{uu}^\top A H_{vv}-H_{uv}^\top A H_{uv}]}
 {(u^\top Mu)(v^\top Mv)-(u^\top Mv)^2}.
 \label{eq:fisher-graph-sectional-curvature}
\end{equation}
\subsubsection{Anisotropic Curvature Scaling}
\label{app:curvature-scaling}

\begin{proposition}[Curvature in GGN eigenspaces]
\label{prop:curvature-scaling}
Fix $\theta$ at which the training Jacobian $J$ has full row rank. Let $u,v$ be Euclidean-orthonormal eigenvectors of $J^\top J$ with eigenvalues $\lambda_u,\lambda_v\ge0$. Let $q$ be the number of positive eigenvalues in this pair. Then $K_{\theta,\alpha}(u,v)=O(\alpha^{-q})$ and
\begin{align}
 \lim_{\alpha\to\infty}\alpha^q K_{\theta,\alpha}(u,v)
 &=\frac{H_{uu}^\top B H_{vv}-H_{uv}^\top B H_{uv}}
        {\prod_{i\in\{u,v\}:\,\lambda_i>0}\lambda_i},\\
 B&=(JJ^\top)^{-1},
\end{align}
where an empty product equals one.
\end{proposition}

At a fixed regular point, the numerator has a finite limit, while the squared metric area in the denominator grows with each positive-eigenvalue direction. Indeed, the numerator in the Gauss equation converges by
$\alpha(\Id_m+\alpha JJ^\top)^{-1}=(JJ^\top+\alpha^{-1}\Id_m)^{-1}\to B$.
The mixed metric inner product vanishes because the eigenvectors are orthonormal. The area factor is $(1+\alpha\lambda_u)(1+\alpha\lambda_v)$, which yields the limit after division by $\alpha^q$. The resulting orders are $O(\alpha^{-2})$ for a plane spanned by two positive-eigenvalue directions, $O(\alpha^{-1})$ for a mixed plane, and $O(1)$ for a plane in the null space. A nonzero numerator in the limit is required for a nonzero leading coefficient. This is a pointwise result. Bounds of these orders along moving parameter points follow, for example, from a uniform positive lower bound on the smallest singular value of $J$ and a uniform bound on $D^2F$.

For fixed $J$, increasing precision has different effects in the observed and null directions. The positive eigenvalues of the likelihood GGN $\alpha J^\top J$ grow linearly with $\alpha$, while the metric eigenvalue in a null direction stays at one. At the same point, stiff--stiff sectional curvature decays and null--null sectional curvature can have a nonzero limit. A null direction can affect unobserved predictions through their Jacobian, even though $Jv=0$ on the training inputs. Posterior probability along it depends on the full likelihood and prior.

\subsubsection{Intrinsic Geometry of Level Sets}

\begin{corollary}[Curvature of training-prediction level sets]
\label{cor:level-set-curvature}
Under the full-row-rank condition of \cref{prop:curvature-scaling}, let $\mathcal S$ be the local level set $F^{-1}(F(\theta))$ through $\theta$ with the Euclidean induced metric. For orthonormal $u,v\in\ker J$, the ambient Fisher curvature $K_{\theta,\alpha}(u,v)$ converges to the intrinsic curvature of $\mathcal S$ in that plane.
\end{corollary}

\begin{proof}
The submersion theorem identifies the tangent space with $\ker J$. Differentiating this tangency constraint determines the level set's Euclidean second fundamental form. Extend $v$ to a tangent field $V$ on $\mathcal S$ and write $D_uV$ for its Euclidean directional derivative along $u$. Differentiating $DF(V)=0$ along $u$ yields $J D_uV=-H_{uv}$. The Euclidean second fundamental form is the normal component of $D_uV$. The normal space is $\operatorname{im}J^\top$, where $J$ is an isomorphism onto the output space. Thus this component is $-J^\top(JJ^\top)^{-1}H_{uv}$. The Euclidean Gauss equation pairs these normal vectors to give
\begin{equation}
 K_{\mathcal S}(u,v)
 =H_{uu}^\top(JJ^\top)^{-1}H_{vv}
  -H_{uv}^\top(JJ^\top)^{-1}H_{uv}.
\end{equation}
This is the kernel-plane limit in \cref{prop:curvature-scaling}.
\end{proof}

The restriction of $M_\alpha$ to $T\mathcal S$ coincides with the metric induced by the ambient Euclidean inner product for every $\alpha$. The level set can have nonzero intrinsic curvature. For example, $F(\theta)=\|\theta\|^2/2$ has spherical level sets at $\rho=\|\theta\|>0$. The corresponding null-plane Fisher curvature $\alpha/(1+\alpha\rho^2)$ tends to the sphere curvature $1/\rho^2$.

\subsection{Geodesic Dynamics Along Level Sets}
\label{app:level-set-dynamics}

\begin{corollary}[Geodesic dynamics in the small-noise limit]
\label{prop:level-set-dynamics}
Let $F$ be $C^3$ and let $\gamma_\alpha$ be a geodesic of $M_\alpha=\Id_P+\alpha DF^\top DF$. At geodesic time $t$, write $J_\alpha=DF(\gamma_\alpha(t))$ and $\mathbf h_\alpha=D^2F(\gamma_\alpha(t))[\dot\gamma_\alpha(t),\dot\gamma_\alpha(t)]$. Then
\begin{equation}
 \frac{d^2}{dt^2} F(\gamma_\alpha)
     =(\Id_m+\alpha J_\alpha J_\alpha^\top)^{-1}\mathbf h_\alpha .
 \label{eq:training-acceleration}
\end{equation}
Consider initial data $(\theta_0,v_0)$ with $DF(\theta_0)v_0=0$. Suppose the Euclidean-induced level-set geodesic $\gamma_\infty$ from position $\theta_0$ and velocity $v_0$ exists on the time interval $[0,T]$ and its image is contained in the open set where $DF$ has full row rank. Then for the same fixed initial data,
\begin{align}
 \sup_{0\le t\le T}\bigl(\|\gamma_\alpha-\gamma_\infty\|
                  +\|\dot\gamma_\alpha-\dot\gamma_\infty\|\bigr)
   &= O(\alpha^{-1}), \label{eq:geodesic-level-set-rate}\\
 \sup_{0\le t\le T}\|F(\gamma_\alpha(t))-F(\theta_0)\|
   &= O(\alpha^{-1}). \label{eq:level-set-prediction-drift}
\end{align}
The constants depend on the initial data, $F$, and $T$.
\end{corollary}

The inverse in \eqref{eq:training-acceleration} shows why training predictions change slowly as $\alpha$ grows in a full-row-rank region. Their initial derivative is zero when the geodesic starts tangent to the level set. The small acceleration then keeps them close to their initial values over the fixed regular interval.

\begin{proof}
We derive the graph geodesic equation and compare it with the level-set geodesic equation on a regular finite-time neighborhood.

The Euclidean acceleration of the immersed graph geodesic is $(\ddot\gamma_\alpha,\sqrt\alpha(J_\alpha\ddot\gamma_\alpha+\mathbf h_\alpha))$. Orthogonality to every graph tangent $(u,\sqrt\alpha J_\alpha u)$ gives
\begin{align}
  (\Id_P+\alpha J_\alpha^\top J_\alpha)\ddot\gamma_\alpha&=-\alpha J_\alpha^\top\mathbf h_\alpha,\\
  \ddot\gamma_\alpha&=-J_\alpha^\top(J_\alpha J_\alpha^\top+\alpha^{-1}\Id_m)^{-1}\mathbf h_\alpha.
\end{align}
The chain rule and $\Id_m-S(S+\alpha^{-1}\Id_m)^{-1}
=(\Id_m+\alpha S)^{-1}$, for $S=J_\alpha J_\alpha^\top$, yield \eqref{eq:training-acceleration}, including at rank-deficient points for finite $\alpha$.

Along $\gamma_\infty$, the Euclidean acceleration is normal to the level set, and differentiating the constraint twice gives $J_\infty\ddot\gamma_\infty=-\mathbf h_\infty$, where $J_\infty=DF(\gamma_\infty)$ and $\mathbf h_\infty=D^2F(\gamma_\infty)[\dot\gamma_\infty,\dot\gamma_\infty]$. The acceleration is $-J_\infty^\top(J_\infty J_\infty^\top)^{-1}\mathbf h_\infty$, by the same normal-space argument as in \cref{cor:level-set-curvature}.

Choose a closed phase-space neighborhood of positive radius about the compact curve $(\gamma_\infty,\dot\gamma_\infty)([0,T])$ within the full-row-rank region. On this neighborhood $JJ^\top$ has eigenvalues bounded below by a positive constant, the velocities and $D^2F$ are bounded, and the limiting phase-space field $(v,-J^\top(JJ^\top)^{-1}D^2F[v,v])$ has bounded derivative. On this neighborhood, the acceleration fields differ only through the regularization of the inverse output-space Gram matrix. The resolvent identity at any state with $S=JJ^\top$
\begin{equation}
 (S+\alpha^{-1}\Id_m)^{-1}-S^{-1}
 =-\alpha^{-1}(S+\alpha^{-1}\Id_m)^{-1}S^{-1}
\end{equation}
bounds the difference between the finite and limiting fields by $C/\alpha$. Up to the first time the phase-space error reaches the neighborhood radius, the line segment joining the two states lies in this neighborhood. The derivative bound $L$ and Gronwall's inequality bound the error by $(C/\alpha)\int_0^t e^{L(t-s)}\,ds$. For all sufficiently large $\alpha$ this is smaller than the radius throughout $[0,T]$, which proves the first rate by continuation. In \eqref{eq:training-acceleration} the norm of the inverse is at most $(1+\alpha\lambda_*)^{-1}$ where $\lambda_*>0$ uniformly bounds the smallest eigenvalue of $JJ^\top$ from below. Integration twice, using $J(\theta_0)v_0=0$, gives the second rate, with a bound proportional to $T^2/2$.
\end{proof}

This result concerns initially tangent velocities and finite intervals within a regular region. At a fixed rank-deficient point with derivative $J$, the inverse in \eqref{eq:training-acceleration} retains the projection onto $\ker J^\top$ in the large-$\alpha$ limit. Along moving trajectories the bound requires quantitative control of the positive singular values. Uniform-in-time control and continuation through rank loss require additional hypotheses.

\paragraph{Numerical trajectory check.}
For $F(\theta)=\|\theta\|^2/2$ in $\R^3$, start at $(1,0,0)$ with velocity $(0,1,0)$. The level-set geodesic is the unit-speed great circle $(\cos t,\sin t,0)$. Direct integration on $[0,2]$ at precisions $64$, $256$, $1024$, and $4096$ checks the finite-time rates in \eqref{eq:geodesic-level-set-rate} and \eqref{eq:level-set-prediction-drift}. The maximum prediction drift on the 513-point time grid decreases from $3.02\times10^{-2}$ to $4.88\times10^{-4}$. The maximum absolute change in any position or velocity component under solver refinement is below $2.9\times10^{-10}$.

\subsection{Probability Along and Across the Level Set}
\label{app:level-set-probability}

\subsubsection{Coarea and Transverse Covariance}

The coarea formula lets us compute posterior expectations by first integrating along prediction level sets and then over the predictions themselves. This gives the limiting law on the observed level set. A Gaussian expansion in the normal directions explains why different parts of that set receive different weights.

Let $p_{\rm prior}$ be the Lebesgue prior density and $y\in\R^m$ the observed response vector. The Gaussian likelihood is proportional to $\exp(-\alpha\|F(\theta)-y\|^2/2)$. For prediction vector $z\in\R^m$ let $\mathcal S_z=F^{-1}(z)$, with Euclidean-induced volume element $d\mathrm{vol}_{\mathcal S_z}$ on regular fibers and coarea Jacobian $j_F(\theta)=\sqrt{\det(JJ^\top)}$. Assume $DF$ has full row rank on $F^{-1}(B_{r_0}(y))$, where $B_{r_0}(y)$ is the open Euclidean ball of fixed radius $r_0>0$ about $y$. For a bounded continuous test function $\varphi$, define
\begin{equation}
 A_\varphi(z)=\int_{\mathcal S_z}
       \frac{\varphi(\theta)p_{\rm prior}(\theta)}{j_F(\theta)}
       \,d\mathrm{vol}_{\mathcal S_z}(\theta)
\end{equation}
Assume $A_\varphi$ is continuous at $y$ for every such $\varphi$, with $0<A_1(y)<\infty$ for the constant test $\varphi\equiv1$. These conditions control the fiber integrals, including tails on noncompact fibers. By coarea, $A_1(z)$ is the density of the noiseless output in this neighborhood, and $A_\varphi(z)/A_1(z)$ gives the conditional prior expectation for almost every $z$ with $A_1(z)>0$. Continuity selects the conditional law at $y$.

To establish convergence with small nonzero noise, apply coarea to the posterior integrals over the regular neighborhood and control the complement separately. For a bounded test function the contribution outside $F^{-1}(B_{r_0}(y))$ is bounded by $\|\varphi\|_\infty e^{-\alpha r_0^2/2}$ before normalization. The integral of $|A_\varphi|$ over the ball is bounded by $\|\varphi\|_\infty$ by coarea and prior normalization. After multiplying by $(\alpha/2\pi)^{m/2}$, the regular-neighborhood integral tends to $A_\varphi(y)$ by the Gaussian approximate identity. Applying this argument to $\varphi$ and to $1$ proves weak convergence to the posterior limit $\nu_y$ on $\mathcal S_y$, given by
\begin{equation}
 \nu_y(d\theta)=\frac{p_{\rm prior}(\theta)}{A_1(y)j_F(\theta)}
                     \,d\mathrm{vol}_{\mathcal S_y}(\theta).
 \label{eq:coarea-limit}
\end{equation}
This conditioning formula and its use in constrained sampling have precedents in \citet{graham2017,au2023}.

\paragraph{Normal covariance contributes to longitudinal mass.}
Fix $\theta\in\mathcal S_y$ where $p_{\rm prior}$ is positive and continuous, and assume $F$ is $C^2$ on a neighborhood of $\theta$ for the normal Taylor expansion. Let $N_\theta\in\R^{P\times m}$ have orthonormal columns spanning the normal space. Write nearby points on its normal slice as $\theta+N_\theta\xi$ for displacement coordinates $\xi\in\R^m$ and put $J_\perp=JN_\theta$ at the base. Along this normal slice, the linearized response residual determines the local likelihood width. Its leading precision and covariance are
\begin{align}
 H_\perp(\theta)&=\alpha N_\theta^\top J^\top J N_\theta,\label{eq:tubular-normal}\\
 \Sigma_\perp(\theta)&=H_\perp(\theta)^{-1}.
\end{align}
The local negative log likelihood is $\frac{\alpha}{2}\|J_\perp\xi\|^2+O(\alpha\|\xi\|^3)$. With rescaled normal coordinate $u=\sqrt\alpha\,\xi$, the remainder vanishes for fixed $u$. Invertibility of $J_\perp$ implies $\|F(\theta+N_\theta\xi)-y\|\ge c_\theta\|\xi\|$ on a small enough slice for some $c_\theta>0$. The tubular volume Jacobian tends to one at $\xi=0$. Dominated convergence with a Gaussian envelope gives the centered Gaussian limit for $u$ with covariance $(J_\perp^\top J_\perp)^{-1}$. The integral of the local transverse kernel, including the prior and tubular volume factor, is asymptotic to $(2\pi)^{m/2}p_{\rm prior}(\theta)\sqrt{\det\Sigma_\perp(\theta)}$.

\begin{figure}[t]
 \centering
 \includegraphics[width=0.47\linewidth]{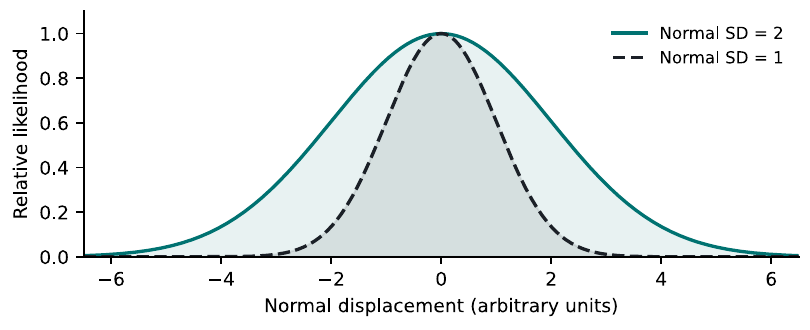}
 \caption{Transverse likelihood kernels at two level-set points of equal prior density. Doubling normal width doubles the integrated likelihood and the relative mass per unit level-set volume.}
 \label{fig:transverse-volume}
\end{figure}

The normal projector $N_\theta N_\theta^\top$ acts as the identity on the rows of $J$, so $J_\perp J_\perp^\top=JJ^\top$. Since $J_\perp$ is square, $\det H_\perp=\alpha^m\det(JJ^\top)$. Thus \eqref{eq:coarea-limit} can be written as a longitudinal density
\begin{equation}
 \frac{d\nu_y}{d\mathrm{vol}_{\mathcal S_y}}(\theta)
 \ \propto\ \frac{p_{\rm prior}(\theta)}{\sqrt{\det H_\perp(\theta)}}
 \ =\ p_{\rm prior}(\theta)\sqrt{\det\Sigma_\perp(\theta)}.
 \label{eq:transverse-volume}
\end{equation}
The factor $\alpha^{-m/2}$ cancels in normalization. Regions with the same prior density can carry different longitudinal weight because their transverse kernels integrate to different volumes (\cref{fig:transverse-volume}).

\subsubsection{Tubular Posterior Approximation}
A tubular approximation separates two choices: where to place anchors along the level set, and how widely to spread samples in the normal directions. Draw $\theta_{\mathcal S}\sim\nu_y$, then $\xi\mid\theta_{\mathcal S}\sim\N(0,\Sigma_\perp(\theta_{\mathcal S}))$ and return $\theta_{\mathcal S}+N_{\theta_{\mathcal S}}\xi$. The conditional law in ambient coordinates is independent of the choice of orthonormal frame. The first draw can use constrained HMC targeting \eqref{eq:coarea-limit} \citep{graham2017,au2023}. With a common independent standard Gaussian draw, the normal displacement is $\alpha^{-1/2}$ times a vector that is finite almost surely by full row rank on $\mathcal S_y$. The samples converge almost surely to $\theta_{\mathcal S}$. Hence the construction and the exact posterior share the weak limit $\nu_y$ under the conditions of \eqref{eq:coarea-limit}. Finite-noise accuracy and the computational cost in larger models require separate analysis.

\subsubsection{Connection to Manifold Lifting}
\label{app:lifted-fisher}

Manifold lifting also uses this Fisher geometry, but assigns a density on the lifted graph whose projection is the exact posterior at finite noise.

For additive isotropic Gaussian noise at fixed precision $\alpha$, the lifting of \citet{au2023} introduces independent auxiliary noise $\eta\sim\N(0,\Id_m)$ and the constraint $C(\theta,\eta)=F(\theta)+\alpha^{-1/2}\eta-y=0$. This lifted manifold is the graph of $\eta=\sqrt\alpha\,[y-F(\theta)]$. With the Euclidean inner product in the augmented space, the graph parametrization $\Phi_\alpha(\theta)=(\theta,\sqrt\alpha\,[y-F(\theta)])$ has Jacobian $D\Phi_\alpha$ with
\begin{equation}
 D\Phi_\alpha^\top D\Phi_\alpha=\Id_P+\alpha J^\top J=M_\alpha.
 \label{eq:lifted-fisher}
\end{equation}
For a standard Gaussian parameter prior this is precisely the prior-regularized Fisher metric used here. The level-set limit in \eqref{eq:coarea-limit} concerns $F=y$ in the original parameter space. The lifted graph exists for each positive $\alpha$ even when $J$ loses rank, since the $\eta$ block makes the constraint Jacobian $DC=D_{(\theta,\eta)}C$ full row rank.

Manifold lifting conditions the product density $p_{\rm prior}(\theta)\varphi_m(\eta)$, where $\varphi_m$ is the $m$-dimensional standard Gaussian density. The conditioned density relative to the induced graph volume is proportional to $p_{\rm prior}(\theta)\varphi_m(\eta)\det(JJ^\top+\alpha^{-1}\Id_m)^{-1/2}$. Sylvester's determinant identity gives
\begin{equation}
 \frac{\sqrt{\det M_\alpha}}{\sqrt{\det(JJ^\top+\alpha^{-1}\Id_m)}}
 =\alpha^{m/2}.
\end{equation}
The graph volume factor therefore cancels the coarea denominator up to a constant. Projecting onto $\theta$ yields the exact posterior for each finite $\alpha$. Constrained HMC on the lift targets this weighted law. Fisher exponential transport uses the same metric for geodesics with a tangent Gaussian as its base law.

\subsubsection{Analytical Regression Examples}
\label{app:level-set-regression}

\paragraph{Scalar regression.}
In \cref{sec:model}, with $\varepsilon=1$ and response zero, start at the origin with velocity $(0,v)$. The exact geodesic satisfies $s_c(w)=tv$ and $b=c\,h(w)$. Thus $F=-h(w)/(1+\alpha)$ along it. The limiting curve has $b=h(w)$ and $s_1(w)=tv$, so its training prediction is exactly zero. 

The paths alone do not determine the posterior approximation: we must also compare the probability laws along them. For $v\sim\N(0,1)$, its time-one signed arclength $s_1$ is standard normal. The coarea density per unit arclength is proportional to $e^{-(w^2+h(w)^2)/2}/g_1(w)$. For $h(w)=w^2$ this gives \eqref{eq:parabolic-arclength-density}. Indeed, $d\mathrm{vol}_{\mathcal S_0}=g_1(w)dw$ and $j_F=g_1(w)$. This yields the exact limiting slope law $p_1$ from \cref{sec:model}. By the argument in \cref{sec:expressivity}, the density in $s_1$ is non-Gaussian for $h\not\equiv0$. \Cref{fig:training-level-set}(b) shows the discrepancy for $h(w)=w^2$. Quadrature gives slope $W_1=0.08749$ for this unit tangent Gaussian, as in the limiting RLA-F row of the scalar comparison.

\paragraph{Curved regression.}
In \cref{sec:radial}, the level set is $b=\|\mathbf w\|^2+y$ and $J=(1,-2\mathbf w^\top)$. Both $j_F$ and the volume factor of the graph over $d\mathbf w$ are $\sqrt{1+4\|\mathbf w\|^2}$. Under the standard Gaussian prior, the density per unit induced volume is proportional to
\begin{equation}
 \frac{\exp[-\{\|\mathbf w\|^2+(\|\mathbf w\|^2+y)^2\}/2]}
      {\sqrt{1+4\|\mathbf w\|^2}}.
\end{equation}
Multiplying by the graph volume factor recovers the limiting slope density in \eqref{eq:radial-posterior} at $c=1$. In particular, at $y=0$ the energy is $\frac12(\|\mathbf w\|^2+\|\mathbf w\|^4)$.

\subsection{BNN Curvature Diagnostics}

For the neural models, we first determine the sign of curvature in a particular class of planes. We then measure its magnitude in several classes of planes at sampled posterior points.

\paragraph{Smooth tanh networks.}
For $f_\theta(x)=b_0+\sum_{j=1}^{n_h} v_j\tanh(a_j x+b_j)$ with $n_h\ge1$ hidden units, hidden weights $a_j$, hidden biases $b_j$, output weights $v_j$, and output bias $b_0$, take $u=\mathbf e_{v_j}$ and $v=\mathbf e_{b_j}$, the unit coordinate vectors for those parameters. With a nonempty finite training design, the linear dependence on $v_j$ gives $H_{uu}=0$, and the $i$th component of $H_{uv}$ is $\operatorname{sech}^2(a_j x_i+b_j)>0$ at finite parameters. The matrix $A$ is positive definite and the denominator is the squared area of an independent pair. Equation~\eqref{eq:fisher-graph-sectional-curvature} therefore gives $K_\theta(\mathbf e_{v_j},\mathbf e_{b_j})<0$ everywhere for $\alpha>0$. This applies to the one-hidden-unit network in \cref{app:bnn-quadrature} and the $1$--$3$--$1$ network in \cref{sec:empirical}. This calculation determines the sign only in the specified planes. It leaves the global exponential and exact representability conditions for these networks unresolved.

As a numerical check, centered differences of the graph and an independent QR normal frame reproduce these sectional curvatures to a maximum absolute discrepancy of $1.7\times10^{-9}$ over twelve seeded checks at widths one and three and observation precisions $8$ and $4096$. The script and exact check values are included in the reproduction package.

\paragraph{Curvature at posterior draws.}
\label{app:bnn131-pilot-curvature}

At each $\alpha\in\{8,64,512,4096\}$ we evaluate 32 posterior draws from the fit chains of a separate synthetic dataset (seed 50), with output weights drawn conditionally. All sampled Jacobians have full row rank. At each point we test the leading GGN eigenvector pair, 16 planes pairing the leading direction with a random null direction, and 16 planes from two random null directions. The posterior draws vary with $\alpha$, so this experiment does not test the fixed-point asymptotic rates directly. Its trends are consistent with the bounds in \cref{prop:curvature-scaling}, which hold at a fixed Jacobian and its associated planes.

\begin{figure}[!t]
 \centering
 \includegraphics[width=0.73\linewidth]{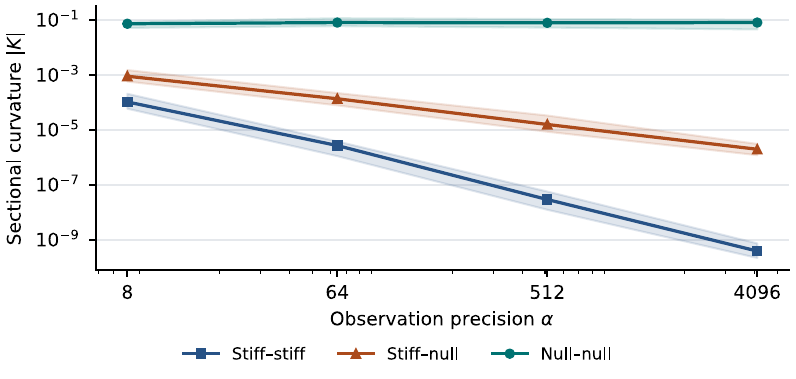}
 \caption{Neural curvature by likelihood GGN plane. Markers show medians of per-point mean $|K|$. Bands show interquartile ranges across 32 posterior draws at each precision.}
 \label{fig:bnn131-curvature}
\end{figure}

In \cref{fig:bnn131-curvature}, the median magnitude in null--null planes stays between $0.074$ and $0.082$. The stiff--stiff median falls from $1.05\times10^{-4}$ to $3.89\times10^{-10}$ and the stiff--null median falls from $9.08\times10^{-4}$ to $1.99\times10^{-6}$. At each of the 128 posterior points we also draw 256 metric-isotropic random planes (32,768 planes across posterior points). Both signs occur at every point. Positive curvatures violate the nonpositivity hypothesis of Cartan--Hadamard at these points. Conjugate points and global representability in this network remain open.

The graph and metric-derivative calculations agree on random planes at the MAPs and four posterior points per precision to absolute error below $9.6\times10^{-8}$. The scalar flat control has zero curvature. The positive control uses $F(\theta)=\|\theta\|^2/2$ and metric $\Id_{10}+\alpha\theta\theta^\top$. Its radial and tangential curvatures are $\alpha/(1+\alpha\rho^2)^2$ and $\alpha/(1+\alpha\rho^2)$. Its vertex curvature is $\alpha$ under this normalization. For the slope metric $g_c^{\rm sl}$ in \cref{sec:radial}, the vertex curvature is $4c$. The controls agree with the formulas within $5.7\times10^{-14}$.

\section{Independent Non-Identifiable Blocks}
\label{app:independent-blocks}

For independent copies of the scalar model, one might try to compensate for the mismatch within each block by correlating the tangent Gaussian across blocks. We show that these correlations cannot improve the optimal forward KL. Consider $m$ independent copies of the two-parameter likelihood, each with a zero response, a deformation $h_j$ satisfying \cref{sec:model}, its own $\alpha_j$, and independent unit Gaussian priors. The prior-regularized Fisher metric is the direct sum of the block metrics. The product of the isometries in \cref{prop:isometry} is a global isometry into $\R^{2m}$, and hence permits arbitrary correlations in the Gaussian in those coordinates. The exact transformed law is the independent product of the block posteriors. One nontrivial $h_j$ already rules out exact joint representation by \cref{thm:expressivity}, since the Gaussian would have a Gaussian marginal in that block.

Assume the moment and entropy conditions of \eqref{eq:kl} in each block. Write $\Pi$ for the joint posterior, $M$ for the product metric, and $c_j=\alpha_j/(1+\alpha_j)$. Each $K_{c_j}^*$ is computed with that block's $h_j$. The best joint forward KL is
\begin{equation}
 \inf_{Q\in\mathcal G_M}\KL(\Pi\|Q)=\sum_{j=1}^m K_{c_j}^* .
 \label{eq:product-kl}
\end{equation}
To prove \eqref{eq:product-kl}, write $P$ for the target in isometric coordinates and $Q_*$ for the normal matching its mean and covariance. For any nonsingular Gaussian $Q$, $\log(dQ_*/dQ)$ is quadratic, so its expectations under $P$ and $Q_*$ coincide. Thus $\KL(P\|Q)=\KL(P\|Q_*)+\KL(Q_*\|Q)$. Independence of the target blocks makes $Q_*$ block independent.

The candidate family allowed arbitrary cross-block covariance, but the KL identity shows that none improves on the moment-matched Gaussian. Each block contributes \eqref{eq:kl}, and a degenerate $Q$ has infinite forward KL. Thus the optimal error grows linearly when identical blocks are repeated. The metric here is separable; \cref{thm:radial-gap} treats the coupled model through a different argument, establishing uniform Wasserstein separation.

\section{Numerical Reproduction}
\label{app:numerical}

The scalar calculations use deterministic integration to check the analytical formulas and measure predictive error. The reproduction archive includes the Python script, dependency versions, vector figures, table rows, and JSON results at full precision. These calculations require no external dataset or model weights.

\paragraph{Geodesic and density checks.}
The script checks the metric identity and geodesic endpoints at three pairs of base point and velocity for each of four $(\alpha,\varepsilon)$ pairs and for two smooth choices of $h$, giving 24 endpoints. It independently computes each endpoint by integrating the geodesic equation with a high-order adaptive solver. In $(b,w)$ coordinates its acceleration is $\alpha h''(w)\dot w^2 M_{\alpha,\varepsilon}^{-1}J^\top$, since the metric's lowered Christoffel symbols are $\alpha J_l\partial_i\partial_j f_\theta(0)$, with $i,j,l$ indexing parameters and derivatives taken in $\theta$. The code requires maximum absolute error below $2\times10^{-13}$ for the metric and $2\times10^{-9}$ for the endpoints. It also checks the arc--chord inequality at the endpoints and uses a finite-difference step of $10^{-4}$ for the log-density curvature at zero. For the nonzero response calculation it checks square completion and evaluates the normalized tail log-density difference at increasing $w$.

\paragraph{Marginal quadrature.}
Integrals for moments and entropy use adaptive one-dimensional quadrature. To compute slope $W_1$, we integrate the absolute difference of the CDFs using symmetry and split the integral at numerical CDF crossings. The integration interval for the positive half is $[0,9]$, where the omitted error is negligible at the displayed precision for the reported laws. The centered $W_1$ fit uses a grid of 71 equally spaced values of $\tau$ between $0.3$ and $1.7$, followed by scalar minimization within the neighbors of the best grid point. This optimization restricts the tangent mean to zero. The analytic forward-KL optimum is checked by direct density integration and scalar minimization. \Cref{tab:slopes,tab:limit} report the slope errors and compare the limiting fits.

\begin{table}[ht]
 \centering
 \caption{Slope Wasserstein errors and minimum forward KL in the parabolic example. The optimization for the KL-optimal column uses KL as its objective, and the $W_1$ column reports its resulting slope error. KL is in nats.}
 \label{tab:slopes}
 \begin{tabular}{rrrr}
  \toprule
  $\alpha$ & RLA-F $W_1$ & KL-optimal $W_1$ & $K_c^*$ \\
  \midrule
  \SlopeRows
  \bottomrule
 \end{tabular}
\end{table}

\begin{table}[ht]
 \centering
 \caption{Limiting slope comparison for $h(w)=w^2$ and $c=1$. $\tau$ is the standard deviation in the isometric coordinate for the geodesic methods. \Cref{app:d1-certificate} encloses the unrestricted infimum.}
 \label{tab:limit}
 \begin{tabular}{lrrr}
  \toprule
  Method & $\tau$ & Slope variance & Slope $W_1$ \\
  \midrule
  Exact & --- & 0.36596 & 0 \\
  Standard RLA-F & 1.00000 & 0.47086 & 0.08749 \\
  KL-optimal & 0.86063 & 0.38145 & 0.03383 \\
  Centered $W_1$ fit & 0.80217 & 0.34493 & 0.02664 \\
  \bottomrule
 \end{tabular}
\end{table}

\paragraph{Predictive quadrature.}
For the posterior and both Gaussian transports in the parabolic example, the conditional prediction is $f_\theta(x)\mid W=w\sim\N(xw-(1-c)w^2,1/a)$. We integrate this conditional Gaussian CDF with Gauss--Legendre quadrature over $w$ and use composite Simpson integration over the output coordinate to obtain $W_1$. We compare 800 inner nodes and 7,001 output coordinates over $[-6,6]$ with 1,600 inner nodes and 14,001 output coordinates over $[-7,7]$. We also compute $\eta_\alpha$ by integrating the conditional folded-normal moment. The two settings agree to within $5\times10^{-6}$ in absolute value. The last column in Table~\ref{tab:predictive} is $\max\{0,W_1(Q^w,p_c)-e_0-2\eta_\alpha\}$, the lower bound from \eqref{eq:tradeoff-strong} for that candidate and $x=1$. \Cref{app:tubular-ablation} gives the common quadrature for the four regression-model candidates in \cref{fig:prediction} panels (a,b).

\begin{table}[ht]
 \centering
 \caption{Latent predictive $W_1$ at the observed input and at $x=1$. The final column uses the measured slope error of the named approximation.}
 \label{tab:predictive}
 \begin{tabular}{rlrrrr}
  \toprule
  $\alpha$ & Method & ID error $e_0$ & OOD error $e_1$
  & $\eta_\alpha$ & Candidate lower bound \\
  \midrule
  \PredictiveRows
  \bottomrule
 \end{tabular}
\end{table}

\subsection{Predictive Modal Structure}\label{app:predictive-modes}
A bimodal slope law need not produce bimodal predictions at finite noise. We therefore examine the predictive density separately from the slope criterion in \cref{app:kl}. For both exact and standard RLA-F slope laws, integrate the density of $\N(xw-(1-c)w^2,1/a)$ against the respective slope density. The script \texttt{experiments/d1\_certificate/check\_modes.py} integrates over $[-4,4]$ with 800 and 1,600 Gauss--Legendre nodes. It finds positive-to-negative derivative crossings on a grid of 4,001 output values in $[-5,5]$, refines them by root finding, and discards peaks below $10^{-7}$ of the grid maximum. At $x=1$, the standard law has one detected mode at $\alpha=8$ and two at $\alpha=64$ (near $-0.532$ and $0.540$). At $x=2$ it already has two at $\alpha=8$ (near $-0.973$ and $1.056$). The exact reference has one detected mode in each of these comparisons. The two quadratures agree at the displayed precision. These numerical checks identify modes within the tested range. They neither prove the number of modes globally nor locate a critical precision threshold.

\section{Banana Benchmark Calculation}
\label{app:banana-reproduction}\label{sec:banana-numerics}

\begin{table}[ht]
 \centering
 \caption{Banana benchmark with the published observations. The errors compare the standardized slope marginal to quadrature. Both mode-based rows use Fisher transport. The Euclidean mode uses the posterior Hessian for tangent precision, and the Hausdorff mode uses Fisher-plus-prior precision.}
 \label{tab:banana}
 \begin{tabular}{lrr}
  \toprule
  Method & $W_1$ & Forward KL \\
  \midrule
  \BananaRows
  \bottomrule
 \end{tabular}
\end{table}

The banana benchmark of \citet{yu2024} directly connects the scalar quadratic family to the original RLA-F study after the rescaling in \cref{app:banana}. We compare its mode-based candidates with the moment-matched tangent Gaussian. We reproduce the sufficient statistic $\bar Y$ from the public data generator with the legacy NumPy random number sequence at seed 1. The script's 100 observations agree exactly with the original array. In standardized coordinates, $\alpha=100$, $k=-2$, and $t\approx0.685583$. The reproduction archive lists the pinned source and checksum.

Write $a_0=1+2ckt$. The negative log marginal in the original slope coordinate has derivative $w(a_0+2ck^2w^2)$. Here $a_0<0$, so the two Euclidean modes have $w_\star=\pm\sqrt{-a_0/(2ck^2)}$. Their Hessian-based tangent approximation gives the slope coordinate $S$ mean $s_c(w_\star)$ and variance $g_c(w_\star)^2/(-2a_0)$. For the Hausdorff mode, the additional $\log g_c(w)$ in the energy gives a derivative of $w[a_0+2ck^2u+4ck^2/(1+4ck^2u)]$, where $u=w^2$. The bracket attains a strictly positive minimum for this dataset, so $w=0$ is the unique Hausdorff slope mode. Its Fisher-based approximation gives $S\sim\N(0,1)$.

The two published mode-based candidates change both the base and the tangent precision. Their comparison therefore measures the combined effect of these choices. Changing the base changes the location $s_c(w_0)$ of the Gaussian in the isometric coordinate. The derivative $g_c(w_0)$ scales the tangent slope, so its variance in $S$ is the tangent slope variance multiplied by $g_c(w_0)^2$. Both effects enter the transformed Gaussian. The KL fit uses the target $S$ variance. The three Gaussian approximations have the exact independent $R\sim\N(\sqrt a\,ct,1)$ under the chart \eqref{eq:isometry}, so their marginal and joint forward KL agree. The quadrature integrates CDF differences on both half-lines for the possibly shifted Gaussian. \Cref{tab:banana} summarizes the comparison.

\section{Curved-Model Predictive Quadrature}
\label{app:curved-numerics}

For $d=2$, $y=0$, and $\varepsilon=1$, we compare the standard vertex-base RLA-F with the vertex forward-KL fit in \eqref{eq:vertex-forward-kl}. Rotational symmetry reduces the comparison to radial laws, a uniform independent angle, and the Gaussian conditional intercept. This avoids approximating the reference by finite posterior samples. Their intercept coordinate $R$ is standard normal and independent of the slope. At a radius $\rho$, the exact radial posterior has density proportional to $\rho\exp[-(\rho^2+c\rho^4)/2]$. The vertex candidate has radial density $\ell_c(\rho)\ell'_c(\rho)\exp[-\ell_c(\rho)^2/(2\tau^2)]/\tau^2$, because the Euclidean tangent radius is Rayleigh. The tangent standard deviation is $\tau$; the standard candidate uses $\tau^2=1$. The fitted candidate uses $\tau^2=\E_{P_c}\ell_c(\rho)^2/2$, the forward-KL optimum among all tangent Gaussians at the vertex. Both laws have uniform independent slope angle.

Given radius $\rho$ and polar angle $\varphi$ of the slope, the prediction at distance $r$ along $\mathbf e_1$ is Gaussian with mean $r\rho\cos\varphi-\rho^2/(1+\alpha)$ and variance $1/(1+\alpha)$. The ablation uses these CDFs for the two vertex candidates, with the common quadrature in \cref{app:tubular-ablation}. A separate numerical check integrates nine pairs of geodesics with rescaled initial conditions to verify the homothety. The regression-model geodesic curves in \cref{fig:prediction} panels (a,b) use fixed vertex bases. The numerical values of the sharp constants over all bases remain open.

\section{Tubular Ablation and Limiting Predictive Error}
\label{app:tubular-ablation}\label{app:tubular-quadrature}

\subsection{Shared Geometry and Anchor Laws}
For the scalar parabola and the two-slope paraboloid, write $f_{b,w}(x)=b-\norm{w}^2+w^\top x$, with slope dimension $d\in\{1,2\}$. We observe response zero at $x=0$ under Gaussian noise of precision $\alpha$ and a standard Gaussian prior on $(b,w)$. Put $a=1+\alpha$ and $c=\alpha/a$. The marginal slope density relative to Lebesgue measure is proportional to $\exp[-(\norm{w}^2+c\norm{w}^4)/2]$, and $B\mid W=w\sim\N(c\norm{w}^2,1/a)$.

We vary only the distribution of anchors. Both tubes use the same level set and the same conditional normal perturbation.

Both tubes draw an anchor $(\norm{u}^2,u)$ on the likelihood level set. At radius $\rho=\norm{u}$, put $g_1(\rho)=\sqrt{1+4\rho^2}$. The Euclidean unit normal is $(1,-2u)/g_1(\rho)$ and the leading normal covariance in \eqref{eq:normal} reduces to the variance $1/[\alpha g_1(\rho)^2]$. With $Z\sim\N(0,1)$ independent of $u$, the two constructions therefore use the same conditional draw
\begin{equation}
 (B,W)=(\norm{u}^2,u)+\frac{Z}{\sqrt\alpha\,g_1(\rho)^2}(1,-2u).
 \label{eq:parabolic-tube}
\end{equation}
The induced volume element in the slope chart is $g_1(\rho)\,du$, and the coarea Jacobian at the anchor is also $g_1(\rho)$. Tubular--Coarea uses the prior divided by this Jacobian per unit induced volume, so the two factors cancel in the radial density. Tubular--Prior uses only the prior per unit induced volume. Let $q_{\mathrm C}$ and $q_{\mathrm P}$ be the respective densities of anchor radii. Both use an independent direction uniform on the unit sphere, with a uniform sign for $d=1$. They differ by the tilt
\begin{align}
 q_{\mathrm C}(\rho)&\propto \rho^{d-1}\exp[-(\rho^2+\rho^4)/2],\label{eq:coarea-tube-radius}\\
 q_{\mathrm P}(\rho)&= \frac{g_1(\rho)q_{\mathrm C}(\rho)}{\E[g_1(\rho_{\mathrm C})]},\qquad \rho_{\mathrm C}\sim q_{\mathrm C}.
 \label{eq:prior-tube-radius}
\end{align}
Substitution in the nonlinear predictor gives
\begin{equation}
 f_{B,W}(x)=u^\top x+\frac{1-2u^\top x/g_1(\rho)^2}{\sqrt\alpha}Z
 -\frac{4\rho^2}{\alpha g_1(\rho)^4}Z^2.
 \label{eq:parabolic-tube-predictive}
\end{equation}

\subsection{Analytic Prior-Only Limit}
Weighting surface volume only by the prior favors larger anchor radii. We prove this by comparing the radius distributions, then couple samples with a common direction to compute the exact limiting predictive Wasserstein error. Let $\rho_{\mathrm P}\sim q_{\mathrm P}$. For each $t>0$, the difference of the two survival probabilities satisfies
\begin{equation}
 \mathbb P(\rho_{\mathrm P}>t)-\mathbb P(\rho_{\mathrm C}>t)
 =\frac{\operatorname{Cov}\bigl(g_1(\rho_{\mathrm C}),\mathbf 1_{\rho_{\mathrm C}>t}\bigr)}{\E[g_1(\rho_{\mathrm C})]}>0.
 \label{eq:prior-tube-order}
\end{equation}
In \eqref{eq:prior-tube-order}, conditional on $\rho_{\mathrm C}>t$, the increasing function $g_1$ has a higher mean than it does on $\rho_{\mathrm C}\le t$. Both events have positive probability. The quantile coupling therefore gives $\rho_{\mathrm P}\ge\rho_{\mathrm C}$ almost surely, with mean difference $m_d=\E[\rho_{\mathrm P}]-\E[\rho_{\mathrm C}]>0$. Give both samples this coupling and a common independent uniform direction $\Omega$. At a unit input $x$, the expected absolute difference of the projections is $m_d\E\abs{\Omega^\top x}$. This cost is optimal because the test function $z\mapsto\abs{z}$ is $1$-Lipschitz and its expectation difference equals that same cost. The optimal joint slope cost is $m_d$, by the same coupling and the test function $w\mapsto\norm{w}$.

The tube prediction in \eqref{eq:parabolic-tube-predictive} converges in $L^1$ to $u^\top x$. The exact slope law tends to the Coarea anchor law in $W_1$ by dominated convergence of the densities and first moments. The exact latent prediction differs from the slope projection by $V/\sqrt a-\norm{W}^2/a$ with $V\sim\N(0,1)$, which vanishes in $L^1$. Thus the limiting predictive error at unit input is zero for Tubular--Coarea. For Tubular--Prior, the plateau in \eqref{eq:tube-prior-plateau} follows from
\begin{equation}
 \lim_{\alpha\to\infty} W_1\bigl(\Law(f_{B,W}(x)),P_\alpha^x\bigr)
 = m_d\E\abs{\Omega^\top x}
 = \begin{cases}m_1,&d=1,\\(2/\pi)m_2,&d=2.\end{cases}
 \label{eq:prior-tube-ood-limit}
\end{equation}
Adaptive integration of the radial means in \eqref{eq:prior-tube-ood-limit} gives $0.10712662$ for the scalar predictive limit and $0.05979104$ for the two-slope predictive limit. The limiting joint slope error for $d=2$ is $m_2=0.09391955$. Direct integration of the absolute difference of projected CDFs agrees with each predictive limit to within $5.0\times 10^{-14}$.

\subsection{Anchor-Only Control and Joint Slope Error}
As the posterior concentrates, even a point prediction can have vanishing native error at the observed input. To check whether the tubes also recover the leading posterior dispersion, we include controls that draw from the same respective laws of $u$ but set the normal displacement to zero. At the observed input their prediction is identically zero. Under the exact posterior, $\sqrt\alpha f_{B,W}(0)=\sqrt{\alpha/a}\,V-\sqrt\alpha\norm{W}^2/a$ tends to a standard normal in $W_1$. Thus the anchor-only error in noise-standardized units tends to $\sqrt{2/\pi}$ for both anchor laws even though the native error tends to zero. For either tube, \eqref{eq:parabolic-tube-predictive} gives $\sqrt\alpha f_{B,W}(0)=Z-4\rho^2 Z^2/[\sqrt\alpha g_1(\rho)^4]$, which tends to a standard normal in $W_1$. The normal perturbation therefore recovers the leading dispersion that the anchor-only controls miss.

The slope law of every reported candidate is rotation invariant. A common-direction coupling and the $1$-Lipschitz norm give equality between joint Euclidean $W_1$ and $W_1$ of the radii. The tube slope radius conditional on $u$ has the folded Gaussian law of $\abs{\rho+2\rho Z/[\sqrt\alpha g_1(\rho)^2]}$. This gives the conditional CDF used for the joint slope error.

\begin{figure}[!htbp]
 \centering
 \includegraphics[width=0.80\textwidth]{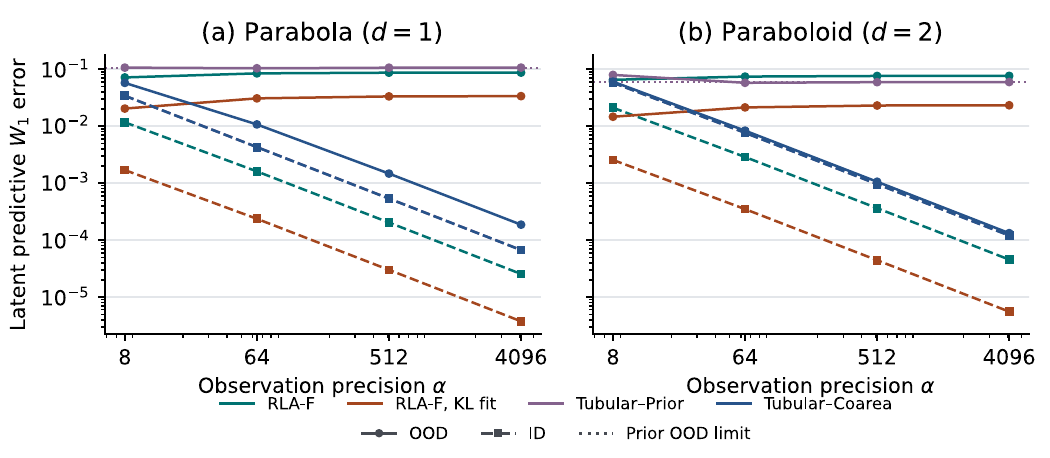}
 \caption{Latent predictive $W_1$ at the observed input (ID, dashed) and at unit distance (OOD, solid). Both tubes use the same level set, normals, and conditional covariance. Dotted lines show the Tubular--Prior OOD limits. Both RLA-F candidates start at the slope vertex; the KL fit minimizes $\KL(\Pi_\alpha\|Q)$.}
 \label{fig:prediction-detail}
\end{figure}

\subsection{Numerical Quadrature and Refinement}
For standard RLA-F and its forward-KL fit, the conditional prediction at slope $w$ is Gaussian with mean $w^\top x-\norm{w}^2/a$ and variance $1/a$. The two-slope radial measures are given in \cref{app:curved-numerics}. The tubular CDF uses the standard Gaussian mass outside the roots of the concave quadratic in \eqref{eq:parabolic-tube-predictive}, with the CDF equal to one above its maximum. At $\rho=0$ the prediction is Gaussian. For the anchor-only controls the sign and polar-angle tails are analytic. At positive argument $s\le\rho$, the conditional probability of a projection exceeding $s$ is $1/2$ for $d=1$ and $\arccos(s/\rho)/\pi$ for $d=2$.

We use Gauss--Legendre quadrature for the radius and, in $d=2$, midpoint quadrature on an equally spaced angular grid. The scalar integral uses both signs exactly. Simpson's rule on the response grid integrates the absolute CDF difference. The OOD integration runs over $[-L,L]$ in native units. The ID integration runs over $[-L-8,L+8]$ in noise-standardized units and is then divided by $\sqrt\alpha$ for the native error. We compute the anchor-only ID error directly as the exact posterior mean of $\abs{f_{B,W}(0)}$. The joint slope error integrates the absolute radial CDF difference over $[0,R]$.

Table~\ref{tab:tubular-refinement} lists the coarse and fine settings on either side of each arrow. The maximum difference over the 48 comparisons between the two rules was $1.95\times10^{-7}$ for native ID error, $9.0\times10^{-7}$ for OOD error, $5.49\times10^{-7}$ for standardized ID error, and $1.13\times10^{-7}$ for joint slope error. Tables~\ref{tab:tubular-scalar} and~\ref{tab:tubular-curved} give the fine values. The reproduction package includes full-precision values, comparison-wise changes, and the deterministic quadrature code.

\begin{table}[!htbp]
 \centering
 \caption{Coarse and fine quadrature for the tubular ablation. The radius cutoff is $R$, the native OOD response cutoff is $L$, and the fine radial rule for slopes approximates the conditional folded-Gaussian CDF.}
 \label{tab:tubular-refinement}
 \small
 \begin{tabular}{lrrrrrr}
  \toprule
  Setting & Radii & Angles & Response points & Slope nodes & $R$ & $L$ \\
  \midrule
  $d=1$ & $320\to640$ & Exact & $3073\to6145$ & $768\to1536$ & $4.0\to4.5$ & $4.5\to5.0$ \\
  $d=2$, $\alpha\le512$ & $128\to224$ & $144\to288$ & $2049\to4097$ & $768\to1536$ & $4.0\to4.5$ & $4.5\to5.0$ \\
  $d=2$, $\alpha=4096$ & $320\to448$ & $416\to544$ & $4097\to6145$ & $896\to1792$ & $4.5\to4.8$ & $5.0\to5.3$ \\
  \bottomrule
 \end{tabular}
\end{table}

\begin{table}[!htbp]
 \centering
 \caption{Tubular ablation in the scalar parabola. Predictive $W_1$ uses the observed input (ID) and $x=1$ (OOD). Standardized ID multiplies native ID by $\sqrt\alpha$. The anchor controls set the normal displacement to zero.}
 \label{tab:tubular-scalar}
 \small
 \begin{tabular}{rlrrrr}
  \toprule
  $\alpha$ & Method & ID & OOD & Standardized ID & Slope $W_1$ \\
  \midrule
  \TubularScalarRows
  \bottomrule
 \end{tabular}
\end{table}

\begin{table}[!htbp]
 \centering
 \caption{Tubular ablation in the paraboloid with two slopes. Predictive $W_1$ uses the observed input and the first unit coordinate vector. Slope $W_1$ uses Euclidean cost on the joint law of both slopes.}
 \label{tab:tubular-curved}
 \small
 \begin{tabular}{rlrrrr}
  \toprule
  $\alpha$ & Method & ID & OOD & Standardized ID & Joint slope $W_1$ \\
  \midrule
  \TubularCurvedRows
  \bottomrule
 \end{tabular}
\end{table}
\FloatBarrier

\section{Independent Quadrature Check in a Four-Parameter Network}
\label{app:bnn-quadrature}

To check an HMC reference against deterministic integration, we use the smaller predictor $f_\theta(x)=b+a\tanh(wx+u)$ with independent standard normal priors on its four parameters. The three inputs were $(-1.25,0.20,1.10)$. Responses were generated at $(b,a,w,u)=(0.2,1.25,1.1,-0.3)$ and shifted by $(0.06,-0.08,0.04)$. The Gaussian likelihood had noise standard deviation $\sigma$ equal to $0.35$ or $0.20$.

In this model, conjugacy permits exact integration of the output parameters $(b,a)$ conditional on the hidden parameters $(w,u)$; only a two-dimensional quadrature remains. We integrated the conditional Gaussian analytically and used tensor Gauss--Hermite quadrature over $(w,u)$, weighting the nodes by their marginal likelihood. This gives a mixture of univariate Gaussians for each latent prediction.

For each noise level, HMC used four chains with 14,000 retained draws each, two for fitting and two for evaluation. Across the two settings, rank-normalized split $\widehat R$ for parameters and latent predictions was below $1.001$. We averaged marginal $W_1$ in native units over ten exterior inputs disjoint from the fitting grid. For these noise levels in decreasing order of $\sigma$, the pooled held-out HMC distances to quadrature were $0.0048$ and $0.0027$. The distances between the two held-out chains were $0.0064$ and $0.0046$. Increasing the quadrature order from 120 to 150 changed the reported pointwise $W_1$ distances by at most $0.0013$ across both settings.

The affine and geodesic fits shared the Hausdorff MAP, the predictive quantile objective, and the optimization settings. Their respective OOD distances to quadrature were $(0.0435,0.0097)$ at $\sigma=0.35$ and $(0.0499,0.0088)$ at $\sigma=0.20$. These distances evaluate the fitted approximations in the smaller model, where deterministic quadrature is available. These checks apply to this reference only; the separate diagnostics for the larger network are reported in \cref{app:bnn-matched}.

\section{Matched Bayesian Neural-Network Transports}
\label{app:bnn-matched}

\subsection{Model and Posterior Reference}
The neural experiment asks how closely affine and geodesic transports can reproduce the same posterior predictions after fitting their tangent Gaussians. We first construct the HMC reference, then fit each approximation, and finally evaluate it with separate reference chains.

The network is $f_\theta(x)=b_0+\sum_{j=1}^3 v_j\tanh(a_jx+b_j)$ with ten standard normal parameters. Five synthetic datasets use independent prior draws as teachers (seeds 100--104) and their predictions at $x=-1,0,1$ as targets. Each dataset is held fixed for Gaussian observation precisions $8,64,512,4096$. Evaluation uses the 401 points on the uniform grid in $[-4,4]$, comprising three observed points, 98 interpolation points, and 300 exterior points. All results compare latent predictions. \Cref{app:bnn-quadrature} gives a separate quadrature check for the smaller four-parameter network.

All four main approximations use the same posterior reference. We sample the hidden parameters with the No-U-Turn sampler (NUTS), using a dense mass matrix. Conditional on those parameters, the output weights are Gaussian, so we integrate their contribution to the predictive CDF analytically.

Four chains supply the draws used for fitting; a separate set of eight chains supplies the evaluation reference. Each chain retains 2,000 draws, and the target acceptances are $0.80$ through precision 512 and $0.95$ at 4096. The reference checks include rank-normalized $\widehat R\le1.01$, effective sample size at least 400, and a divergence fraction at most $1\%$. All twenty configurations use HMC references that pass the prespecified validity criteria.

\subsection{Paired Transport and Fitting}\label{app:bnn-paired-fitting}
We hold the base and metric field fixed throughout the comparison. Both transports start from the same tangent Gaussian. We then fit each tangent law using the procedures below.

For $M_\alpha=\Id_{10}+\alpha J^\top J$, both transports start at the same Euclidean MAP $\hat\theta_{\rm E}$. Write their velocities as $B(\mu+LZ)$, with $BB^\top=M_\alpha(\hat\theta_{\rm E})^{-1}$, a lower triangular factor $L$, and standard Gaussian $Z$. The initial pair shares $\mu=0$, $L=\Id_{10}$, and the same draws. The matched affine approximation adds this velocity to the base, while RLA-F follows the corresponding geodesic. Both then evaluate the nonlinear network at the resulting parameter vector.

\paragraph{Numerical validity.}
Geodesics use a fixed eighth-order Runge--Kutta rule (RK8) with 128 steps. For 1,000 sampled velocities, endpoint error is $\|\theta(1)-\theta_{\rm ref}(1)\|_\infty/\max\{1,\|\theta_{\rm ref}(1)\|_\infty\}$, where $\theta_{\rm ref}(1)$ is the refined DOP853 endpoint. The $99.9$th percentile of the RK8 error must be at most $10^{-8}$. Standard DOP853 must agree with refined DOP853 to at most $10^{-10}$ in maximum error over these velocities, using the same normalization. Both DOP853 integrations must succeed. Their relative and absolute tolerances are $(10^{-10},10^{-12})$ and $(10^{-12},10^{-14})$, respectively.

At the sample level, nonfinite endpoints, nonfinite squared-speed drift, and relative squared-speed drift above $10^{-6}$ count as failures. We exclude an approximation from a configuration if more than $0.1\%$ of its samples fail these checks. For the affine approximation, we apply the same exclusion rule to nonfinite predictions.

\paragraph{Fitting objective.}
We fit both transports with a common quantile-matching objective and common Gaussian draws. Full fits optimize $\mu$ and $L$ jointly. Covariance-only fits optimize a separate $L$ while fixing $\mu=0$. The objective weights mean standardized $W_1$ at the three observed inputs by $\lambda$ and at 32 development inputs $-3.875+0.25k$, $k=0,\ldots,31$, by $1-\lambda$. The prespecified comparison uses $\lambda=0.5$. The development inputs include points outside the training interval, so the fitting objective has access to posterior predictions there. Its reference quantiles and standard deviations come only from the fitting chains.

\paragraph{Optimization and candidate selection.}
Each Adam step uses 1,024 tangent draws. Geodesic fits use four initializations and 1,500 steps. Affine fits use the same four initializations plus a start at the corresponding geodesic solution. Each affine initialization is optimized for both 6,000 and 24,000 steps. The geodesic and affine learning rates start at $0.03$ and $0.01$, respectively, and drop to $0.003$ for the final 500 steps. We average the final 500 iterates and select the candidate with the smallest loss evaluated on two batches of 32,768 draws. The longer run is selected in 28 of the 40 affine fits, and five selected fits start from the geodesic solution. The resulting comparison measures what these optimization procedures achieve within their budgets; it does not identify the infimum over either family. The evaluation criteria were specified before the paired comparison, which reuses the geodesic fits, datasets, and HMC references from the absolute-error study.

\subsection{Evaluation and Decision Rule}\label{app:bnn-paired-evaluation}
\paragraph{Predictive errors.}
Per-input predictive $W_1$ uses 16,000 draws from each approximation and quantiles of the evaluation-chain reference. The ID metric averages $W_1$ in native units over the three observed inputs. The OOD metric averages $W_1$ divided by the reference predictive standard deviation separately at each of the 300 exterior points.

\paragraph{Reference resolution and bootstrap.}
The Monte Carlo floor compares four evaluation chains with the other four. This split estimates the scale of Monte Carlo variability. We do not subtract it from the measured approximation errors. Each of the 1,000 bootstrap replicates resamples HMC draws in blocks of 50 within each chain. Both approximations use the same resampled reference in each replicate. We resample their own draws separately, keeping all predictions from a sampled function together.

\paragraph{Prespecified contrasts.}
The primary contrast compares the full fits at precision 4096. The covariance-only contrast and the lower precisions are secondary. For each dataset and metric, the ratio is affine error over geodesic error. The 2.5th and 97.5th percentiles of this ratio across the bootstrap replicates form its prespecified interval. An interval above 2 favors geodesic transport, and an interval below $1/2$ favors affine transport. An interval inside $[1/2,2]$ indicates equivalence at the specified margin. Other intervals are inconclusive. We report an overall classification only when at least four of five datasets agree. Otherwise, we report the results as heterogeneous.

\begin{table}[!htbp]
 \centering
 \small
 \caption{Ratios of fitted affine to fitted geodesic error at $\alpha=4096$. The intervals use the prespecified paired percentile bootstrap. Full fits optimize both tangent mean and covariance. Covariance-only fits fix the tangent mean at zero.}
 \label{tab:bnn-matched-primary}
 \begin{tabular}{rrrrr}
  \toprule
  & \multicolumn{2}{c}{Native ID} & \multicolumn{2}{c}{Standardized OOD} \\
  \cmidrule(lr){2-3}\cmidrule(l){4-5}
  Dataset & Ratio & 95\% interval & Ratio & 95\% interval \\
  \midrule
  \multicolumn{5}{l}{Full fit} \\
  \MatchedBNNPrimaryRows
  \midrule
  \multicolumn{5}{l}{Covariance-only fit} \\
  \MatchedBNNCovPrimaryRows
  \bottomrule
 \end{tabular}
\end{table}

\begin{table}[ht]
 \centering
 \caption{Median predictive $W_1$ across five datasets at a common Euclidean MAP. Errors outside the observed input range are standardized by pointwise HMC predictive SDs: $1<|x|\le4$ within the fitting window and $4<|x|\le8$ beyond it (F1). Parentheses give errors at observed inputs in native units.}
 \label{tab:bnn-matched}
 \small
 \setlength{\tabcolsep}{5pt}
 \begin{tabular}{@{}rrrrr@{}}
  \toprule
  & \multicolumn{2}{c}{Affine transport} & \multicolumn{2}{c}{Geodesic transport} \\
  \cmidrule(lr){2-3}\cmidrule(l){4-5}
  $\alpha$ & Matched & Fitted & RLA-F & Fitted RLA-F \\
  \midrule
  \MatchedBNNRows
  \midrule
  \multicolumn{5}{@{}l}{\emph{Beyond the fitting window (F1)}} \\
  4096 & --- & 0.232 & 0.246 & 0.0224 \\
  \bottomrule
 \end{tabular}
\end{table}

\subsection{Transport Comparison Results}
All 20 configurations and 40 fitted pairs satisfy the validity criteria. At $\alpha=4096$, each of the five OOD ratios has a lower interval endpoint above 2 for both fit types (\cref{tab:bnn-matched-primary}). At the observed inputs, the native-unit errors favor geodesic transport on three datasets for the full fit and two for the covariance-only fit; the other comparisons are inconclusive. Across the 80 dataset--precision--fit--metric comparisons, none favored affine transport at the prespecified margin. No fitted pair favors one transport at the observed inputs and the other on the exterior inputs under this decision rule. The median full-fit OOD ratio rises from $1.47$ at $\alpha=8$ to $11.18$ at $\alpha=4096$.

\begin{table}[!htbp]
 \centering
 \small
 \setlength{\tabcolsep}{4pt}
 \caption{Aggregate interval classifications and median Monte Carlo floors across the five datasets. Geodesic denotes superiority at the factor-of-two margin. Heterogeneous indicates fewer than four matching dataset labels.}
 \label{tab:bnn-matched-decisions}
 \begin{tabular}{rcccc}
  \toprule
  & \multicolumn{2}{c}{Standardized OOD} & \multicolumn{2}{c}{Native ID} \\
  \cmidrule(lr){2-3}\cmidrule(l){4-5}
  $\alpha$ & Full & Covariance only & Full & Covariance only \\
  \midrule
  \MatchedBNNDecisionRows
  \bottomrule
 \end{tabular}
 \qquad
 \begin{tabular}{rrr}
  \toprule
  & \multicolumn{2}{c}{Median floor} \\
  \cmidrule(l){2-3}
  $\alpha$ & Native ID & Standardized OOD \\
  \midrule
  \MatchedBNNFloorRows
  \bottomrule
 \end{tabular}
\end{table}

\paragraph{Bootstrap sensitivity.}
At $\alpha=4096$, two point estimates exceed their prespecified percentile intervals. They are the full-fit OOD ratio on dataset 100 ($11.726$ versus $[6.946,11.510]$) and the covariance-only ID ratio on dataset 101 ($8.955$ versus $[4.159,8.802]$). Both intervals follow from the empirical bootstrap quantiles. A percentile interval can exclude the original estimate when the bootstrap distribution shifts. Sampling variability in the reference and approximations may contribute to this shift, especially when the measured errors are near the Monte Carlo floor. We have not established its cause or verified the coverage of these intervals. As an exploratory sensitivity check, reflecting the interval on the log-ratio scale maps the percentile interval $[\ell,u]$ to $[\widehat\rho^2/u,\widehat\rho^2/\ell]$. This check retains the geodesic OOD label on all five datasets at the primary precision for both fit types. It gives four geodesic ID labels for the full fits and three for the covariance-only fits, compared with three and two under the prespecified intervals. Across the 80 comparisons it changes 20 individual labels. \Cref{tab:bnn-matched-decisions} uses the prespecified intervals.

\subsection{Absolute-Error and Sensitivity Analyses}

\paragraph{Absolute-error criteria.}
The absolute-error analysis asks whether errors decrease at observed inputs while remaining detectable away from them. The paired comparisons address a different question on the same datasets: which transport has the smaller error. The ID contraction criterion required $E_{\rm ID}(4096)\le E_{\rm ID}(8)/8$ and $E_{\rm ID}(4096)\le E_{\rm ID}(512)$, or a native-unit ID error at most twice the reference split floor at every precision. Standard RLA-F met the ID contraction and OOD persistence criteria on all five datasets. The full Euclidean-base fits also met the ID contraction criterion but were classified as inconclusive on all five datasets. At $\alpha=4096$, each full fit's $95\%$ interval for standardized OOD error had a lower endpoint below the persistence threshold $0.05$ and an upper endpoint above the negligible-error threshold $0.02$. The negligible-error threshold was comparable to the Monte Carlo floors, limiting our ability to distinguish small approximation errors from reference variability. \Cref{app:bnn-paired-evaluation,app:bnn-extrapolation} use the paired ratio rules.
\paragraph{Covariance-only fit.}
\Cref{tab:bnn-fit-modes} quantifies the improvement obtained without adjusting the mean, using median OOD errors and reduction shares. We divide the decrease in median error obtained by fitting only the covariance by the decrease obtained by fitting both mean and covariance, using standard RLA-F as the baseline in each case. The covariance-only fit attains $96.47$--$99.88\%$ of the full reduction by this measure. Each fitting procedure selects its own covariance matrix. Across precisions and both fit types, 38 of 40 geodesic fits have ID and OOD errors within three times their respective Monte Carlo floors. The affine fits meet this descriptive criterion in all ten comparisons at $\alpha=8$, in four of ten at $\alpha=64$, and in none at the two higher precisions.

\begin{table}[!htbp]
 \centering
 \small
 \caption{Median standardized OOD $W_1$ for geodesic candidates at the two MAPs. Each cell uses five datasets unless the valid count appears in parentheses. The share compares reductions in the Euclidean-base medians relative to standard RLA-F.}
 \label{tab:bnn-fit-modes}
 \begin{tabular}{rrrrrrrr}
  \toprule
  & \multicolumn{4}{c}{Euclidean MAP} & \multicolumn{3}{c}{Hausdorff MAP} \\
  \cmidrule(lr){2-5}\cmidrule(l){6-8}
  $\alpha$ & Standard & Covariance only & Full & Share (\%) & Standard & Covariance only & Full \\
  \midrule
  \MatchedBNNFitModeRows
  \bottomrule
 \end{tabular}
\end{table}

\paragraph{Sensitivity to the base point.}
To assess the effect of the base point, we compare the Euclidean MAP in \eqref{eq:euclidean-map} with the Hausdorff MAP in \eqref{eq:hausdorff-map}, as discussed by \citet{yu2024}. The latter minimizes the volume-adjusted objective. At each base, the same metric field defines the standard tangent precision and the whitening matrix for fitting. At $\alpha=4096$, the standard OOD median is $0.313$ at the Euclidean base and $0.274$ at the Hausdorff base. Fitting at the Hausdorff base lowers the median to $0.0188$. Thus both tested bases leave a substantial discrepancy with the standard tangent Gaussian. The Hausdorff fits use the same datasets and reference. On dataset 104 at $\alpha=64$, the covariance-only Hausdorff fit exceeds the RK8 endpoint-error limit ($1.60\times10^{-8}$) with zero sample-level failures. At $\alpha=512$, the $99.9$th percentiles of RK8 endpoint error are $5.51\times10^{-6}$, $1.03\times10^{-4}$, and $1.68\times10^{-4}$ for the standard, covariance-only, and full Hausdorff arms, respectively. All exceed the $10^{-8}$ limit. Their sample failure rates are $5.4\%$, $16.6\%$, and $15.8\%$, respectively. The corresponding medians exclude these cells. The transport contrasts in \cref{tab:bnn-matched} keep a common Euclidean base.

\paragraph{Marginal moments and joint predictions.}
For the full fits at $\alpha=4096$, the affine-to-geodesic ratio is $8.7$--$30.5$ for the average absolute log variance ratio to HMC, and $4.5$--$14.5$ for the average absolute mean error divided by the HMC standard deviation, both on the exterior inputs. Joint diagnostics use the mean absolute difference of off-diagonal predictive correlations on a 41-point subgrid and sliced $W_1$ on the full grid with 500 fixed unit directions. Their affine-to-geodesic ratios are $4.5$--$11.9$ and $5.2$--$13.7$, respectively. These joint diagnostics were not part of the fitting loss, which uses only marginal quantiles. The reported ratios are point estimates.

\paragraph{Weight on observed inputs.}
The sensitivity analysis on dataset 100 varies $\lambda$ over $\{0,0.25,0.5,0.75,1\}$. At $\alpha=4096$, the affine full fit's OOD error increases from $0.107$ to $0.686$ from the first to the last setting. Across the sweep, its ID error ranges from $0.000331$ to $0.0218$. The geodesic candidate at $\lambda=0.5$ attains $0.0176$ OOD and $0.000244$ ID. Every tested affine candidate has larger errors on both metrics than this point. The geodesic candidate at $\lambda=1$ fails the integration check for this configuration and is excluded under the numerical validity criterion. This comparison is limited to one dataset and to the fits obtained with the tested objectives and optimization budgets.

\FloatBarrier
\Needspace{11\baselineskip}
\subsection{Extrapolation Beyond the Fitting Window}\label{app:bnn-extrapolation}

\paragraph{Fixed candidates and new inputs.}
The fitting objective in \cref{app:bnn-paired-fitting} includes reference quantiles at development inputs within $[-4,4]$. To test predictions outside that window, we keep the approximations and their bases fixed and use the same five datasets and eight HMC evaluation chains. The original OOD region contains 300 inputs with $1<|x|\le4$. F1 adds 200 inputs with $4<|x|\le8$ at spacing $0.04$ on each side, and F2 adds 200 inputs with $8<|x|\le16$ at spacing $0.08$. The last region consists of the two analytic limits of the tanh network,
\begin{equation}\label{eq:bnn-saturation}
 f_\theta(\pm\infty)=b_0+\sum_{j=1}^3 v_j\,\tau_j^\pm,\qquad
 \tau_j^\pm =
 \begin{cases}
  \pm\operatorname{sign}(a_j), & a_j\ne0,\\
  \tanh(b_j), & a_j=0 .
 \end{cases}
\end{equation}
We apply \eqref{eq:bnn-saturation} to the approximation draws and to the conditional Gaussian prediction under each HMC draw of the hidden parameters. The saturated predictions depend on the output weights and hidden slope signs for nonzero $a_j$. They therefore test how the fitted law distributes mass over saturated functions, beyond its description of the transitions at finite inputs.

\paragraph{Reproduction and numerical checks.}
Each candidate uses the 16,000 draws determined by the base, tangent parameters, random draws, and integrator in \cref{app:bnn-paired-fitting}. Regenerating the predictions and error curves on the original grid gives exact agreement with the stored results. All 20 configurations and 60 region-specific HMC checks meet the prespecified validity criteria. The largest rank-normalized $\widehat R$ and smallest effective sample size over the new checks are about $1.0008$ and $14{,}159$.

\paragraph{Error comparisons.}
As in \cref{app:bnn-paired-evaluation}, we average pointwise latent $W_1$ divided by the reference predictive standard deviation over the region. We use three error ratios for each fit type to separate two questions: how the geodesic fit compares with the other approximations, and how its own error changes beyond the fitting window. C1 divides the standard RLA-F error by the fitted geodesic error in the same region. C2 divides the fitted affine error by the fitted geodesic error in the same region. C3 divides the fitted geodesic error in a new region by its error in the original OOD region. The primary comparisons are C1 and C3 for the full fit at $\alpha=4096$ in F1; the remaining comparisons are secondary.

We use 1,000 paired bootstrap replicates with HMC blocks of 50 and resampling of entire prediction vectors from each candidate. For C3, we reuse the same resampling indices across regions, so predictions from a common draw remain linked. We use 95\% percentile intervals. For C1 and C2, intervals entirely above $2$ favor the geodesic candidate, and intervals entirely below $1/2$ favor the respective comparator. For C3, these two cases indicate degradation and improvement, respectively. An interval within $[1/2,2]$ indicates equivalence at the specified margin. Other intervals are inconclusive. An overall classification requires the same outcome in at least four of five datasets.

\begin{table}[!htbp]
 \centering
 \small
 \caption{Per-dataset full-fit contrasts at $\alpha=4096$ in F1. Entries give the error ratio and its paired 95\% interval. C1 compares standard RLA-F with the geodesic fit, C3 compares the geodesic fit in F1 with the same fit in original OOD, and C2 compares fitted affine with fitted geodesic. The last two columns give the reference split floors.}
 \label{tab:bnn-extrapolation-primary}
 \begin{tabular}{rrrrrr}
  \toprule
  Dataset & C1 & C3 & C2 & F1 floor & Original floor \\
  \midrule
  \ExtrapolationPrimaryRows
  \bottomrule
 \end{tabular}
\end{table}

\paragraph{Results.}
In F1 at $\alpha=4096$, the full geodesic fit outperforms standard RLA-F on all five datasets under the specified decision rule. Its error also meets the equivalence criterion relative to its own error in the original OOD region. The secondary affine comparison favors the geodesic fit on all five datasets (\cref{tab:bnn-extrapolation-primary}). The Monte Carlo floors are similar in the original region and F1. Because the errors are close to these floors, the equivalence result concerns the measured errors at the specified margin; it cannot establish equality of the underlying approximation errors.

\begin{figure}[!htbp]
 \centering
 \includegraphics[width=0.71\linewidth]{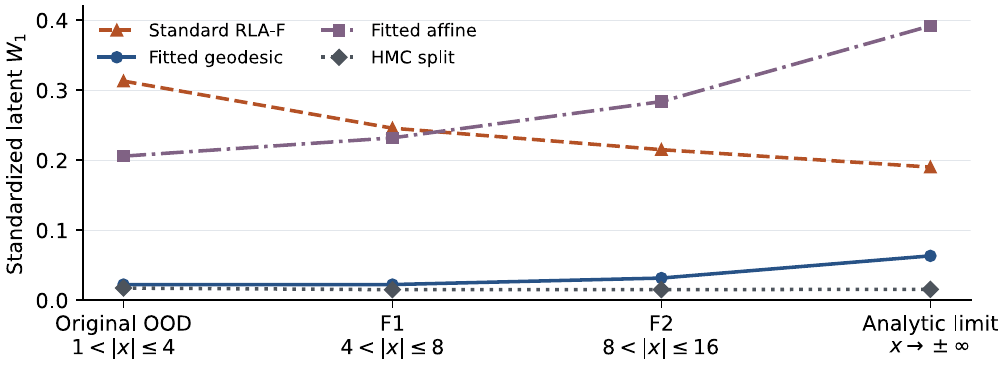}
 \caption{Median standardized latent predictive $W_1$ over the five datasets at $\alpha=4096$. Lines connect regional summaries for the two full fits and standard RLA-F. The HMC split is the Monte Carlo floor. All candidate parameters were fixed before extrapolation.}
 \label{fig:bnn-extrapolation}
\end{figure}

\paragraph{Further extrapolation.}
The fitted geodesic median increases from $0.0224$ in F1 to $0.0317$ in F2 and $0.0634$ at saturation (\cref{fig:bnn-extrapolation,tab:bnn-extrapolation-medians}). At saturation the geodesic full fit still satisfies the superiority criterion against standard RLA-F in four of five datasets and against fitted affine in five of five. The geodesic covariance-only medians at this precision are $0.0355$, $0.0518$, and $0.0655$ over the same three regions. At $\alpha=8,64,512$, the covariance-only fit has a degradation label at saturation in four of five datasets. Full-fit labels at those precisions are heterogeneous or inconclusive (\cref{tab:bnn-extrapolation-decisions}). The full and covariance-only procedures select different covariance matrices. Their comparison therefore measures the benefit of fitting mean and covariance jointly, rather than the effect of changing the mean while holding the covariance fixed. The extrapolation uses new inputs for the same inference problems. Generalization to new datasets or architectures remains to be tested.

\begin{table}[!htbp]
 \centering
 \small
 \caption{Median standardized latent predictive $W_1$ over five datasets. The last column is the median error between reference splits. The $\pm\infty$ row averages the two analytic limits for each dataset before taking the median.}
 \label{tab:bnn-extrapolation-medians}
 \begin{tabular}{rrrrrrrr}
  \toprule
  & & \multicolumn{3}{c}{Geodesic} & \multicolumn{2}{c}{Affine} & HMC split \\
  \cmidrule(lr){3-5}\cmidrule(lr){6-7}\cmidrule(l){8-8}
  $\alpha$ & Region & Standard & Covariance only & Full & Covariance only & Full & Floor \\
  \midrule
  \ExtrapolationRegionalRows
  \bottomrule
 \end{tabular}
\end{table}

\begin{table}[!htbp]
 \centering
 \small
 \caption{Classifications under the prespecified decision rule. G favors the geodesic fit. S favors standard RLA-F and A favors fitted affine. E denotes equivalence, D degradation, M improvement, I inconclusive, and H heterogeneous. Parentheses count the datasets supporting the aggregate label.}
 \label{tab:bnn-extrapolation-decisions}
 \begin{tabular}{rrcccccc}
  \toprule
  & & \multicolumn{3}{c}{Full fit} & \multicolumn{3}{c}{Covariance-only fit} \\
  \cmidrule(lr){3-5}\cmidrule(l){6-8}
  $\alpha$ & Region & C1 & C2 & C3 & C1 & C2 & C3 \\
  \midrule
  \ExtrapolationDecisionRows
  \bottomrule
 \end{tabular}
\end{table}

\FloatBarrier
\section{Four-Parameter Neural Network: Quadrature and Free-Base Fitting}
\label{app:bnn4-extended}
The model in \cref{sec:bnn4-quadrature} extends the quadrature check in \cref{app:bnn-quadrature}. Here the reference is computed directly by quadrature, rather than by fitting to HMC samples. We vary the observation precision and allow the base of the geodesic transport to move. This experiment measures predictive discrepancies of the candidates found; it does not minimize the distance with a global certificate.

\subsection{Data and predictive reference}
The observed inputs are $(-1.25,0.20,1.10)$. The generating parameters are $(b,a,w,u)=(0.2,1.25,1.1,-0.3)$. We add $(0.06,-0.08,0.04)$ to the generator outputs for the original response vector. Three additional vectors use independent Gaussian perturbations of standard deviation $0.06$ with seeds 8601--8603. Each vector is fixed across $\alpha\in\{8,64,512,4096,32768\}$. The generating network and input locations are common to all four cases.

Let $\beta=(b,a)^\top$ and $D(w,u)$ be the three-row matrix with rows $(1,\tanh(wx_i+u))$. Conditional on $(w,u)$ and $y$, the output parameters satisfy
\begin{align*}
 A&=I_2+\alpha D^\top D, & m&=\alpha A^{-1}D^\top y,\\
 \beta\mid w,u,y&\sim\mathcal N(m,A^{-1}).
\end{align*}
The hidden-parameter density is proportional to
\[
 \exp[-(w^2+u^2)/2] (\det A)^{-1/2}
 \exp[-(\|m\|^2+\alpha\|y-Dm\|^2)/2].
\]
For any linear projection of latent predictions, conditional on $(w,u)$ the projection is Gaussian. Integrating these Gaussian laws against the hidden-parameter density gives its reference CDF. We invert the CDF to compute reference quantiles. This procedure also yields the joint predictive covariance by the law of total covariance.

We use the symmetry $(a,w,u)\mapsto(-a,-w,-u)$, which leaves predictions unchanged, and integrate over $w>0$. Gauss--Legendre panels in $u$ concentrate near the curve where the ratio of predicted response contrasts matches the observed ratio. At $\alpha=32768$, we also subdivide the $w$ domain. The two finest levels use 768 and 1152 $w$ nodes across twelve panels, with 48 and 56 $u$ nodes per panel, respectively. The half-width of the hidden domain increases from 9 to 10 and the CDF resolution also increases. The largest final change in an individual projection at this precision is $5.11\times10^{-6}$.

\subsection{Transports, objectives, and evaluation}
All geodesic candidates use $M_\alpha=I_4+\alpha J^\top J$, with $J$ the Jacobian of the three observed predictions. Ordinary Laplace uses the Euclidean MAP and the inverse posterior Hessian. Standard RLA-F uses the Hausdorff MAP and the inverse metric there. The fitted affine and fixed-base geodesic transports share the Hausdorff MAP; the free-base candidate also fits the starting point. For numerical optimization, the tangent law is parameterized by a mean and a lower triangular factor with positive diagonal in metric-whitened coordinates. This gives the full positive-definite tangent covariance family at each base.

Let $P_x$ and $Q_x$ denote the reference and approximate laws of $f_\theta(x)$. Define $\mathcal L_{\rm ID}$ as the mean standardized quantile discrepancy at the three observations. For marginal fitting, $\mathcal L_{\rm tar}$ averages the standardized quantile discrepancies at $(-4,-2,0,2,4)$. For joint fitting, let $F$ be the vector of predictions at those five inputs. Draw 24 unit directions on the sphere (seed 7013), and compare the one-dimensional laws of $v^\top F$ for each direction. This gives $\mathcal L_{\rm tar}$ for the joint fit. The loss is
\[
 \mathcal L_\lambda=\lambda\mathcal L_{\rm ID}+(1-\lambda)\mathcal L_{\rm tar},
\]
where each term normalizes its quantile discrepancy by the corresponding reference predictive standard deviation. We use $\lambda=0.5$ unless otherwise stated. The implementation smooths the absolute value as $\sqrt{e^2+10^{-12}}$ for optimization, where $e$ is the standardized quantile difference.

The free-base arm uses five initializations: the Hausdorff MAP, the previous fixed-base candidate, two bases sampled from the integrated posterior, and the Euclidean MAP. Each start receives 140 Adam steps with batches of 256 Sobol draws. The two best starts receive 480 further steps with batches of 512. At precisions 4096 and 32768 the selected free-base candidates receive an additional stage of up to 384 steps with batches of 2048 and a validation set of 4096 draws. The fixed-base and affine fits use the common protocol without this last stage. We therefore compare attained fits, not equal-cost global optima.

Evaluation uses the mean $W_1$ at the three observed inputs (ID), the mean $W_1$ at the ten held-out exterior inputs
\[
 -3.75,-3.25,-2.75,-2.25,-1.75,1.60,2.10,2.60,3.10,3.60,
\]
and sliced $W_1$ on the joint prediction vector, using 96 unit directions (seed 32917) independent of the fitting directions. Each distance is evaluated by midpoint quadrature on 1024 quantile probabilities. We also report the Frobenius norm of the difference between predictive covariance matrices. Unlike the standardized fitting objective and the ten-parameter OOD metric, all the reported four-parameter distances are in native units. We average two scrambled Sobol evaluations with 65,536 draws each, and use an additional 32,768-draw evaluation to check sampling sensitivity.

\subsection{Results of fitting and replication}

\begin{table}[ht]
\centering
\caption{Original responses at $\alpha=4096$, joint fitting. Only the free-base row includes the additional optimization stage. Covariance error is the Frobenius norm.}
\label{tab:bnn4-five}
\begin{tabular}{lrrrr}
\toprule
Method & ID $W_1$ & Exterior $W_1$ & Sliced $W_1$ & Covariance error \\
\midrule
Laplace & 0.09738 & 0.14007 & 0.13828 & 0.11915 \\
Standard RLA-F & $3.83\times10^{-5}$ & 0.07650 & 0.09146 & 0.40228 \\
Fitted affine & 0.000695 & 0.12746 & 0.14201 & 0.35120 \\
Fitted RLA-F (fixed base) & $2.15\times10^{-5}$ & 0.00664 & 0.00800 & 0.02620 \\
Fitted RLA-F (free base) & $1.82\times10^{-5}$ & 0.00610 & 0.00765 & 0.03108 \\
\bottomrule
\end{tabular}
\end{table}
The common protocol already reduces the free-base exterior error to $0.00628$ at $\alpha=4096$ for the original responses. The additional optimization stage reduces it to $0.00610$. The fixed-base fit reaches $0.00664$ with its smaller budget. The joint objective is particularly useful at $\alpha=8$: for the original responses, it reduces the free-base sliced error from $0.05031$ to $0.00338$ and the covariance error from $0.31543$ to $0.01305$, compared with marginal fitting. At high precision both objectives leave similar exterior and joint errors.

\begin{table}[ht]
\centering
\caption{Free-base geodesic fits with the joint objective. The additional optimization stage is used at 4096 and 32768; the original responses at the first four precisions reuse the initial experiment.}
\label{tab:bnn4-replication}
\begin{tabular}{lrrrr}
\toprule
Responses & $\alpha$ & ID $W_1$ & Exterior $W_1$ & Sliced $W_1$ \\
\midrule
Original & 8 & 0.000899 & 0.00237 & 0.00338 \\
Original & 64 & 0.000292 & 0.00467 & 0.00481 \\
Original & 512 & 0.000120 & 0.00728 & 0.00802 \\
Original & 4096 & $1.82\times10^{-5}$ & 0.00610 & 0.00765 \\
Original & 32768 & $4.70\times10^{-6}$ & 0.00641 & 0.00781 \\
8601 & 8 & 0.000861 & 0.00211 & 0.00317 \\
8601 & 64 & 0.000243 & 0.00421 & 0.00437 \\
8601 & 512 & $9.62\times10^{-5}$ & 0.00671 & 0.00716 \\
8601 & 4096 & $1.95\times10^{-5}$ & 0.00621 & 0.00746 \\
8601 & 32768 & $5.81\times10^{-6}$ & 0.00612 & 0.00729 \\
8602 & 8 & 0.000698 & 0.00237 & 0.00345 \\
8602 & 64 & 0.000237 & 0.00406 & 0.00413 \\
8602 & 512 & $8.54\times10^{-5}$ & 0.00525 & 0.00709 \\
8602 & 4096 & $1.70\times10^{-5}$ & 0.00592 & 0.00684 \\
8602 & 32768 & $6.31\times10^{-6}$ & 0.00588 & 0.00694 \\
8603 & 8 & 0.00123 & 0.00241 & 0.00323 \\
8603 & 64 & 0.000296 & 0.00445 & 0.00473 \\
8603 & 512 & $3.29\times10^{-5}$ & 0.00615 & 0.00796 \\
8603 & 4096 & $1.92\times10^{-5}$ & 0.00644 & 0.00807 \\
8603 & 32768 & $4.43\times10^{-6}$ & 0.00644 & 0.00795 \\
\bottomrule
\end{tabular}
\end{table}
Across the four response vectors, increasing precision from 4096 to 32768 reduces ID error, but leaves exterior errors near $0.006$. This is a finite-precision finding for the tested response vectors and attained fits, not a demonstration of an asymptotic plateau.

\subsection{Sensitivity to the fitting objective}
We repeat the free-base joint fit at $\alpha=32768$ for the original responses with six values of $\lambda$. All weights use the same five initializations: the earlier balanced free-base fit, the earlier fixed-base fit, the standard Hausdorff initialization, and two posterior bases. The optimization budgets are identical across weights. The evaluation uses the same two scrambled Sobol batches for paired comparisons.

\begin{table}[ht]
\centering
\caption{Sensitivity to the ID weight, original responses at $\alpha=32768$. ID standardized averages pointwise $W_1$ divided by reference predictive standard deviation.}
\label{tab:bnn4-weight}
\begin{tabular}{rrrrr}
\toprule
$\lambda$ & ID $W_1$ & ID standardized & Exterior $W_1$ & Sliced $W_1$ \\
\midrule
0.00 & 0.00749 & 1.356017 & 0.005879 & 0.007552 \\
0.10 & $4.38\times10^{-6}$ & 0.000794 & 0.006408 & 0.007802 \\
0.25 & $3.86\times10^{-6}$ & 0.000699 & 0.006381 & 0.007794 \\
0.50 & $3.96\times10^{-6}$ & 0.000716 & 0.006406 & 0.007803 \\
0.75 & $4.00\times10^{-6}$ & 0.000725 & 0.006390 & 0.007794 \\
0.90 & $3.96\times10^{-6}$ & 0.000717 & 0.006387 & 0.007795 \\
\bottomrule
\end{tabular}
\end{table}
Among positive weights, the range of exterior errors is $2.68\times10^{-5}$, below the measured exterior sampling discrepancy (roughly $1.2$--$1.4\times10^{-4}$). Setting $\lambda=0$ reduces the exterior error by $8.24\%$ relative to $0.5$, but increases the standardized ID error to 1.36. The joint fitting target still contains predictions at five inputs, not the ten held-out exterior inputs. Thus the result weakens the explanation based on the ID weight; it does not characterize the optimum for other losses or the global Pareto frontier.

\subsection{Numerical controls}
We compare the reference quantiles at successive quadrature levels, and compare evaluation on 1024 and 2048 probability midpoints at the highest precision. The latter changes the aggregate exterior and sliced distances by less than one thousandth of the corresponding residuals. A separate diagnostic repeats geodesic integration with tighter tolerance on the same velocities. The principal solver uses adaptive Dormand--Prince 5(4). For the highest precision, an independent DOP853 implementation solves the $4\times4$ metric system directly. Its test set includes 32 predetermined velocities and the 32 requiring the most steps among 1024 candidate velocities.

Across all four response vectors and both objectives at $\alpha=32768$, the largest observed prediction difference in the independent integration check is $7.95\times10^{-11}$, and the largest relative kinetic-energy drift is $8.14\times10^{-11}$. For the refined free-base fits, exterior residuals are at least 27.3 times the sampling discrepancy and 8600 times the last quadrature discrepancy. The corresponding ratios for sliced $W_1$ are at least 30.3 and 5199. These are convergence diagnostics rather than rigorous error bounds. In particular, the small ID errors are on the scale of the sampling discrepancy.

\begin{table}[ht]
\centering
\caption{Last quadrature refinement at $\alpha=32768$, measured by differences of reference quantiles in the indicated metrics.}
\label{tab:bnn4-gates}
\begin{tabular}{lrrr}
\toprule
Responses & Exterior $W_1$ & Sliced $W_1$ & Max. individual projection \\
\midrule
Original & $6.78\times10^{-7}$ & $1.34\times10^{-6}$ & $4.92\times10^{-6}$ \\
8601 & $6.93\times10^{-7}$ & $1.34\times10^{-6}$ & $5.11\times10^{-6}$ \\
8602 & $6.74\times10^{-7}$ & $1.34\times10^{-6}$ & $5.04\times10^{-6}$ \\
8603 & $6.77\times10^{-7}$ & $1.34\times10^{-6}$ & $4.96\times10^{-6}$ \\
\bottomrule
\end{tabular}
\end{table}
\subsection{Tubular weighting on the response curve}
We use the noiseless level set $F(\theta)=y$ for $F(\theta)=(f_\theta(x_i))_{i=1}^3$. On the regular branch $w>0$, the response contrast ratio determines $u$ as a function of $w$; the first and third responses then determine $b$ and $a$. The symmetry described above supplies the equivalent branch. Since this symmetry preserves predictions and the prior, using one branch suffices for the predictive comparison.

Write $\theta(w)$ for this curve and $J$ for the response Jacobian. Prior-only anchors have density in $w$ proportional to $p_0(\theta(w))\|\theta'(w)\|$. Coarea anchors divide that density by $\sqrt{\det(JJ^\top)}$. The implementation checks this ratio against the inverse absolute determinant of the Jacobian in the remaining three coordinates. The conditional normal perturbation for both tubes is
\[
 \delta\theta=\alpha^{-1/2}J^\top(JJ^\top)^{-1}Z,
 \qquad Z\sim\mathcal N(0,I_3).
\]
It has covariance $\alpha^{-1}(J^\top J)^+$ on the normal space. The level set, normal law, and sampling design are common to both candidates. Anchor CDFs use a 32,768-interval grid up to $w=9$, with a coarser grid of 16,384 intervals up to $w=8$ for comparison. The implementation excludes negligible-prior-mass endpoints of the parameterized branch and checks the fitted responses on the retained grid. An independent scrambled Sobol batch assesses sampling sensitivity. The approximation is a leading-order small-noise tube, not an exact finite-noise posterior sampler.

\begin{table}[ht]
\centering
\caption{Tubular control at high precision: prior-only versus coarea anchors. All distances use the same reference and normal perturbation law.}
\label{tab:bnn4-tubes}
\begin{tabular}{lrrrrrrr}
\toprule
& & \multicolumn{2}{c}{ID $W_1$} & \multicolumn{2}{c}{Exterior $W_1$} & \multicolumn{2}{c}{Sliced $W_1$} \\ \cmidrule(lr){3-4}\cmidrule(lr){5-6}\cmidrule(l){7-8} Responses & $\alpha$ & Prior & Coarea & Prior & Coarea & Prior & Coarea \\
\midrule
Original & 4096 & 0.000333 & 0.000318 & 0.02823 & 0.000629 & 0.03252 & 0.000620 \\
Original & 32768 & $4.16\times10^{-5}$ & $3.97\times10^{-5}$ & 0.02816 & 0.000102 & 0.03219 & 0.000110 \\
8601 & 4096 & 0.000354 & 0.000336 & 0.02541 & 0.000716 & 0.02868 & 0.000685 \\
8601 & 32768 & $4.43\times10^{-5}$ & $4.21\times10^{-5}$ & 0.02545 & 0.000112 & 0.02838 & 0.000116 \\
8602 & 4096 & 0.000342 & 0.000325 & 0.02495 & 0.000706 & 0.02742 & 0.000678 \\
8602 & 32768 & $4.28\times10^{-5}$ & $4.07\times10^{-5}$ & 0.02497 & 0.000110 & 0.02713 & 0.000114 \\
8603 & 4096 & 0.000356 & 0.000340 & 0.02694 & 0.000670 & 0.03155 & 0.000654 \\
8603 & 32768 & $4.45\times10^{-5}$ & $4.25\times10^{-5}$ & 0.02692 & 0.000108 & 0.03124 & 0.000114 \\
\bottomrule
\end{tabular}
\end{table}
At $\alpha=32768$, the coarea tube reduces exterior error by factors of approximately 227--277 compared with the prior-only tube. Its error is close to the measured sampling discrepancy. In contrast, the fitted geodesic candidates achieve smaller ID errors than the two tubes. These comparisons isolate the weights on a common response curve; they do not establish universal superiority of a tubular approximation at finite noise.

The accompanying four-parameter experiment archives contain the input vectors, scripts, quadrature reference artifacts, CSV tables, initialization traces, and integration checks. The original quadrature check and the ten-parameter experiments are retained separately.

\FloatBarrier
\end{document}